\pdfoutput=1
\documentclass[letterpaper]{article}
\usepackage{microtype}
\usepackage[hyperfootnotes=false]{hyperref}

\usepackage{times,fancyhdr,xcolor,algorithm,algorithmic,natbib,caption}
\setcitestyle{authoryear,round,citesep={;},aysep={,},yysep={;}}
\definecolor{linkblue}{rgb}{0,0.08,0.45}
\hypersetup{colorlinks=true,allcolors=linkblue,pdfpagemode=UseNone}

\twocolumn
\renewcommand{\small}{\fontsize{9}{10}\selectfont}

\renewcommand{\large}{\fontsize{12}{14}\selectfont}
\renewcommand{\Large}{\fontsize{14.4}{18}\selectfont}
\makeatletter
\renewcommand{\@seccntformat}[1]{\csname the#1\endcsname.~}
\renewcommand{\section}{\@startsection{section}{1}{0pt}{-.12in}{.02in}{\large\bfseries\raggedright}}
\renewcommand{\subsection}{\@startsection{subsection}{2}{0pt}{-.10in}{.01in}{\normalsize\bfseries\raggedright}}
\renewcommand{\@listi}{\setlength{\leftmargin}{\leftmargini}}
\makeatother
\renewenvironment{abstract}
  {\centerline{\large\bfseries Abstract}\vspace{-.12in}\begin{quote}}
  {\par\end{quote}\vskip .12in}
\usepackage{etoolbox,bookmark}
\makeatletter
\renewcommand*{\addcontentsline}[3]{%
  \ifstrequal{#1}{toc}{%
    \begingroup
    \pdfstringdefDisableCommands{\def\numberline##1{##1\space}}%
    \bookmark[level=\csname toclevel@#2\endcsname,dest=\@currentHref]{#3}%
    \endgroup}{}}
\makeatother
\usepackage{xurl}
\usepackage{amsmath,amssymb,amsthm,mathtools,booktabs,array}
\usepackage[capitalize,noabbrev,nameinlink]{cleveref}
\theoremstyle{plain}
\newtheorem{theorem}{Theorem}[section]
\newtheorem{lemma}[theorem]{Lemma}

\theoremstyle{definition}
\newtheorem{definition}[theorem]{Definition}
\newcommand{\R}{\mathbb R}
\newcommand{\E}{\mathbb E}
\newcommand{\PP}{\mathbb P}
\newcommand{\G}{\mathcal N}
\newcommand{\F}{\mathcal F}
\newcommand{\Risk}{\mathcal R}
\newcommand{\relu}{\operatorname{ReLU}}
\newcommand{\op}{\mathrm{op}}
\newcommand{\dist}{\operatorname{dist}}
\newcommand{\dax}{\operatorname{dist}_{\pm}}
\newcommand{\tr}{\operatorname{tr}}
\newcommand{\Var}{\operatorname{Var}}
\newcommand{\diag}{\operatorname{diag}}
\newcommand{\sgn}{\operatorname{sgn}}
\newcommand{\poly}{\operatorname{poly}}
\newcommand{\spanof}{\operatorname{span}}
\newcommand{\rank}{\operatorname{rank}}
\newcommand{\ind}{\mathbf 1}
\newcommand{\norm}[1]{\lVert#1\rVert}
\newcommand{\ip}[2]{\langle #1,#2\rangle}

\newcommand{\dd}{\mathrm d}
\newcommand{\sg}{\varphi}
\newcommand{\smallhead}[1]{\par\noindent\textbf{#1}\enspace}

\newcommand{\Return}{\STATE \textbf{return}\ }

\crefname{algorithm}{algorithm}{algorithms}
\Crefname{algorithm}{Algorithm}{Algorithms}
\Crefname{theorem}{Theorem}{Theorems}
\Crefname{lemma}{Lemma}{Lemmas}
\Crefname{proposition}{Proposition}{Propositions}
\Crefname{corollary}{Corollary}{Corollaries}
\Crefname{definition}{Definition}{Definitions}
\Crefname{appendix}{Appendix}{Appendices}
\Crefname{section}{Section}{Sections}
\Crefname{equation}{Equation}{Equations}
\Crefname{table}{Table}{Tables}

\newcommand{\PaperTitle}{Learning ReLU Networks with Few Negative Output Weights in Polynomial Time}
\hypersetup{
  pdftitle={\PaperTitle},
  pdfauthor={Zhengyang Liu, Yonglei Yan},
  pdfsubject={Learning theory and neural networks},
  pdfkeywords={Gaussian inputs, learning theory, ReLU networks, Gaussian moments}
}

\begin{document}
\twocolumn[{
\thispagestyle{plain}
\begin{center}
\hrule height 1pt
\vskip .25in
{\Large\bfseries Learning ReLU Networks with Few Negative Output Weights\\in Polynomial Time\par}
\vskip .22in
\hrule height 1pt
\vskip .3in
\end{center}
\begin{center}
\begin{tabular}{@{}c@{\hspace{3em}}c@{}}
  \textbf{Zhengyang Liu} & \textbf{Yonglei Yan} \\[2pt]
  \href{mailto:zhengyang@bit.edu.cn}{\texttt{\small zhengyang@bit.edu.cn}} &
  \href{mailto:yanyonglei@bit.edu.cn}{\texttt{\small yanyonglei@bit.edu.cn}} \\[5pt]
  \multicolumn{2}{c}{Beijing Institute of Technology}
\end{tabular}
\end{center}
\vskip 0.2in
}]

\begin{abstract}
For fixed $r$, we learn arbitrarily wide ReLU networks with at most $r$ negative output weights in polynomial time. We assume exact labels on standard Gaussian inputs, one bias-free hidden layer, unit hidden directions and total absolute output weight at most one. For general $r$, we achieve mean squared error $\varepsilon$ at fixed confidence in time $2^{O((r+1)^3)}(2/\varepsilon)^{O((r+1)^2)}\poly(d,k)$ for input dimension $d$ and width $k$. Our reduction to learning a function of at most $r$ projections keeps the exponents of $d$ and $k$ independent of $r$.
\end{abstract}

\section{Introduction}

In model distillation, a trained network supplies scores on unlabeled inputs. A second predictor learns to reproduce those scores on new inputs without seeing the network's weights \citep{ba2014deep}. In a wide network, many units may behave almost identically on typical inputs. Predicting their combined output can be easier than identifying each unit.

We study this distinction for a network with one hidden layer of rectified linear units (ReLUs). Each unit takes the inner product of the input with a vector, its \emph{hidden direction}, and sets negative values to zero. The network returns a weighted sum of the resulting values. We call the coefficients \emph{output weights} and the number of units the \emph{width}.

For Gaussian inputs, \citet{diakonikolas2024schur} learn a width-$k$ network with either sign of output weight in time $(dk/\varepsilon)^{O(k)}$, where $d$ is the input dimension and $\varepsilon$ is the mean squared error. Their algorithm uses moments of order up to $O(k)$. Just writing out a tensor of order proportional to $k$ takes $d^{\Omega(k)}$ time. For nonnegative output weights, a fixed polynomial in $d,k,1/\varepsilon$ suffices \citep{zheng2026,diakonikolas2026positive}.

The algorithms for nonnegative weights use moments in which all units contribute with the same sign. A small value then bounds each contribution separately. With even one negative weight, the same moment can be small because large contributions cancel. We show that the cost of handling cancellation can be controlled by the number of negative weights, even at arbitrary width.

\subsection{Main Result}
We observe independent standard Gaussian inputs in $\R^d$ and the exact output of a width-$k$ network $F$ on each input. The network has no biases, its hidden directions have unit norm, and the sum of the absolute output weights is at most one. The learner knows $k$ and an upper bound $r$ on the number of negative output weights. For an absolute constant $C$ let

\begin{equation}
  T_\varepsilon=2^{C(r+1)^3}(2/\varepsilon)^{C(r+1)^2}(dk+1)^C.
  \label{eq:runtime}
\end{equation}

\begin{theorem}\label{thm:general}
For $0<\varepsilon,\delta<1$, we can learn $F$ to mean squared error $\varepsilon$ with probability at least $1-\delta$ using $O(T_\varepsilon\log(2/\delta))$ examples and $O(T_\varepsilon\log^2(2/\delta))$ training operations. Each prediction takes $O(d(k+1/\varepsilon))$ operations.
\end{theorem}

Thus, for fixed $r$, adding positive units never raises the polynomial degree. Even as $r$ grows, the exponents of $d$ and $k$ remain absolute constants. We do not require the directions of the negative units to be known, separated or linearly independent. The proof concludes in \Cref{app:regression}.

\subsection{Technical Overview}

We call a unit \emph{negative} if its output weight is negative. The hidden directions of these units span a fixed, unknown subspace $S$ of dimension at most $r$. We first fit units far from $S$, then predict the remaining output from at most $r$ projections.

\smallhead{Using Nonnegativity Without Knowing $S$.}
Each ReLU is half the sum of its input and its absolute value. Gaussian symmetry lets us fit the linear part directly. For the remaining sum of absolute values, consider the covariance of the output with the square of a projection onto a unit vector $v$. Up to a positive factor this is $\sum_i a_i(u_i^\top v)^2$, where $u_i$ and $a_i$ are the hidden direction and output weight of unit $i$ \citep{diakonikolas2020sq}. With $a_i\ge0$, a small sum bounds every term. With both signs, even a zero sum can hide a large term.

We restore this implication where we need it. Multiplying each term by the squared distance of $u_i$ to $S$ removes all negative terms. Far from $S$, a large positive weight stays large. Since we do not know $S$, we cannot compute this weighted sum directly.

Since squared distance to $S$ is quadratic, the weighted matrix is a linear combination of observable fourth moments. Together their columns span a space containing its range for every $S$. Since $u$ and $-u$ give the same absolute value, we treat the pair as one \emph{axis}. Higher moments distinguish nearby axes.

Even an accurate list of axes may miss every unit in $S$. A global fit could assign their weights to the listed axes. We instead measure slope changes near the hyperplane perpendicular to each candidate axis and split the weight where neighborhoods overlap. The residual is then close to a network on $S$ with at most $r$ negative weights.

\smallhead{Finding Directions in a Wide Residual.}
The network on $S$ may still have $k$ units, leaving $k$ in the exponent for a general signed learner. We build a subspace $W$ for prediction one direction at a time. To find a new direction, we fix the projection onto $W$ and stretch the perpendicular component. A change in slope can reveal a missing direction through a difference of covariance matrices.

Here the bound on the number of negative weights enters a second time. Each negative unit can hide a substantial bend only near the scale at which its two input components have comparable size. Among $r+1$ sufficiently separated scales, at least one avoids all these ranges. If the covariance difference is small there, we can approximate the output by a line over a long range of scales.

A line may still have a large slope. To limit its intercepts, we shrink the component in $W$ and test the squared output near $W^\perp$. If the test fails, the output on $W^\perp$ is small in mean square. Each large positive term there must be close to a negative axis. Otherwise a short segment crossing its hyperplane would reveal an uncanceled slope change. Grouping by negative axes gives at most $r$ signs and $2^r$ approximate intercepts for each projection onto $W$.

We track the mean distance to the rounded intercepts. A line of small slope stays near its intercept, while a steep line cannot stay near a finite set over many scales. Either way, poor prediction from $W$ forces this distance to change. A Gaussian identity turns the change into a matrix whose nonzero columns reveal a missing direction. Reweighting samples in $W$ simulates the stretch at a cost that depends on at most $r$ coordinates.

\subsection{Related Work}
Recovering individual units often requires rank, conditioning or separation assumptions \citep{zhong2017recovery,ge2018landscape,awasthi2021general}, though multiple outputs help \citep{bakshi2019}. For prediction we can instead bound the total absolute output weight \citep{bach2017convex,ongie2020}.

Earlier Gaussian learners exploit small width \citep{chen2022fpt,chen2023narrow,chen2024simpler,diakonikolas2024schur} or nonnegative weights \citep{diakonikolas2020sq,diakonikolas2020covers}. We use tensor techniques for positive networks \citep{zheng2026,diakonikolas2026positive}, but require nonnegativity only after an unknown reweighting.

For functions of a few projections \citep{li1991sir,collins2024multi,pillaud2026single}, transforming labels can reveal hidden directions \citep{diakonikolas2025mim,damian2025leap}. We use the sign bound to construct a finite family of transformations and prove that poor prediction forces one of them to work.

Choosing inputs allows polynomial-time learning \citep{chen2021queries}, whereas correlation queries face lower bounds for signed networks \citep{goel2020lower,diakonikolas2020sq}. Our tests use nonlinear functions of labels on random inputs.

\section{Preliminaries}\label{sec:pre}
\subsection{Notation}
Let $X\sim\gamma_d=\G(0,I_d)$, with identity matrix $I_d$. Write $\sg$ for the standard normal density. For $1\le p<\infty$, set $\norm g_p=(\E[|g(X)|^p])^{1/p}$, using the stated law for random variables. Write $\ind[\mathcal E]$ for the indicator of $\mathcal E$ and set $\sgn(0)=1$.

For $Y=F(X)$ the risk $\Risk_F(g)=\norm{g-F}_2^2$ measures mean squared error on a fresh input. We use $\varepsilon$ for a risk bound and $\mu$ for the root mean squared error allowed when approximating a residual label.

We use Euclidean distance $\dist$, norm $\norm{\cdot}$ and inner product $\ip{\cdot}{\cdot}$ (entrywise for arrays). Write $\norm{\cdot}_{\op},\norm{\cdot}_{\mathrm F},\tr$ for operator norm, Frobenius norm and trace, and $e_i$ for coordinate vector $i$. For a subspace $W$, $P_W$ projects orthogonally onto $W$ and $\Pi=I_d-P_W$ onto $W^\perp$. The image of $S$ is $\Pi S=\{\Pi u\mid u\in S\}$. In general $\Pi S$ can differ from $S\cap W^\perp$.

Logs are natural by default. We write $a\asymp b$ for equality up to constant factors. Absolute constants $c,C>0$ may vary. Subscripts allow constants and polynomial degrees to depend on the indicated parameters.

\subsection{The Learning Problem}
A ReLU is a hinge function \citep{breiman1993} whose lower piece is zero.

\begin{definition}[One-Hidden-Layer ReLU Network {\citep{diakonikolas2020sq}}]
A bias-free ReLU network with one hidden layer of $k$ units computes $F(x)=\sum_{i=1}^k a_i\relu(u_i^\top x)$, where $u_i\in\R^d$, $a_i\in\R$ and $\relu(t)=t_+=\max\{0,t\}$.
\end{definition}
By homogeneity we can absorb $\norm{u_i}$ into $a_i$. For $0\le r\le k$, let $\F_{k,r}$ consist of functions admitting a representation with $\norm{u_i}=1$, $\sum_i|a_i|\le1$ and at most $r$ negative output weights. A unit has the sign of its output weight. Zero output weights allow smaller widths. The learner knows $k,r$. Fix one representation and write $S=\spanof\{u_i\mid a_i<0\}$, so $\dim S\le K=\min(d,r)$.

\begin{definition}[Gaussian $L_2$ Learning {\citep{haussler1992,diakonikolas2020sq}}]
Given independent pairs $(X,F(X))$ with $X\sim\gamma_d$, a learner at $L_2$ accuracy $\sqrt\varepsilon$ and confidence $1-\delta$ returns $\widehat F$ with $\norm{\widehat F-F}_2\le\sqrt\varepsilon$ with probability at least $1-\delta$ for every target $F$ in the class.
\end{definition}
Here $0<\varepsilon,\delta<1$. Risk averages over fresh inputs, while confidence refers to the training data and the learner's random choices. For a weight bound $B_{\rm out}>0$, divide labels by $B_{\rm out}$, aim for risk $\varepsilon/B_{\rm out}^2$ and rescale predictions by $B_{\rm out}$.

We count real arithmetic, comparisons, Gaussian draws, elementary functions, symmetric eigendecompositions \citep{zheng2026} and one prediction. Unless specified, time bounds assume fixed confidence. We use $\poly$ for polynomials of absolute degree.

\section{The Algorithm and the Reduction}\label{sec:reduce}
\Cref{alg:train} fits $Q$ to the linear part and the units far from $S$. The residual label $Y'=Y-Q(X)$ is within $\mu$ in $L_2$ of a function of $P_SX$. Since $S$ is unknown, we build $W$ from examples and predict from $P_WX$.

The slope, squared-label and distance tests estimate matrices on $W^\perp$ to operator error $\xi$. If all norms are below $\lambda_0$, we fit the predictor. Otherwise we enlarge $W$. With exact matrices, each update reduces $\dim(\Pi S)$ by one.

\begin{algorithm}[!t]
\caption{One Run of the Learning Algorithm}
\label{alg:train}
\begin{algorithmic}[1]
\REQUIRE Independent $(X,Y)$ with $Y=F(X)$, bounds $k,r$ and target risk $\varepsilon$.
\ENSURE A predictor of risk at most $\varepsilon$ with probability at least $3/4$.
\STATE Set $W=\{0\}$. If $K=0$, set $\mu=\sqrt\varepsilon$. Otherwise fix $\lambda_0,\xi$ and then $\mu$ for all rounds as in \Cref{sec:training}.
\STATE Fit $Q$ by \Cref{thm:reduce} with tolerance $\mu$ and failure bound $1/16$. Set $Y'=Y-Q(X)$.
\STATE \textbf{if} $K=0$ \textbf{then return} $Q$ \hfill\COMMENT{No negative units.}
\WHILE[Search for variation outside $W$.]{$W\ne\R^d$}
\STATE Use fresh $(X,Y')$ to estimate the test matrices to tolerance $\xi$, forming the list $\mathcal L_W$.
\STATE Choose $\widehat M\in\mathcal L_W$ of largest operator norm and a unit $v\in W^\perp$ maximizing $\norm{\widehat Mv}$.
\STATE \textbf{if} $\norm{\widehat Mv}<\lambda_0$ \textbf{then break} \hfill\COMMENT{No test passes.}
\STATE \textbf{if} $\dim W=K$ \textbf{then return} $x\mapsto 0$ \COMMENT{Failed run.}
\STATE $W\gets W+\spanof\{\widehat Mv\}$ \COMMENT{Add one direction.}
\ENDWHILE
\STATE Fit $Y'$ by constrained least squares on shifted absolute values of projections in $W$. Set $\widehat H$ to the intercept plus the average of $\lceil16/\varepsilon\rceil$ sampled signed features.
\Return $x\mapsto Q(x)+\widehat H(P_Wx)$
\end{algorithmic}
\end{algorithm}
\subsection{The Reduction Guarantee}
We can learn the linear part of $F$ without finding any $u_i$. Indeed, let $E_u(x)=|u^\top x|/2$ for $u\in\R^d$. Since $\relu(t)=(t+|t|)/2$ and $\E[X E_u(X)]=0$ by symmetry,
\begin{equation}
 F(x)=\ell^\top x+\sum_i a_iE_{u_i}(x),\qquad \ell=\E[XF(X)].
 \label{eq:even}
\end{equation}
Since $\ell=\sum_i a_i u_i/2$, we have $\norm\ell\le1/2$. The triangle inequality gives $\norm F_p\le(\E[|g|^p])^{1/p}$ for $g\sim\G(0,1)$.

Since $E_u=E_{-u}$, an \emph{axis} is the pair $\{u,-u\}$, represented by either unit vector. The coefficient of a term determines whether we call its axis positive or negative. Both orientations give the same hyperplane $u^\perp$. Choosing the closer orientation gives $\norm{E_u-E_v}_2\le\dax(u,v)/2$, where $\dax(u,v)=\min\{\norm{u-v},\norm{u+v}\}$.

After fitting the linear part of \Cref{eq:even}, we want the residual $F-Q$ to approximate $H=\sum_{i=1}^k b_iE_{\tilde u_i}$, with all nonzero terms along unit directions in $S$, $\sum_i|b_i|\le1$ and at most $r$ negative coefficients.

\begin{theorem}\label{thm:reduce}
Given $k$, examples of $F$ and $\mu,\delta\in(0,1)$, we can compute $Q$ in $\poly(d,k,1/\mu,\log(2/\delta))$ time. With probability at least $1-\delta$, $\norm{F-Q-H}_2\le\mu$ for some $H$ of this form.
\end{theorem}

Only $Q$ is returned. The proof in \Cref{app:allocate} needs a list covering the large positive terms far from $S$ and a fit preserving the signs of the unassigned weights.

\subsection{Finding Axes Without Knowing the Span}

For square-integrable $g$, define $\mathcal M(g)=\E[g(X)(XX^\top-I_d)]$. Then $v^\top\mathcal M(g)v$ is the covariance of $g(X)$ with $(v^\top X)^2$. In particular, $\mathcal M(F)=\sg(0)\sum_i a_i u_i u_i^\top$ \citep{diakonikolas2020sq}.

For a small multiple $\mu_0$ of $\mu$, dropping positive weights below $\mu_0/k$ costs at most $\mu_0/2$ in $L_2$. Moving axes with $\norm{P_{S^\perp}u_i}<\mu_0$ onto $S$ costs $O(\mu_0)$ by the axis distance bound. For $P(u)=\norm{P_{S^\perp}u}^2$, the remaining positive terms satisfy $a_iP(u_i)\ge\mu_0^3/k$, while $P$ vanishes on $S$.

The quadratic $P$ suggests looking for the matrix
\[
 \sum_i a_i P(u_i)u_i u_i^\top .
\]
Every term is positive semidefinite, so a vector in the kernel is perpendicular to every axis with $a_iP(u_i)>0$. Although its coefficients are unknown, $P$ belongs to a known space of polynomials. The following lemma uses only the degree and a norm bound.

More generally, write $P(u)=\ip{A_P}{u^{\otimes h}}$ for even $h\ge0$. Here $A_P$ is the coefficient tensor and $u^{\otimes h}$ lists all ordered products of $h$ coordinates, with $u^{\otimes0}=1$. Besides examples, the learner needs only $k,h$ and $B_P\ge\max(1,\norm{A_P}_{\mathrm F})$. Here $h=2$ and $B_P=\sqrt d$.

\begin{lemma}\label{lem:cover}
Suppose $a_iP(u_i)\ge0$ for all $i$. For $w_*,\alpha,\delta\in(0,1)$ we can list at most $k$ axes in time $\poly_h(d,k,B_P,1/w_*,1/\alpha,\log(2/\delta))$. With probability at least $1-\delta$, each target axis $u_i$ with $a_iP(u_i)\ge w_*$ lies within $\dax$-distance $\alpha$ of a listed axis.
\end{lemma}
\begin{proof}[Proof sketch]
For each ordered coordinate product $m$ in $u^{\otimes h}$, the Gaussian Hermite identity of \citet{zheng2026} gives an estimate of the matrix
\[
 L_m=\sum_i a_i m(u_i)u_i u_i^\top .
\]
Each entry uses a label times a degree-$(h+2)$ Hermite polynomial with a known scale factor. The concatenation has rank at most $k$ since every column lies in the span of the hidden directions. Its column space contains the columns of the desired matrix by linearity in $P$. Thus we can search a space of dimension at most $k$ without estimating a single coefficient of $P$.

Let $R_1$ project onto the orthogonal complement of the top $\min(k,d)$ left singular vectors of the estimated concatenation. With Frobenius error $\zeta_0$, the projected estimate has norm at most $\zeta_0$ since the true matrix has rank at most $k$. Thus the projected true matrix has norm at most $2\zeta_0$. By Cauchy--Schwarz, contraction with $A_P/B_P$ preserves the bound. Projecting on the right as well and bounding the trace by $\sqrt k$ times the Frobenius norm gives
\[
 \sum_i \frac{a_iP(u_i)}{B_P}\norm{R_1u_i}^2
 \le 2\sqrt k\,\zeta_0 .
\]
Each summand is nonnegative, so this controls every target axis separately, even when the matrix has tiny nonzero eigenvalues.

The same reasoning applies to products $u_i^{\otimes j}$. Taking products helps distinguish axes because correlations become $(u_i^\top u_l)^j$. To avoid storing $d^j$ entries, we add one factor at a time and project back to at most $k$ dimensions \citep{zheng2026,diakonikolas2026positive}.

At each step the same trace bound applies to the compressed vectors. Projection loses squared length, so the losses add over the $n$ steps. Estimating each concatenation to Frobenius error $w_*/(128B_P n\sqrt k)$ leaves at least $63/64$ of the squared length of every target tensor $u_i^{\otimes n}$.

\smallhead{Recovering an Axis from the Tensor Space.}
Fix a target axis $u$. Under the ideal law, each $z_j$ is drawn independently with density $(u^\top z_j)^2$ relative to a standard Gaussian. This makes small projections onto $u$ less likely. Without knowing $u$, we can sample $z_\otimes=z_1\otimes\cdots\otimes z_n$ by weighting the product Gaussian law by the squared length of its projection onto the computed tensor space divided by the dimension.

The density ratio averages squared inner products with the vectors of an orthonormal basis. For the analysis, take the first vector along the projection of $u^{\otimes n}$. Its squared inner product with the target tensor is at least $63/64$, so factoring the difference of the two densities and applying Cauchy--Schwarz gives total variation at most $\sqrt{1-63/64}=1/8$ between this component and the ideal law. Its mixture weight is at least $1/k$.

We draw the $z_j$ successively \citep{zheng2026} and record a leading eigenvector of each conditional density ratio, a positive semidefinite quadratic form. While the recorded axes miss $u$ by a fixed radius, the conditional probability of $|u^\top z_j|\le1$ exceeds its ideal value by a fixed amount. Comparing counts over $n=O(\log(2k))$ draws gives a hit probability of at least $1/(2k)$ per trial on an accurate tensor space. \Cref{app:cover} proves this bound and shows how filtering by even moments and rescaling halve the covering radius.
\end{proof}

With $w_*=\mu_0^3/k$, let $v_j$ denote the listed axes. We must assign weights without knowing which axes are missing from this list.

\subsection{Assigning Weights Without Double Counting}
The change of slope across $u_i^\perp$ records the coefficient of $E_{u_i}$. We see only approximate axes, so we measure this change in thin strips around the candidate hyperplanes $v_j^\perp$. A single true hyperplane can meet several strips.

To divide the weight among these strips, choose smooth cutoffs $\chi_j$ in $[0,1]$ equal to one on the inner halves and zero outside the strips. Set $\psi_j=\chi_j\prod_{l<j}(1-\chi_l)$. Since $\sum_j\psi_j=1-\prod_j(1-\chi_j)$, the sum never exceeds one and equals one in any inner half.

For a standard Gaussian $Z_{u_i}$ on $u_i^\perp$, assign the fraction $\pi_{ij}=\E[\psi_j(Z_{u_i})]$ of $a_i$ to $v_j$.

We need only the total assigned to each candidate. The distributional Laplacian of $E_{u_i}$ is surface measure on $u_i^\perp$ \citep{ongie2020}. Transferring the derivatives to $\psi_j$ times the Gaussian density by integration by parts \citep{stein1981normal} gives
\begin{equation}
  \E\big[F(X)\mathcal D \psi_j(X)\big]
       =\sg(0)\sum_i a_i \pi_{ij},
 \label{eq:weights}
\end{equation}
where $\mathcal D\psi=\Delta_x\psi-2x^\top\nabla\psi+(\norm x^2-d)\psi$ with Laplacian $\Delta_x$. Divide the sample mean by $\sg(0)$ and shrink toward zero by the error bound to estimate $\sum_i a_i\pi_{ij}$ by $\widehat a_j$. With $\widehat\ell$ estimating $\ell$, set $Q(x)=\widehat\ell^\top x+\sum_j\widehat a_j E_{v_j}(x)$.

A distant candidate receives little weight. Indeed, for $d_{ij}=\dax(u_i,v_j)>0$, the standard deviation of $v_j^\top Z_{u_i}$ is at least $d_{ij}/\sqrt2$. By the Gaussian density bound, a strip of width $O(\mu_0/k)$ gives $\pi_{ij}d_{ij}=O(\mu_0/k)$, so the total cost over at most $k$ strips is $O(\mu_0)$ per unit weight.

For a covered $u_i$, some $v_j^\top Z_{u_i}$ has standard deviation at most $\alpha$. With inner half-width $\sigma=\mu_0\sqrt\pi/(3k)$ and $\alpha=\sigma/\sqrt{2\log(2/\mu_0)}$, the Gaussian tail outside this inner strip is at most $\mu_0$. Thus a covered term leaves at most this fraction unassigned.

The remainder $a_i(1-\sum_j\pi_{ij})$ keeps its sign or vanishes. To construct $H$ in the proof, keep negative remainders in $S$, discard small or covered positive remainders and project the other axes onto $S$. \Cref{app:allocate} bounds the combined error of \Cref{alg:reduce}.

With one negative unit, $S$ is a line. All terms of $H$ share one axis $v$, so for $b_{\rm sum}=\sum_i b_i$ we have $\mathcal M(H)=\sg(0)b_{\rm sum}vv^\top$. Using $Y'$ adds bias at most $\sqrt2\mu$ by Cauchy--Schwarz. With sampling error at most $\mu$, rank-one truncation gives $O(\mu)$ error in $L_2$ even if $b_{\rm sum}=0$.

\section{Finding a Missing Direction}\label{sec:general}
With several negative units, we can have $H\ne0$ but $\mathcal M(H)=0$. Take two orthonormal bases of a plane, rotated by $\pi/4$ relative to each other. Subtract their sums of $E_u$ and scale by $1/4$. The two sums of outer products both equal the plane projector, yet the sums of $E_u$ at a vector of the first basis are $1/2$ and $1/\sqrt2$.

In each round of \Cref{alg:train}, write $X=w+z$ with $w=P_WX$ and $z=\Pi X$. For $u\in S$, $u^\top z=(\Pi u)^\top z$. Thus only the component of $z$ in $\Pi S$ affects $H(X)$. The best predictor from $w$ is the conditional mean, with squared error
\[
 v_W=\E[\Var(H(X)\mid w)].
\]
Take $\varepsilon_0=c\varepsilon$ for a sufficiently small absolute $c$. We can stop when $v_W\le\varepsilon_0$ but cannot observe $v_W$. We assume $K>0$ since otherwise $H=0$.

\subsection{What a Test Must Detect}
Each test averages $zz^\top-\Pi$ weighted by a function of $w$ and the output after scaling $w$ or $z$. The part of $z$ orthogonal to $\Pi S$ is independent of this weight. Its centered square and cross terms average to zero, so the matrix has range in $\Pi S$.

Adding a nonzero $Mv$ to $W$ for a test matrix $M$ reduces $\dim(\Pi S)$ by one. With samples, $\norm{Mv}$ must also exceed the estimation error. We first give two tests for such a direction.

\subsection{A Scale Where Cancellation Is Small}

For $t\ge1$ let $M(t)=\E[H(w+tz)(zz^\top-\Pi)]$. Terms depending only on $w$ vanish by independence. Terms depending only on $z$ double when $t$ doubles. Thus the slope test uses $\Delta_t=M(2t)/2-M(t)$ to isolate terms involving both.

Write $p_i=\norm{P_W\tilde u_i}$ and $q_i=\norm{\Pi\tilde u_i}$. For $E_{\tilde u_i}$ alone, $\Delta_t$ is positive semidefinite with trace comparable to
\[
L_i(t)=\min\{(tq_i)^2/p_i,\ p_i^2/(tq_i)\}.
\]
We set $L_i(t)=0$ if $p_iq_i=0$. Otherwise the two branches meet when $p_i=tq_i$, where neither part dominates.

The trace of $M(t)$ is the derivative of the mean with respect to $\log t$. For this unit the mean is $\sg(0)\sqrt{p_i^2+t^2q_i^2}$, so the trace difference is
\[
 \sg(0)(tq_i)^2\left(\frac{2}{\sqrt{p_i^2+4t^2q_i^2}}
 -\frac{1}{\sqrt{p_i^2+t^2q_i^2}}\right).
\]
Rationalizing the difference gives the two bounds up to constants. To add these bounds across units, we must prevent cancellation in the trace.

For small $\beta>0$, $L_i(t)>\beta$ requires $\sqrt\beta<tq_i/p_i<1/\beta$. Thus each negative term rules out at most one of $r+1$ scales starting at one with ratio $\beta^{-3/2}$. At a remaining scale the negative contribution is $O(\beta)$ since $\sum_i|b_i|\le1$. If $\norm{\Delta_t}_{\op}\le c\beta/K$, then $|\tr\Delta_t|\le c\beta$ by the rank bound, so $\sum_i|b_i|L_i(t)=O(\beta)$.

This spacing suffices. We test all $r+1$ scales using the tighter spacing in \Cref{app:affine}.

\subsection{Approximating the Intercept with Few Signs}

The same $L_i(t)$ controls the error of approximating the output by a straight line as we stretch further. Write the absolute value as $|A_i+a_{\rm sc} B_i|$, where $A_i=\tilde u_i^\top w$, $B_i=t\tilde u_i^\top z$ and $a_{\rm sc}\ge1$. If $p_i\ge tq_i$, use $|A_i|+a_{\rm sc}\sgn(A_i)B_i$. This never exceeds the true value, so its mean absolute error is
\[
 \sqrt{2/\pi}\big(\sqrt{p_i^2+a_{\rm sc}^2t^2q_i^2}-p_i\big)
 \le a_{\rm sc}^2 L_i(t).
\]
Otherwise use $\sgn(B_i)A_i+a_{\rm sc}|B_i|$, with mean absolute error at most $L_i(t)/a_{\rm sc}$. Weighting by $b_i/2$ gives a line in $a_{\rm sc}t$ with intercept $I_0$ and slope $G_t$,
\[
H(w+a_{\rm sc} tz)\approx I_0(w,z)+a_{\rm sc} tG_t(w,z).
\]
Only the signs $\sgn(B_i)$ in the second case make $I_0$ depend on $z$.

To avoid enumerating $2^k$ sign patterns, the second test checks whether $H$ is small on $W^\perp$. Since examples almost surely miss this space when $W\ne\{0\}$, we shrink $w$ by a factor $0<\rho<1$ and test
\[
 \E[H(\rho w+z)^2(zz^\top-\Pi)].
\]
By homogeneity and the same derivative identity, the trace is at least $2\norm{H(\rho w+z)}_2(\norm{H(\rho w+z)}_2-\rho/2)$. The coefficient bound gives $\norm{H(\rho w+z)-H(z)}_2\le\rho/2$. Thus small $\rho$ and a small test norm imply small $\norm{H(z)}_2$.

For $q_i>0$, the projected axis is represented by $\bar u_i=\Pi\tilde u_i/q_i$, with coefficient $b_iq_i$ since $E_{\tilde u_i}(z)=q_iE_{\bar u_i}(z)$. To see which terms can cancel, take $\tau>0$ and an independent copy $z'$ of $z$ and compare $H$ at $z\pm\tau z'$ with its value at $z$. In the sum of the endpoint values minus twice the midpoint value, term $i$ contributes $b_iq_i(\tau|\bar u_i^\top z'|-|\bar u_i^\top z|)_+$. Thus only hyperplanes crossed by the segment contribute.

Consider a positive projected axis at distance greater than $\Delta_{\rm proj}$ from every negative projected axis. Its mean contribution is of order $b_iq_i\tau^2$. Excluding segments that cross one specified negative term's hyperplane costs $O(b_iq_i\tau^3/\Delta_{\rm proj})$ by the joint Gaussian density bound. With $\tau=c\Delta_{\rm proj}/(r+1)$ a constant fraction survives all exclusions, and every remaining contribution is nonnegative. Since the mean absolute difference is at most $5\norm{H(z)}_2$, these distant axes carry little weight. For $p_i<tq_i$, dropping their intercepts costs at most $t$ times that weight.

For each remaining sign, orient the nearest negative projected axis toward $\bar u_i$ and use its sign on $z$. The probability of a sign error is the angle divided by $\pi$ \citep{goemans1995}, independently of $w$. Grouping by the chosen axis gives the approximate intercept
\[
 I(w,z)=b(w)+\sum_{j=1}^s\sgn(\nu_j^\top z)\theta_j^\top w,
\]
where $\nu_j$ represents one of the $s\le r$ distinct negative projected axes, $\theta_j\in W$, and $b(w)$ collects terms with $p_i\ge tq_i$. Let $D(w)$ contain the intercepts from all sign choices, so $|D(w)|\le M_*=2^r$.

With twice as many scales as possible intercepts, several points on the line must share a nearest intercept. Let $U_t$ be uniform on $2M_*$ scales starting at $t$ with spacing $(20/7)t$, independently of $X$. Set $m_0=3\sg(0)\varepsilon_0/(16M_*)$.

\begin{lemma}\label{lem:affine}
For suitable positive thresholds, if no slope or squared-label matrix reaches its threshold, there is a tested scale $t$ such that the same intercept $I$ and slope $G_t$ satisfy
\[
 \E[|H(w+uz)-I(w,z)-uG_t(w,z)|]\le m_0/2
\]
both at $u=t$ and on average over $u=U_t$.
\end{lemma}
To bound the line error $O(a_{\rm sc}^2\beta)$ take $\beta$ of order $m_0/M_*^2$. Use $\Delta_{\rm proj}=cm_0$ and, for maximum scale $t_{\max}$, take $\rho=cm_0^3/((r+1)^2t_{\max})$. If $\norm{H(z)}_2\ge2\rho$, the trace gives test norm at least $3\rho^2/K$. Otherwise deletion costs $O(t_{\max}(r+1)^2\rho/m_0^2)$. \Cref{app:affine} proves \Cref{lem:affine}.
\subsection{Detecting Variation Through Distance}
A large slope can still make prediction from $w$ poor. Instead of estimating that slope, we track the mean distance to $D(w)$. \Cref{lem:affine} lets us compare distances on the same line, so the unknown slope cancels. This gives the third test.

\begin{lemma}\label{lem:detect}
For $K>0$ there is a uniform $\Lambda>0$ such that if $\dim W\le K$ and $v_W>\varepsilon_0$, some test matrix has range in $\Pi S$ and operator norm at least $\Lambda$.
\end{lemma}

\begin{proof}[Proof sketch]
Suppose $v_W>\varepsilon_0$ and both earlier tests fail. Fix the scale $t$, intercept $I$ and slope $G_t$ from \Cref{lem:affine}. We need to compare distances at several scales using the \emph{same} candidate intercepts throughout.

\smallhead{Searching Locally.}
For fixed $w$ the intercepts in $D(w)$ are determined by $b(w)$ and at most $r$ inner products $\theta_j^\top w$. Cover a box in $W$ of probability at least $1-\varepsilon_0$ with a mesh of cell diameter $cm_0$. Multilinear interpolation gives nonnegative weights $\phi_j(w)$ around grid points $w_j$, summing to one on the box and at most one elsewhere.

At each $w_j$, enumerate rounded values of the $r+1$ scalars with step $cm_0/(r+1)$. Each signed sum is $1$-Lipschitz because $\sum_i|b_i|\le1$. Thus one choice gives a set $D_j$ of at most $M_*$ values within $m_0/2$ of every intercept on the support of $\phi_j$. For this choice define
\[
 \mathcal A(u)=\sum_j\E[\phi_j(w)\dist(H(w+uz),D_j)].
\]
We use the sum only in the proof. The learner tests each point and its candidate sets separately.

\smallhead{Eliminating the Slope.}
Fix $w$ and any nonempty set $D$ of at most $M_*$ points. Integrate distance to $D$ between two independent values of $H(w+z)$. On an interval of length $L$, at most $2M_*v$ lies within $v$ of $D$, so the integral is at least $L^2/(4M_*)$. The expected squared gap is twice the conditional variance. By Gaussian comparison \citep{pisier1986} and the $1/2$-Lipschitz bound on $H$, the expected integral is at most $\sqrt{\pi/8}$ times the mean distance. Hence
\[
 \E_z[\dist(H(w+z),D)]\ge
 \frac{2\sg(0)}{M_*}\Var_z(H(w+z)).
\]
Each conditional variance is at most $1/4$ by Gaussian Poincar\'e \citep{ledoux2001concentration}. Thus the box misses at most $\varepsilon_0/4$ of $v_W$, giving $\mathcal A(1)\ge8m_0$.

At $t$ the affine value lies within $t|G_t|$ of its intercept. Put $\bar G_t=t\E[\sum_j\phi_j(w)|G_t|]$. Rounding and the line approximation each cost at most $m_0/2$, so $\mathcal A(t)\le\bar G_t+m_0$.

Now fix $w,z$ and group the $2M_*$ affine values at the scales of $U_t$ by nearest point of $D_j$. In a group of size $l$, the extremes contribute at least $(l-1)(20/7)t|G_t|$ in total distance. There are at most $M_*$ groups, so the mean is at least $c_*t|G_t|$ for $c_*=10/7$. Allowing the same errors gives $\E[\mathcal A(U_t)]\ge c_*\bar G_t-m_0$. Subtracting $c_*\mathcal A(t)$ cancels the unknown slope bound, and we obtain
\[
 (c_*-1)\mathcal A(1)-c_*\mathcal A(t)+\E[\mathcal A(U_t)]
 \ge m_0
\]
since $8(c_*-1)-c_*-1=1$.

\smallhead{From a Scalar Change to a Direction.}
For a candidate set $D$ center the distance by setting $\psi_D(y)=\dist(y,D)-\dist(0,D)$. This bounds its magnitude by $|y|$ and leaves differences across scales unchanged. Define
\[
 M_{j,D}(u)=\E[\phi_j(w)\psi_D(H(w+uz))(zz^\top-\Pi)].
\]
Differentiating the Gaussian density of $uz$ gives
\[
 u\mathcal A'(u)=\sum_j\tr M_{j,D_j}(u).
\]
Let $J$ bound the number of grid points for all $\dim W\le K$. The inequality compares scales $1$ and $t$ with weight $c_*-1<1$, then $t$ and $U_t$ with weight one. These intervals have total log length at most $\log t_{\max}$. Integrating the derivative shows that one of at most $J$ grid points has a trace of magnitude at least $m_0/(J\log t_{\max})$. Since the rank is at most $K$, the norm is at least $\lambda=m_0/(JK\log t_{\max})$. The matrix is $1/\sqrt2$-Lipschitz in $u$, so including both endpoints with gaps at most $\sqrt2\,\lambda$ preserves half this bound. \Cref{app:distance} proves these estimates and takes the least of the three thresholds as $\Lambda$.

\end{proof}

\section{From Examples to a Predictor}\label{sec:training}
With samples, errors can hide a direction from \Cref{lem:detect} or cause extra updates. We choose one precision to prevent both.

\subsection{When the Search Stops}
Assume $K>0$ and condition on a successful reduction. We use only samples $(X,Y')$, where $\norm{Y'-H(X)}_2\le\mu$.

\begin{lemma}\label{lem:stop}
We can fix $\lambda_0,\xi,\mu$ before training so that with probability at least $15/16$, \Cref{alg:train} reaches $v_W\le\varepsilon_0$ and stops without failure after at most $K$ additions.
\end{lemma}

\begin{proof}[Proof sketch]
If every estimate has operator error at most $\xi$, then $\lambda_0+\xi\le\Lambda$ prevents stopping when $v_W>\varepsilon_0$. To obtain such estimates, we must simulate stretched inputs from ordinary examples.

Write the observed components as $w'=P_WX$ and $Z=\Pi X$. To simulate a stretch by $u\ge1$, use the weight
\[
 R_u(w')=u^{\dim W}\exp[-(u^2-1)\norm{w'}^2/2].
\]
Under this weight $(uw',Z)$ has the law of $(w,z)$. Since $uH(w'+Z)=H(uw'+uZ)$, use $(uw',uY')$ for the slope and distance tests. For the squared-label test, $R_{1/\rho}$ gives $(w',Z)$ the law of $(\rho w,z)$ directly. In both cases the exponent in the maximum weight is $\dim W\le r$.

Thus $\Delta_t$ uses $t(R_{2t}(w')-R_t(w'))Y'$ times $ZZ^\top-\Pi$. All tests in $\mathcal L_W$ share a fresh batch. \Cref{alg:tests} gives the full list.

\smallhead{Bounding the Updates.}
To control errors across rounds, we need a short vector in $S$ projecting to $Mv$. For each exact test matrix $M$ and unit $v\in W^\perp$,
\[
 Mv=\Pi u_S,\qquad u_S\in S,\quad \norm{u_S}\le G_*-1,
\]
where $G_*=C(1+t_{\max})$. Gaussian integration by parts \citep{stein1981normal} moves a factor of $z$ onto the integrand as a derivative. Differentiating $v^\top z$ cancels the centering term. Differentiating the weight gives $\nabla H\in S$ of norm at most $1/2$ times the scale and a factor bounded in $L_2$ for all three tests.

For a passing estimate $\widehat M$, adding $\widehat Mv$ has the same effect on the span as adding $x=P_Wu_S+\widehat Mv$. This vector has norm at most $G_*$ for $\xi\le1$, lies within $\xi$ of $S$ and has distance at least $\lambda_0$ from $W$. Suppose we added $K+1$ such vectors. Since $\dim S\le K$, their span would contain a unit vector $y$ perpendicular to $S$. Hence $|\ip y{x_j}|\le\xi$ for every added vector $x_j$.

Apply Gram--Schmidt in order. Each $x_j$ has a new coordinate of at least $\lambda_0$ and earlier coordinates of norm at most $\sqrt{G_*^2-\lambda_0^2}$. For the first $j$ coordinates $y_{1:j}$, Cauchy--Schwarz therefore gives
\[
 \lambda_0|y_j|\le\xi+\sqrt{G_*^2-\lambda_0^2}\norm{y_{1:j-1}}.
\]
Starting with the empty prefix and applying the triangle inequality yields $\norm{y_{1:j}}\le(\xi+G_*\norm{y_{1:j-1}})/\lambda_0$. Hence $\norm y\le\xi(K+1)G_*^K/\lambda_0^{K+1}$. Making this bound less than one rules out the extra update. For example, take $\lambda_0=\Lambda/2$ and $\xi=\lambda_0^{K+1}/(2(K+1)G_*^K)$, with $\Lambda\le1$. Then the bound is $1/2$ and $\lambda_0+\xi\le\Lambda$.

The same $\mu$ must work for every $W$ reached later. Each bias is at most $D_*\mu$, where
\[
 D_*=C[1+\rho^{-K/2}+(2t_{\max})^{K/2+1}].
\]
Using the bounds for all $\dim W\le K$, set $\mu=\min\{c\sqrt{\varepsilon_0},\xi/(4D_*)\}$ before fitting $Q$. Each matrix then has bias at most $\xi/4$.

Since $R_u\le u^K$ and $\E[R_u]=1$, $\E[R_u^2]\le u^K$. Independence of $w',Z$ and Cauchy--Schwarz thus bound the bias of a distance test by $\sqrt2\,u^{1+K/2}\mu$. Split one fresh batch per round into groups. For each test, choose a group mean with a strict majority within $\xi/2$, or zero if none exists. If a strict majority are within $\xi/4$ of the expectation, the majorities intersect, giving error at most $3\xi/4$. Conditional on each $W$, concentration and a union bound give total failure probability at most $1/16$ over all rounds. \Cref{app:estimates} proves the bound and uses bisection to allow larger $\xi$ while keeping both stopping guarantees.
\end{proof}

\subsection{Prediction After Stopping}
Once $v_W\le\varepsilon_0$, it remains to learn the conditional mean of $H$ from $Y'$.

\begin{lemma}\label{lem:predict}
Suppose the reduction succeeds, $\mu\le\sqrt{\varepsilon_0}$ and $v_W\le\varepsilon_0$. On fresh data the final fit in \Cref{alg:train} satisfies $\norm{Y'-\widehat H(w)}_2\le\sqrt\varepsilon$ with probability at least $7/8$.
\end{lemma}
\begin{proof}[Proof sketch]
By the triangle inequality the conditional mean $m_W(w)=\E[H(X)\mid w]$ satisfies
\[
 \norm{Y'-m_W(w)}_2\le\mu+\sqrt{\varepsilon_0}.
\]
Averaging over $z$ replaces each $E_{\tilde u_i}$ by $\E_g[|\tilde u_i^\top w+q_i g|/2]$ for a standard normal $g$. This is a mixture of shifted absolute values. After removing their values at zero, we obtain features
\[
 \psi_{v,a}(w)=(|v^\top w+a|-|a|)/2,\quad v\in W,\ \norm v\le1 .
\]
Here $v=P_W\tilde u_i$ and $a=q_i g$. The intercept $\sum_i b_i\E[|q_i g|/2]$ has magnitude at most $1/2$, and averaging over shifts preserves the unit bound on total absolute weight.

Changing the parameters costs at most $\norm{\Delta v}/2+|\Delta a|$ in $L_2$. Clip shifts at $C\sqrt{\log(2/\varepsilon_0)}$ and round both parameters to accuracy $c\sqrt{\varepsilon_0}$. Gaussian tails give squared loss $O(\varepsilon_0)$ against $Y'$. Fit by least squares with intercept in $[-1,1]$ and absolute feature weights summing to at most one. The full coefficient vector has $\ell_1$ norm at most two, so entrywise errors $c\varepsilon_0$ in the Gram matrix and label correlations change the variable part of each loss by at most $(2^2+2\cdot2)c\varepsilon_0$.

Apply this bound to the rounded fit and the empirical minimizer computed to accuracy $\varepsilon_0$. For small $c$ this gives $L_2$ error at most $\sqrt\varepsilon/2$ except with probability $1/16$. Sample signed features by absolute fitted weight, assigning unused mass to zero. Since each has $L_2$ norm at most $1/2$, the average of $\lceil16/\varepsilon\rceil$ draws has mean squared deviation at most $\varepsilon/64$ from the fitted sum. By Markov's inequality the added $L_2$ error exceeds $\sqrt\varepsilon/2$ with probability at most $1/16$. \Cref{app:regression} proves both bounds.
\end{proof}

\subsection{Combining the Guarantees}
\begin{proof}[Proof sketch for \Cref{thm:general}]
For $K=0$, \Cref{thm:reduce} with $\mu=\sqrt\varepsilon$ gives the risk bound for $Q$ alone. Otherwise fix the tolerances in \Cref{lem:stop} and fit $Q$ with failure bound $1/16$. If $v_W>\varepsilon_0$, \Cref{lem:detect} supplies a matrix of norm at least $\Lambda$, using \Cref{lem:affine} if the first two tests fail. Given a successful fit, \Cref{lem:stop} ensures $v_W\le\varepsilon_0$ at stopping except with probability $1/16$. On fresh data \Cref{lem:predict} gives
\[
 \Risk_F(Q+\widehat H\circ P_W)
 =\E[(Y'-\widehat H(w))^2]\le\varepsilon .
\]
The three failure bounds sum to $1/16+1/16+1/8=1/4$. Evaluating $Q$ and the sampled features takes $O(d(k+1/\varepsilon))$ operations.

To see how the precision affects running time, recall that $1/\beta=O(2^{3r}/\varepsilon_0)$. We take $r$ scale steps of ratio at most $\beta^{-3/2}$ and stretch by a further factor $O(2^r)$. Thus
\[
 \log t_{\max}=O((r+1)^2+(r+1)\log(2/\varepsilon)).
\]
The grid in $W$ and the local search over $r+1$ numbers have logarithmic sizes of the same order. The three thresholds then give this bound for $\log(1/\Lambda)$ as well. Reweighting raises a scale to a power at most $K/2+1$, while the update bound raises $G_*/\lambda_0$ to power $K$. Thus the bounds for $\log D_*$ and $\log(1/\xi)$, and hence for $\log(1/\mu)$, gain one factor of $O(r+1)$. All costs are fixed polynomials in the grid sizes, $D_*,1/\xi,1/\mu,d,k$, giving \Cref{eq:runtime}.

Finally, $M_\delta=\lceil\log_4(2/\delta)\rceil$ independent runs at risk $\varepsilon/4$ all fail with probability at most $\delta/2$. Clip predictions and labels at $B_\varepsilon=\sqrt{2\log(64/\varepsilon)}$. A good run has clipped loss at most $\varepsilon/4$. Since the clipped target $\bar F$ satisfies $\norm{F-\bar F}_2\le\sqrt\varepsilon/8$, a clipped predictor of risk above $\varepsilon$ against $F$ has loss above $3\varepsilon/4$ against $\bar F$. Multiplicative concentration separates these cases at empirical loss $\varepsilon/2$ on $O(B_\varepsilon^2\log(2M_\delta/\delta)/\varepsilon)$ fresh examples except with probability $\delta/2$. Return the clipped predictor of least validation loss. Scoring all runs on one sample adds a logarithmic factor to training time. \Cref{app:regression} gives the full proof.
\end{proof}

\section{Conclusion}\label{sec:conclusion}

With exact labels and standard Gaussian inputs, a fixed bound $r$ on negative output weights suffices for polynomial-time learning at any width. It bounds the dimension of $S$, the number of scales excluded by negative terms and the number of signs needed to approximate the intercept.

For unrestricted hidden directions, it remains open whether time $f(r)(dk/\varepsilon)^C$ suffices at confidence $3/4$ for a computable $f$ and an absolute $C$.

\clearpage
\section*{Impact Statement}
This paper presents work whose goal is to advance the field of machine learning. There are many potential societal consequences of our work, none of which we feel must be specifically highlighted here.

\section*{AI Disclosure Statement}
We used OpenAI Codex to help search the literature, derive bounds on running time and sample complexity, and revise proofs. We also used it to write pseudocode and to draft the manuscript. AI-assisted checks included reviewing the assumptions behind the reductions. The final statements, derivations, and proofs were independently checked by the authors. The authors take full responsibility for the content of this paper, including all claims, proofs, and references.
\bibliography{reference}
\bibliographystyle{preprintrefs}

\appendix
\onecolumn

\section{Proofs for the Reduction}

\Cref{alg:reduce} implements the first step of \Cref{alg:train}. Given a list of candidate axes, it estimates one weight per candidate. We first explain which weights it estimates and why they leave a residual with at most $r$ negative terms. This determines the accuracy required of the list in \Cref{lem:cover}.

To assign weights, we use $Y=F(X)$ and the operator $\mathcal D$ from \Cref{eq:weights}. Around each candidate hyperplane we form a strip with inner half-width $\sigma$ using a twice continuously differentiable cutoff $\chi$. We set $\chi=1$ on $[-1,1]$ and $\chi=0$ outside $[-2,2]$. For $1<|y|<2$ we interpolate with $\chi(y)=1-10u^3+15u^4-6u^5$, where $u=|y|-1$. The first two derivatives match at both endpoints and $\int_\R\chi(y)\,\dd y=3$.

\begin{algorithm}[htbp]
\caption{Fitting the Weights Without Knowing $S$}
\label{alg:reduce}
\begin{algorithmic}[1]
\REQUIRE Independent examples $(X,Y)$, width bound $k$, $L_2$ tolerance $\mu$ and failure probability $\delta$.
\ENSURE A function $Q$ as in \Cref{thm:reduce}.
\STATE Set $\mu_0=\mu/\sqrt{1+(3/2+1/\sqrt2)^2}$, $\sigma=\mu_0\sqrt\pi/(3k)$ and $\alpha=\sigma/\sqrt{2\log(2/\mu_0)}$.

\STATE Apply \Cref{lem:cover} with $h=2$, $B_P=\sqrt d$, $w_*=\mu_0^3/k$, accuracy $\alpha$ and failure bound $\delta/2$ to get $v_1,\ldots,v_M$.
\STATE Estimate $\E[XY]$ to Euclidean error $\mu_0$ and project onto the radius-$1/2$ ball to get $\widehat\ell$.
\FOR{$j=1,\ldots,M$}
 \STATE Set $\chi_j(x)=\chi(v_j^\top x/\sigma)$ and $\psi_j=\chi_j\prod_{l<j}(1-\chi_l)$. \COMMENT{Split the weight.}

 \STATE Estimate $\E[Y\mathcal D \psi_j(X)]/\sg(0)$ by $\widetilde a_j$ to error $\mu_0/(2M)$ on fresh examples.
 \STATE $\widehat a_j\gets\sgn(\widetilde a_j)(|\widetilde a_j|-\mu_0/(2M))_+$  \COMMENT{Shrink toward zero by the error bound.}
\ENDFOR
\STATE If necessary rescale $(\widehat a_j)_j$ to have $\ell_1$ norm one.
\Return $x\mapsto\widehat\ell^\top x+\sum_{j=1}^M\widehat a_j E_{v_j}(x)$
\end{algorithmic}
\end{algorithm}

\smallhead{Dividing the Weight Among Candidates.}
Fix any list $v_1,\ldots,v_M$ returned by the axis search. The same unit may be close to several candidates. Fitting its entire weight to each of them would count it repeatedly, while fitting only the closest one would require knowing its true axis.

For the cutoff $\chi$ defined above, write $\chi_j(x)=\chi(v_j^\top x/\sigma)$. The functions $\psi_j=\chi_j\prod_{l<j}(1-\chi_l)$, $1\le j\le M$, and $\psi_0=\prod_{l\le M}(1-\chi_l)$ sum to one. On the hyperplane of a true unit axis $u_i$, use $Z_{u_i}\sim\G(0,I_d-u_i u_i^\top)$ and set $\pi_{ij}=\E[\psi_j(Z_{u_i})]$. With these fractions we distribute the signed coefficient $a_i$ among the candidates, leaving $a_i\pi_{i0}$ on the original axis.

Indeed $\psi_j$ is the drop in $\prod_{l\le j}(1-\chi_l)$ at step $j$. The product starts at one and ends at $\psi_0$, so taking expectations gives $\sum_{j=0}^M\pi_{ij}=1$ even for overlapping strips. Since $\pi_{i0}\ge0$, no positive unit can create a negative term in the residual.

\begin{proof}[Proof of \Cref{eq:weights}] Let $\varphi_d$ denote the standard Gaussian density. The product rule gives $\Delta_x(\psi_j\varphi_d)=\varphi_d\mathcal D\psi_j$. Integrating against $F$ moves the Laplacian to $F$ in the distributional sense. The linear term contributes zero. In coordinates with first axis $u_i$, the derivative of $|x_1|/2$ jumps from $-1/2$ to $1/2$ at zero. Its second derivative is therefore a unit point mass there. It follows that

\[
 \E[F(X)\mathcal D\psi_j(X)]=\sum_i a_i\int_{u_i^\perp}\psi_j(x)\varphi_d(x)\,\dd x=\sg(0)\sum_i a_i\pi_{ij}.\]

The integral uses volume on the hyperplane. The Gaussian density there factors into $\sg(0)$ in the normal direction and the density of $Z_{u_i}$ along the hyperplane. This proves \Cref{eq:weights} and explains the division by $\sg(0)$ in \Cref{alg:reduce}.

\end{proof}

\smallhead{Controlling the Fitted Weights.}
For $M>0$, write $\bar a_j=\sum_i a_i\pi_{ij}$ and suppose the estimation error is at most $\mu_0/(2M)$. Moving the estimate toward zero by this amount, stopping at zero if necessary, gives
\[
 |\widehat a_j|\le|\bar a_j|,\qquad
 |\widehat a_j-\bar a_j|\le\mu_0/M .
\]
Indeed, $|\widetilde a_j|\le|\bar a_j|+\mu_0/(2M)$ gives the first bound. The second adds the estimation error and the distance moved. Thus $\sum_j|\widehat a_j|\le\sum_i|a_i|\le1$, so rescaling is unnecessary on this event.

\subsection{Fitting Candidate Axes}\label{app:allocate}

\begin{proof}[Proof of \Cref{thm:reduce}]

Fix a representation of $F$ and let $\mu_0$ be as in \Cref{alg:reduce}. We call an index $i$ relevant here if $a_i\ge \mu_0/k$ and $\norm{P_{S^\perp}u_i}\ge \mu_0$. The coefficient matrix of $P$ has Frobenius norm at most $\sqrt d$, and $a_iP(u_i)\ge \mu_0^3/k$ for every relevant $i$. Thus we can apply \Cref{lem:cover} with $P(u)=\norm{P_{S^\perp}u}^2$ to obtain $v_1,\ldots,v_M$, $M\le k$, so that every relevant $u_i$ lies within $\alpha$ of a listed axis.

Use the fractions $\pi_{ij}$ defined above. Since $\sum_{j=0}^M\pi_{ij}=1$, split $a_i E_{u_i}$ into these fractions and add and subtract $a_i\pi_{ij}E_{v_j}$ for each $j\ge1$. Summing over $i$ gives
\[
 F(x)-\ell^\top x
 =\sum_{j=1}^M\Big(\sum_i a_i \pi_{ij}\Big)E_{v_j}(x)
 +\sum_i a_i \pi_{i0}E_{u_i}(x)
 +\sum_i\sum_{j=1}^M a_i \pi_{ij}(E_{u_i}(x)-E_{v_j}(x)).
\]
The three sums separate the tasks of fitting, approximation and error control. We estimate the coefficients in the first sum from the labels using \Cref{eq:weights}, without estimating the individual fractions. The second sum will give $H$ once we bound the weight left far from $S$. The last sum measures the error of moving weights to the listed axes.

By the product rule, $\norm{\nabla \psi_j}\le CM/\sigma$ and $|\Delta_x \psi_j|\le CM^2/\sigma^2$, so the variances in \Cref{alg:reduce} are polynomial in $d,k,1/\sigma$. By the shrinkage bound above, summing $|\widehat a_j-\bar a_j|\norm{E_{v_j}}_2$ over the $M$ candidates gives total $L_2$ error at most $\mu_0/2$ since $\norm{E_{v_j}}_2=1/2$. If the list is empty this error is zero.

\smallhead{The Cost of Moving a Coefficient.}
We now turn to the last sum. Although moving a unit of weight to a distant axis costs more, the corresponding hyperplane puts less Gaussian mass in the strip.

The factor that controls both the assigned weight and the cost of moving it is the axis distance $d_{ij}=\dax(u_i,v_j)$. Indeed, $1-(u_i^\top v_j)^2=d_{ij}^2(1+|u_i^\top v_j|)/2$, so the standard deviation of $v_j^\top Z_{u_i}$ is $\sqrt{1-(u_i^\top v_j)^2}$ and lies between $d_{ij}/\sqrt2$ and $d_{ij}$. For $d_{ij}>0$ the density is therefore at most $1/(\sqrt\pi\,d_{ij})$. Since the rescaled cutoff integrates to $3\sigma$, multiplying the resulting probability bound by the cost $\norm{E_{u_i}-E_{v_j}}_2\le d_{ij}/2$ gives
\[
 \pi_{ij}\le\E[\chi_j(Z_{u_i})]\le\frac{3\sigma}{\sqrt\pi\,d_{ij}},\qquad
 \sum_{j=1}^M \pi_{ij}\norm{E_{u_i}-E_{v_j}}_2
 \le\frac{3M\sigma}{2\sqrt\pi}\le\frac{\mu_0}{2} .
\]
This accounts for every assignment, as coincident axes cost zero. To bound the weight left on a covered axis, note that if some $d_{ij}\le\alpha$, the unassigned fraction satisfies $\pi_{i0}\le\PP(|v_j^\top Z_{u_i}|>\sigma)\le2\exp(-\sigma^2/(2\alpha^2))=\mu_0$. This direct estimate allows bandwidth proportional to $\mu_0/k$ and requires only $\alpha$ of order $\mu_0/(k\sqrt{\log(2/\mu_0)})$.

It remains to approximate the second sum on $S$. First discard unassigned positive terms with $a_i<\mu_0/k$ at total cost at most $\mu_0/2$. For each larger positive term, either discard a covered remainder at cost at most $a_i \mu_0/2$, or move an uncovered remainder to the normalized projection in $S$. In the second case $\norm{P_{S^\perp}u_i}<\mu_0$ and the distance moved is at most $\sqrt2 \mu_0$, so the cost is at most $a_i \mu_0/\sqrt2$. Summing with the weight bound gives a cost of at most $\mu_0/\sqrt2$ for these two cases together. Since all negative remainders already lie in $S$, we keep them unchanged. Hence the remaining network $H$ has the required width, signs, and total weight. If $S=\{0\}$, we obtain $H=0$.

Finally, the linear error is odd while the combined error in the even part is even. By symmetry the two errors are orthogonal under the Gaussian measure, giving
\[
 \norm{F-Q-H}_2^2\le \mu_0^2+\big((3/2+1/\sqrt2)\mu_0\big)^2=\mu^2.
\]
To obtain all the estimates simultaneously, recall that the axis search fails with probability at most $\delta/2$. Conditional on its output, we estimate $d$ coordinates of $\ell$ to accuracy $\mu_0/\sqrt d$ and at most $k$ scalar weights. For each mean, use independent groups large enough that Chebyshev's inequality bounds the chance of exceeding its tolerance by $1/4$. We then take the median of $O(\log(2(d+k)/\delta))$ group means. The median can miss only if at least half the groups miss, so the failure probability is at most $\delta/[2(d+k)]$ per mean \citep{hoeffding1963,hsu2016heavy}. Summing these probabilities and the search failure probability gives at most $\delta$.
\end{proof}

\begin{proof}[Proof of the rank-one bound in \Cref{sec:reduce}]
The matrix based on $Y'$ differs from $\mathcal M(H)$ in each unit direction $e$ by at most $\mu\sqrt{\E[((e^\top X)^2-1)^2]}=\sqrt2\mu$. The fourth moment bound on $Y'$ gives finite entry variances, so independent groups as above give Frobenius error at most $\mu$ with polynomially many samples. Keep the eigenvalue of largest magnitude in the estimated matrix and set all others to zero. Divide the result by $\sg(0)$ and write it as $\widehat b\,uu^\top$. Since the population matrix has rank at most one, each discarded singular value is at most the estimation error. Consequently, truncation increases the operator error by at most a factor of two. To separate the errors in the coefficient and the axis, put $\xi_{\rm rank}=\norm{\widehat b\,uu^\top-b_{\rm sum}vv^\top}_{\op}\le2(1+\sqrt2)\mu/\sg(0)$. The difference has rank at most two, so its trace has magnitude at most $2\xi_{\rm rank}$. For the axis, multiply the difference on the right by $v$ and project onto $u^\perp$. This removes the estimated term and leaves $-b_{\rm sum}(I-uu^\top)v$, giving $|b_{\rm sum}|\sqrt{1-(u^\top v)^2}\le\xi_{\rm rank}$. Combining the two bounds yields
\[
 \norm{\widehat b E_u-b_{\rm sum}E_v}_2
 \le\tfrac12|\widehat b-b_{\rm sum}|+\tfrac12|b_{\rm sum}|\dax(u,v)
 \le(1+1/\sqrt2)\xi_{\rm rank} .
\]
This bound also covers $b_{\rm sum}=0$ and requires no lower bound on its magnitude.
\end{proof}

\subsection{Axis Recovery}\label{app:cover}

\begin{proof}[Proof of \Cref{lem:cover}]
Call an axis with $a_iP(u_i)\ge w_*$ a \emph{target axis}. Since the learner cannot evaluate $P$, it cannot check whether a candidate is close to a target axis. It can still reject candidates far from every true axis. This weaker test suffices because the network has at most $k$ axes. At the initial accuracy $\alpha_{\rm far}=4/85$, we seek a candidate within $\alpha_{\rm far}/8$ of every target axis and reject candidates farther than $\alpha_{\rm far}$ from all true axes. The gap between these radii lets us merge nearby candidates without losing coverage.

The analysis uses the unknown polynomial $P$ in two ways. First, $P$ lets us project onto at most $k$ dimensions while nearly preserving each target tensor. Second, it gives a lower bound on an observable moment that lets a candidate near a target axis pass the test.

\smallhead{Observable Tensor Contractions.}
For a tensor $\mathcal T$ of even order $n\ge2$ and Frobenius norm at most one, let $\mathcal T[x]=\ip{\mathcal T}{x^{\otimes n}}$. Write $\mathrm i=\sqrt{-1}$ and let $\operatorname{Re}$ take the real part. Given a fresh example $(X,Y)$ and an independent $Z\sim\gamma_d$, we estimate $\sum_i a_i \mathcal T[u_i]$ by
\[
  \frac{Y\,\operatorname{Re} \mathcal T[X+\mathrm i Z]}{\sqrt{n!}\,\kappa_n},
  \qquad \kappa_n=\E[\relu(g)\mathrm{He}_n(g)]/\sqrt{n!},\quad g\sim\G(0,1).
\]
Here $\mathrm{He}_n$ denotes the probabilists' Hermite polynomial. To bound the error of this estimator, put $U_{\rm He}=\operatorname{Re}\mathcal T[X+\mathrm i Z]/\sqrt{n!}$. For $n=2j\ge2$ the Gaussian moment identities and bounds of \citet{zheng2026} give
\[
 \kappa_{2j}=\frac{(-1)^{j-1}(2j-3)!!}{\sqrt{2\pi(2j)!}},\qquad
 \E[YU_{\rm He}]=\kappa_n\sum_i a_i\mathcal T[u_i],\qquad
 \E[U_{\rm He}^2]\le2^n,\quad \E[U_{\rm He}^4]\le16^n .
\]
Here $(-1)!!=1$. Linearity in the label extends the single-unit identity to weights of either sign. Since $|\kappa_n|^{-1}=O((n+1)^{5/4})$, Cauchy--Schwarz bounds the estimator's second moment by $4^n\norm Y_4^2/\kappa_n^2$. A label perturbation of $L_2$ norm $\zeta$ changes the expectation by at most $2^{n/2}\zeta/|\kappa_n|$. We can also add a linear term without changing the expectation, since its Hermite coefficient is zero at these orders.

To normalize the weights, set $\bar A_P=A_P/B_P$ and $\lambda_i=a_i P(u_i)/B_P\ge0$. A target axis has weight at least $\lambda_*=w_*/B_P$. For a positive integer $n$, consider the matrix $\sum_i\lambda_i u_i^{\otimes n}(u_i^{\otimes n})^\top$. Its column space contains $u_i^{\otimes n}$ for every target axis because the weights are nonnegative. Two obstacles prevent us from using it directly. The learner does not know $\bar A_P$, and even writing down the matrix would cost $d^{2n}$ when $n$ is of order $\log(2k)$.

To avoid both obstacles, we approximate the column space one tensor factor at a time, starting with the one-row map $\mathsf{C}_0=1$. Let $r_j$ denote the row count of $\mathsf{C}_j$, so $r_0=1$. At step $j$ the map $\mathsf{C}_{j-1}$ has $r_{j-1}\le k$ orthonormal rows. Write $x_i=(\mathsf{C}_{j-1}u_i^{\otimes(j-1)})\otimes u_i$. For each of the $d^h$ tensor coordinates ${\mathbf i}$ consider
\[
 L_{\mathbf i}=\sum_i a_i(u_i^{\otimes h})_{\mathbf i} x_i x_i^\top .
\]
An entry of $L_{\mathbf i}$ is a contraction of order $2j+h$ with a tensor of norm at most one. Because we can evaluate its polynomial recursively from $\mathsf{C}_{j-1}$, we never need an array of size $d^j$. Hence we estimate the horizontal concatenation $L_{\rm all}$ of these matrices to Frobenius error $\zeta_0$. Taking the leading $r_j=\min(k,r_{j-1}d)$ left singular vectors as the columns of $U_j$, we set $\mathsf{C}_j=U_j^\top(\mathsf{C}_{j-1}\otimes I_d)$.

To bound the loss at this step put $R_j=I-U_jU_j^\top$. Since $L_{\rm all}$ has rank at most $k$, the best rank-$k$ approximation to the estimate has error at most $\zeta_0$, and the triangle inequality gives $\norm{R_jL_{\rm all}}_{\mathrm F}\le2\zeta_0$. Contracting the blocks with $\bar A_P$ gives $\sum_i\lambda_i x_i x_i^\top$ by definition of $\lambda_i$. After projection this matrix has rank at most $k$, so its trace is at most $\sqrt k$ times its Frobenius norm. Cauchy--Schwarz over the blocks now gives
\[
 \sum_i\lambda_i\norm{R_jx_i}^2
 \le \sqrt k\left\|\sum_{\mathbf i}(\bar A_P)_{\mathbf i} R_j L_{\mathbf i}R_j\right\|_{\mathrm F}
 \le \sqrt k\norm{\bar A_P}_{\mathrm F}\norm{R_j L_{\rm all}}_{\mathrm F}
 \le 2\sqrt k\,\zeta_0 .
\]
By orthogonality, $\norm{R_jx_i}^2=\norm{\mathsf{C}_{j-1}u_i^{\otimes(j-1)}}^2-\norm{\mathsf{C}_j u_i^{\otimes j}}^2$. Summing over $j$ therefore gives

\[
  \sum_i\lambda_i(1-\norm{\mathsf{C}_nu_i^{\otimes n}}^2)\le2n\sqrt{k}\,\zeta_0 .
\]
Set $\zeta_0=\lambda_*/(128n\sqrt k)$. Since each summand is nonnegative, every target axis has $\norm{\mathsf{C}_nu_i^{\otimes n}}^2\ge63/64$.

\smallhead{From a Tensor Subspace to Individual Axes.}
The preceding projection preserves the target tensors, but we still need individual axes. Using only $\mathsf{C}_n$, we obtain a candidate near any given target $u$ with probability at least $1/(2k)$. Quantities depending on $u$ enter only in the analysis.
Let $ P_{\rm tens}=\mathsf{C}_n^\top \mathsf{C}_n$ and $\rank P_{\rm tens}=r_n\le k$. If $r_n=0$, there is no candidate to return. For $r_n>0$ we sample $z_1,\ldots,z_n$ with density $\norm{ P_{\rm tens} z_\otimes}^2/r_n$ relative to independent standard Gaussians, where $z_\otimes=z_1\otimes\cdots\otimes z_n$. The successive Gaussian contractions of \citet{zheng2026} let us draw these vectors one at a time. Given the preceding vectors, the conditional density of $z$ relative to a standard Gaussian is $z^\top \Sigma_j z$ for a positive semidefinite matrix $\Sigma_j$ of trace one. At each step we compute $\Sigma_j$ from the factors of $\mathsf{C}_n$ in polynomial time and record a unit leading eigenvector of $\Sigma_j$ as a candidate.

For the sampling step, diagonalize $\Sigma_j$ and choose a unit eigenvector with probability equal to its eigenvalue \citep{zheng2026}. In that coordinate draw a uniform sign times $\sqrt{G_1^2+G_2^2+G_3^2}$ for independent standard normals $G_1,G_2,G_3$. Use independent standard normals in the other coordinates of the eigenbasis. Although the random choice determines how we draw the sample, we always record a leading eigenvector as the candidate.

Fix an axis $u$ with $\norm{ P_{\rm tens} u^{\otimes n}}^2\ge63/64$. First imagine sampling from the unit tensor $b=u^{\otimes n}$, whose density is $\ip{b}{z_\otimes}^2=\prod_j(u^\top z_j)^2$. Under this law the indicators $I_j=\ind[|u^\top z_j|\le1]$ are independent Bernoulli variables of mean $b_0=\E[g^2\ind[|g|\le1]]$, $g\sim\G(0,1)$. For every event the sampler probability is at least its probability under $b$ minus $1/8$, all divided by $r_n$. Indeed $b'= P_{\rm tens} b/\norm{ P_{\rm tens} b}$ is a unit tensor in the projected space, so the sampler density is at least $\ip{b'}{z_\otimes}^2/r_n$. The laws for $b$ and $b'$ differ in total variation by at most
\[
 \tfrac12\norm{b-b'}\norm{b+b'}
  =\sqrt{1-\ip b{b'}^2}\le1/8 .
\]
This follows by factoring the difference of the two densities as a difference of squares and applying Cauchy--Schwarz under the product Gaussian law, for which $\E[z_\otimes z_\otimes^\top]=I$.

Under the law for $b$, the factor $(u^\top z_j)^2$ makes small projections on $u$ rare. If all leading eigenvectors stay far from $u$, however, the sampler produces small projections more often. This difference lets us use the count $\sum_j I_j$ to bound the probability of missing $u$ at every step.

To calculate the new probability, condition on the preceding samples. In the underlying Gaussian law write $z_j=gu+z_\perp$ with $g$ independent of $z_\perp$. The conditional average of the density factor $z_j^\top \Sigma_j z_j$ given $g$ is
\[
 g^2 u^\top \Sigma_j u+\tr((I-uu^\top)\Sigma_j)
 =1+(g^2-1)u^\top \Sigma_j u .
\]
To obtain the conditional mean of $I_j$, integrate this expression over $|g|\le1$ against the standard normal density.

This gives conditional mean $b_0+c_0(1-u^\top \Sigma_j u)$, with $c_0=\PP(|g|\le1)-b_0=2\sg(1)$. Among all functions $0\le f\le1$ the contrast $\E[(1-g^2)f(g)]$ is maximized by $\ind[|g|\le1]$, pointwise.

To relate the increase in this mean to the axis distance, take a leading eigenvector $v_j$, put $\rho_{u v_j}=|u^\top v_j|$, and let $\lambda_{\max}$ be its eigenvalue. If $\lambda_{\max}\le1/2$, then $u^\top \Sigma_j u\le1/2$. If the eigenvalue exceeds $1/2$, the remaining eigenvalues sum to $1-\lambda_{\max}$, so $u^\top \Sigma_j u\le\lambda_{\max}\rho_{u v_j}^2+(1-\lambda_{\max})(1-\rho_{u v_j}^2)\le\max\{1/2,\rho_{u v_j}^2\}$. Thus an axis distance greater than $\alpha_0\in(0,1)$ raises the mean by at least $\eta_{\rm bin}=c_0\min\{1/2,\alpha_0^2-\alpha_0^4/4\}$. This spectral bound is sharp over positive semidefinite trace-one matrices in dimension at least two, by a rank-one matrix or equal eigenvalues on a plane.

For $n$ independent trials with success probability $p$, let $B_{n,p}(j)=\PP(\operatorname{Bin}(n,p)\le j)$ be the probability of at most $j$ successes. Use the smallest positive integer $n$ for which some integer $0\le j\le n$ satisfies
\[
  B_{n,b_0}(j)-kB_{n,b_0+\eta_{\rm bin}}(j)\ \ge\ 5/8 .
\]
Under the unit-tensor law the event $\sum I_i\le j$ has probability $B_{n,b_0}(j)$. Under the sampler its probability together with missing the axis at every step is at most $B_{n,b_0+\eta_{\rm bin}}(j)$. To see this, generate each indicator by comparing a fresh uniform draw with its conditional mean before drawing the vector given that indicator. Until the first hit, these indicators dominate independent Bernoulli variables of mean $b_0+\eta_{\rm bin}$ on the same draws. Comparing the two probabilities using the total variation estimate and $r_n\le k$ now gives a hit probability of at least $(B_{n,b_0}(j)-1/8)/k-B_{n,b_0+\eta_{\rm bin}}(j)\ge1/(2k)$. To see why the search for the smallest such order terminates, note that the midpoint count $j=\lfloor n(b_0+\eta_{\rm bin}/2)\rfloor$ and the binomial tail inequality give a strict margin for $n\ge C_{\alpha_0}\log(2k)$ \citep{hoeffding1963}. Thus a finite search suffices, or one may use any order with a verified strict margin.

\smallhead{Testing Candidates.}
Although the sampler finds the target axes with high probability after repetition, it may also return vectors far from every axis. A high even power suppresses these vectors, while $P$ again gives a lower bound on an observable norm for candidates near a target.

Run the construction with $\alpha_0=\alpha_{\rm far}/8$. For a candidate $v$ we estimate the norm of $\mathcal T_j(v)=\sum_i a_i(v^\top u_i)^{2j}u_i^{\otimes h}$. The exponent $2j$ must suppress distant axes while leaving enough of a nearby target to measure. To compare the two effects, put $a=-2\log(1-\alpha_0^2/2)$ and $b=-2\log(1-\alpha_{\rm far}^2/2)$, so $0<a<b$. We have
\[
 \begin{aligned}
 \norm{\mathcal T_j(v)}_{\mathrm F}&\ge\lambda_* e^{-aj}
 &&\text{if $v$ is within $\alpha_0$ of a target axis},\\
 \norm{\mathcal T_j(v)}_{\mathrm F}&\le e^{-bj}
 &&\text{if $v$ is farther than $\alpha_{\rm far}$ from every axis}.
 \end{aligned}
\]

Both bounds follow from $|v^\top u_i|=1-\dax(v,u_i)^2/2$. For the lower bound, the identity $\ip{\bar A_P}{\mathcal T_j(v)}=\sum_i\lambda_i(v^\top u_i)^{2j}$ expresses the contraction as a sum of nonnegative terms, of which the target axis contributes at least $\lambda_*(1-\alpha_0^2/2)^{2j}$. For the upper bound, every inner product is small, so it suffices to use $\norm{u_i^{\otimes h}}_{\mathrm F}=1$ and $\sum_i|a_i|\le1$. Thus the learner can apply the test using only the norm of the estimated tensor.

We choose $j$ to maximize the gap $\lambda_*e^{-aj}-e^{-bj}$. For real $j$ its derivative has the sign of $b e^{-(b-a)j}-a\lambda_*$. This expression decreases through zero at $\log(b/(a\lambda_*))/(b-a)$, so we compare the two adjacent integers, replacing zero by one. The gap is positive at the better choice because $b>a$ makes it positive for all sufficiently large $j$. Testing at the midpoint of the two bounds allows any estimation error strictly below half the gap.

For a single search let $\delta_{\mathrm{axis}}$ bound the chance of missing any target. In $N_{\mathrm{try}}$ independent trials the chance of missing a given target is at most $(1-1/(2k))^{N_{\mathrm{try}}}\le e^{-N_{\mathrm{try}}/(2k)}$. A union bound over the target axes shows that $N_{\mathrm{try}}=\lceil 2k\log(k/\delta_{\mathrm{axis}})\rceil$ trials suffice to cover all targets. Since every passing candidate lies within $\alpha_{\rm far}$ of a true axis, a maximal subset with mutual distances greater than $2\alpha_{\rm far}$ has at most $k$ members and covers each target axis within $2\alpha_{\rm far}+\alpha_0=1/10$. With $\alpha_0=\alpha_{\rm far}/8$ the choice $\alpha_{\rm far}=4/85$ gives precisely this initial radius.

\smallhead{Halving the Radius.}
The list now has at most $k$ axes and covering radius $1/10$. To halve a radius $R$, we change the Gaussian distribution around each center so that the same fixed-accuracy search suffices in the new coordinates.

For a center $v$ and radius $R\le1/10$, set $\mathsf{L}_{v,R}=I-(1-R)vv^\top$. Accept an example with probability $\exp[-(R^{-2}-1)(v^\top X)^2/2]$ and apply $\mathsf{L}_{v,R}^{-1}$ to its input. The acceptance probability is $R$ and the new input is standard Gaussian with ideal label $F(\mathsf{L}_{v,R}\,\cdot)$ \citep{zheng2026}. A transformed unit has axis $u'=\mathsf{L}_{v,R}u/\norm{\mathsf{L}_{v,R}u}$, weight $a'=a\norm{\mathsf{L}_{v,R}u}$, and polynomial $P'(u')=P(\mathsf{L}_{v,R}^{-1}u')R^h/B_P$ of tensor norm at most one. If $aP(u)\ge w_*$, use $\lambda_*=w_*R^h/B_P$ when $h\ge2$, and $\lambda_*=w_*R/B_P$ when $h=0$. An original axis within $R$ of $v$ has $|v^\top u'|\ge0.70$, using $\norm{P_{v^\perp}u}\le R$ and $|v^\top u|\ge1-R^2/2$. Among the candidates that pass the test, keep all $y$ with $|v^\top y|\ge0.60$.

In fact the acceptance weight replaces the variance of $v^\top X$ by $R^2$ and leaves the orthogonal coordinates unchanged. For the new polynomial the weighted value is
\[
 a'P'(u')=\frac{aP(u)}{B_P} R^h\norm{\mathsf{L}_{v,R}u}^{1-h}.
\]
Since $R\le\norm{\mathsf{L}_{v,R}u}\le1$, the two stated thresholds follow. The filter also preserves coverage because a candidate near the transformed target has inner product of magnitude at least $0.70-\alpha_0>0.60$ with $v$.

We next bound the error after mapping a candidate back to the original coordinates. Orient the candidate $y$ toward $v$ and choose the sign of its nearby true axis $z$ so that $\norm{y-z}\le\alpha_{\rm far}$. Then $c_y=v^\top y\ge0.60$ and $c_z=v^\top z\ge0.60-\alpha_{\rm far}>0$. Multiplying $\mathsf{L}_{v,R}^{-1}y$ by $R/c_y$ gives $v+RP_{v^\perp}y/c_y$, whose norm is at least one. The same holds for $z$. Before normalization the distance between these vectors is
\[
 \frac{R}{c_yc_z}\norm{c_z y-c_y z}
 =\frac{R}{c_yc_z}\norm{(yz^\top-zy^\top)v}
 \le\frac{R}{c_yc_z}\sqrt{1-(y^\top z)^2}.
\]
Indeed, in the plane spanned by $y,z$, the skew-symmetric matrix has off-diagonal entries of magnitude $\sqrt{1-(y^\top z)^2}$ and vanishes on the orthogonal complement. This magnitude is at most $\norm{y-z}$. Normalization cannot increase the distance because for unit $u,u'$ and lengths $a,b\ge1$,
\[
 \norm{au-bu'}^2=(a-b)^2+ab\norm{u-u'}^2\ge\norm{u-u'}^2.
\]
Thus the inverse map multiplies the error by at most $L_R=R/[0.60(0.60-\alpha_{\rm far})]$.

We now pool the candidates from all centers. Each lies within $L_R\alpha_{\rm far}$ of a true axis, so two candidates more than $2L_R\alpha_{\rm far}$ apart cannot correspond to the same axis. A maximal subset with this spacing has size at most $k$. By maximality, each discarded candidate is within $2L_R\alpha_{\rm far}$ of a selected one. Every target had a candidate within $L_R\alpha_0$, so the new covering radius is at most $L_R(2\alpha_{\rm far}+\alpha_0)<R/2$. Starting at $1/10$, we repeat until the radius is at most $\alpha$.

To bound the cost, observe that all moments have order $O(h+\log(2k/\lambda_*))$ and that the number of entries and trials is polynomial for fixed $h$. Under acceptance, an original $L_2$ label error $\zeta$ becomes at most $\zeta/\sqrt R$, and the fourth norm grows by at most $R^{-1/4}$. Thus the contraction bound permits a computable error $\zeta_h>0$ with $\zeta_h^{-1}=\poly_h(d,k,B_P,1/w_*,1/\alpha)$ for labels of bounded fourth norm. Choose this tolerance before the first call using the smallest radius.

Including the initial search gives at most $J=1+k\lceil\log_2(1/\alpha)\rceil$ searches, so we use $\delta_{\mathrm{axis}}=\delta/(3J)$ above. Divide another $\delta/3$ among all scalar moment estimates, using the independent groups and medians of \Cref{app:allocate}. Reserve the last $\delta/3$ for rejection sampling. To get $n$ accepted examples at rate $R$ with failure at most $\delta_{\rm batch}$, allow $\lceil 8(n+\log(1/\delta_{\rm batch}))/R\rceil$ draws by the binomial tail bound \citep{hoeffding1963}. Here $\delta_{\rm batch}$ is $\delta/3$ divided by the maximum number of batches. Abort with an empty list if a cap is exceeded or a merged list has more than $k$ axes. These bounds hold conditional on earlier choices because each step uses fresh randomness. A union bound gives failure at most $\delta$, and the total cost is polynomial in the stated parameters, including $\log(2/\delta)$.
\end{proof}

\section{Proofs for Residual Learning}\label{app:scale}

We prove \Cref{lem:affine,lem:detect,lem:stop,lem:predict} in order. The first two concern the exact residual $H$. The third shows that the same search works with $Y'=F(X)-Q(X)$, and the fourth converts the stopping condition into a bound on prediction error. We then combine these guarantees to prove \Cref{thm:general}.

\subsection{An Affine Approximation at One Scale}\label{app:affine}

First consider one run of \Cref{alg:train} at risk level $\varepsilon$. We allow failure probability $1/16$ for each of four steps, namely the reduction, the matrix estimates, the regression estimates and the final feature sampling. The bounds below hold conditional on success of the preceding steps.

Fix $\varepsilon_0=c\varepsilon$ for a sufficiently small absolute $c$ and put $K=\min(d,r)$. If $K=0$, \Cref{thm:reduce} with $\mu=\sqrt\varepsilon$ and failure bound $1/16$ suffices. When $K>0$, the residual labels $Y'=F(X)-Q(X)$ satisfy $\norm{Y'-H(X)}_2\le\mu$, where $H=\sum_i b_i E_{\tilde u_i}$ as in \Cref{thm:reduce}. We omit zero terms and keep $\mu$ as a parameter until we know how accurately the three tests must estimate their matrices.

To explain the choice of moments, first consider a single iteration with exact expectations. Given a subspace $W$ with $\dim W\le K$, write $\Pi=I_d-P_W$, $w=P_WX$ and $z=\Pi X$. The projected subspace $\Pi S$ changes with $W$, while $S$ stays fixed. The components $w,z$ are independent standard Gaussians on their respective spaces. For each $\tilde u_i$ put
\[
 p_i=\norm{P_W\tilde u_i},\qquad q_i=\norm{\Pi\tilde u_i},\qquad
 L_i(t)=\min\{(tq_i)^2/p_i,\ p_i^2/(tq_i)\},
\]where $L_i(t)=0$ if $p_i q_i=0$. Thus $p_i^2+q_i^2=1$.

All three tests use the same Gaussian identity \citep{price1958,voigtlaender2021}. For a measurable function $f$ of polynomial growth and $t>0$,
\begin{equation}
 t\,\frac{\dd}{\dd t}\E[f(w,tz)]
 =\tr\E[f(w,tz)(zz^\top-\Pi)].
 \label{eq:logtrace}
\end{equation}
Indeed, at fixed $y=tz$, differentiating the log density of $y$ on $W^\perp$ with respect to $\log t$ gives $\norm y^2/t^2-\dim W^\perp=\tr(zz^\top-\Pi)$. On compact subintervals of $t>0$ a polynomial times a Gaussian density dominates the differentiated integrand. Thus we need no smoothness of $f$. If $W^\perp=\{0\}$, both sides vanish.
We first prove \Cref{lem:affine}. Here we need no lower bound on $v_W=\E[\Var(H(X)\mid w)]$. We only assume that the slope and squared-label tests have found no direction. The following estimate converts a small signed trace into a bound on the sum of the individual approximation errors.

Recall $M(t)=\E[H(w+tz)(zz^\top-\Pi)]$ and $\Delta_t=M(2t)/2-M(t)$. Positive and negative terms in $\tr\Delta_t$ can cancel. We therefore bound the negative terms separately.
\begin{lemma}\label{lem:curvaturetrace}
For $t\ge1$, let $\kappa_0=2/\sqrt5-1/\sqrt2$. If $\sum_{b_i<0}|b_i|L_i(t)\le\beta$, then
\[
  \sum_i |b_i| L_i(t)
  \le \frac{K\norm{\Delta_t}_{\op}/\sg(0)+(1+\kappa_0)\beta}{\kappa_0}.
\]

\end{lemma}
\begin{proof}
For one unit, $\E[E_{\tilde u_i}(w+tz)]=\sg(0)\sqrt{p_i^2+t^2 q_i^2}$. By \Cref{eq:logtrace}, its contribution to $\tr M(t)$ before weighting is $\sg(0)(tq_i)^2/\sqrt{p_i^2+t^2 q_i^2}$. Put $a=p_i$, $b=tq_i$. Subtracting at the two scales and rationalizing gives the contribution to $\tr\Delta_t$ as $\sg(0)b_i$ times
\[
 \kappa(a,b)=b^2\left(\frac{2}{\sqrt{a^2+4b^2}}-\frac{1}{\sqrt{a^2+b^2}}\right)
 =\frac{3a^2b^2}{\sqrt{a^2+4b^2}\sqrt{a^2+b^2}(2\sqrt{a^2+b^2}+\sqrt{a^2+4b^2})}.
\]
For $ab>0$, normalize $\max(a,b)$ to one by homogeneity. Then $L_i(t)$ scales in the same way as $\kappa$, and for the normalized pair the minimum is $a^2b^2$. The denominator increases in each argument. On the two closed edges the minimum is $3$ at $(1,0)$ and the maximum occurs at $(1,1)$, giving the sharp bounds $\kappa_0 L_i(t)\le\kappa(a,b)\le L_i(t)$. Both sides vanish if $ab=0$.

By independence, each unit contributes only along $\Pi\tilde u_i$, so $\Delta_t$ has range in $\Pi S$ and rank at most $K$. The negative terms in $\tr(\Delta_t)/\sg(0)$ have total magnitude at most $\beta$. Hence

\[
 \kappa_0\sum_{b_i>0}|b_i|L_i(t)
 \le \tr(\Delta_t)/\sg(0)+\beta
 \le K\norm{\Delta_t}_{\op}/\sg(0)+\beta .
\]
Adding at most $\kappa_0\beta$ for the negative terms and dividing by $\kappa_0$ gives the claim.
\end{proof}

\begin{proof}[Proof of \Cref{lem:affine}]
We next use the kernel bound to space the scales as closely as possible while keeping each negative term significant at most once. Fix $0<\beta<1/\sqrt2$ as a threshold for the contribution of a single axis and consider two consecutive scales $t,At$ with $A\ge1$ and $t\ge1$. For an index $i$ with $p_iq_i>0$, set $x=tq_i/p_i$. Since $p_i^2+q_i^2=1$, the smaller of its two contributions is
\[
 \min\{L_i(t),L_i(At)\}
   =\frac{\min\{x^2,1/(Ax)\}}{\sqrt{1+(x/t)^2}} .
\]
After division by the common denominator, the first branch increases in $x$ and the second decreases. They meet at $x=A^{-1/3}$, so the largest possible common contribution is $(A^{4/3}+t^{-2}A^{2/3})^{-1/2}$. This value is attained whenever $W$ and $W^\perp$ both contain a unit vector, by choosing the two projection lengths in the ratio $q_i/p_i=A^{-1/3}/t$. If either space is trivial, all these contributions vanish.

For the grid optimality claim, assume both spaces are nonzero. For $0<\beta<1/\sqrt2$ the largest common contribution exceeds $\beta$ at $A=1$ and decreases strictly as $A$ grows. The smallest ratio $A_\beta(t)$ that makes it at most $\beta$ is the positive solution of $A^{4/3}+t^{-2}A^{2/3}=\beta^{-2}$. Solving the quadratic in $A^{2/3}$ gives the grid
\begin{equation}
 t^{(0)}=1,\qquad
 t^{(j+1)}=t^{(j)} A_\beta(t^{(j)}),\qquad
 A_\beta(t)=\left(\frac{2\beta^{-2}}{t^{-2}+\sqrt{t^{-4}+4\beta^{-2}}}\right)^{3/2}.
 \label{eq:nextscale}
\end{equation}
For a fixed axis, $L_i(t)$ increases and then decreases, so controlling adjacent pairs controls every pair. Since the defining equation also makes $A_\beta(t)$ increasing in $t$, induction shows that any increasing grid starting at one with the same guarantee for every unit axis has $j$th scale at least $t^{(j)}$. Thus \Cref{eq:nextscale} minimizes the largest of the $r+1$ scales under this condition. At finite $t$ one has $A_\beta(t)<\beta^{-3/2}$, with equality in the limit $t\to\infty$. Hence $\beta^{-3/2}$ is the least fixed ratio valid for every starting scale, and $t^{(r)}<\beta^{-3r/2}$ for $r\ge1$.
\smallhead{Choosing the Curvature Threshold.}
The choice of scale controls a difference of moments. To turn that bound into a prediction about the label, we approximate each unit by an affine function of scale. We need a small error both at $t$ and on average over a longer interval starting at $t$. We choose the averaging distribution now so that we can later use the same average to eliminate the unknown slope.

There are at most $M_*=2^r$ intercepts. To force a change in distance even if the slope is unknown, we use $2M_*$ equally spaced multipliers starting at one. Take the spacing to be $2c_*$, where $c_*=10/7$ gives the margin derived below. The last multiplier is then $B=1+c_*(4M_*-2)$. Let $A_{\rm sc}$ be uniform on these points. Its second moment controls the average approximation error. Since $A_{\rm sc}=1+(B-1)j/(2M_*-1)$ for a uniform index $j\in\{0,\ldots,2M_*-1\}$, the usual sums of $j$ and $j^2$ give

\[
 \mathcal B_2=\E[A_{\rm sc}^2]=B+\frac{4M_*-1}{6(2M_*-1)}(B-1)^2<B^2.
\]
Using $\mathcal B_2$ in place of the worst-case $B^2$ permits a larger curvature tolerance and hence smaller scales.
Set $m_0=3\sg(0)\varepsilon_0/(16M_*)$, $\beta=\kappa_0 m_0/(10\sg(0) \mathcal B_2)$, and $t_{\max}=B t^{(r)}$ from \Cref{eq:nextscale}. Each negative term has $L_i(t)>\beta$ at most once on this grid. With at most $r$ such axes and $r+1$ scales, some $t$ has $L_i(t)\le\beta$ for every negative term. Since $\sum_i|b_i|\le1$, \Cref{lem:curvaturetrace} applies at this $t$.

If $\norm{\Delta_t}_{\op}\ge (1-\kappa_0)m_0\kappa_0/(10K\mathcal B_2)$, the slope test succeeds. If it fails, the trace bound lets us approximate each term by an affine function of the scale multiplier. For any $1\le a_{\rm sc}\le B$, write $A_i=\tilde u_i^\top w$ and $B_i=t \tilde u_i^\top z$, which are independent centered Gaussians with standard deviations $p_i$ and $tq_i$. To approximate $|A_i+a_{\rm sc} B_i|/2$, we use the sign of the summand with larger standard deviation at $a_{\rm sc}=1$. This gives the affine function
\[
 \frac12
 \begin{cases}
 |A_i|+a_{\rm sc}\,\sgn(A_i)B_i, & tq_i\le p_i,\\
 \sgn(B_i)A_i+a_{\rm sc}|B_i|, & tq_i>p_i .
 \end{cases}
\]
Since each approximation is bounded above by $E_{\tilde u_i}(w+a_{\rm sc} tz)$, its mean absolute error equals the difference of the means. Dividing by $\sg(0)$, the two errors are respectively
\[
 \sqrt{p_i^2+a_{\rm sc}^2t^2q_i^2}-p_i\le a_{\rm sc}^2 L_i(t)/2,\qquad
 \sqrt{p_i^2+a_{\rm sc}^2t^2q_i^2}-a_{\rm sc} t q_i\le L_i(t)/(2a_{\rm sc}).
\]
Rationalizing each difference gives these bounds in terms of the same quantity that appears in the trace. We can therefore sum the errors even though the coefficients have different signs. Substituting the failed test bound and our choice of $\beta$ into \Cref{lem:curvaturetrace}, we see that the two terms in the numerator are at most $(1-\kappa_0)\beta$ and $(1+\kappa_0)\beta$, respectively. Thus $\sum_i|b_i|L_i(t)\le2\beta/\kappa_0$. Multiplying by $\sg(0)a_{\rm sc}^2/2$ gives mean error at most $a_{\rm sc}^2m_0/(10\mathcal B_2)$.

\smallhead{A Finite Set of Intercepts.}
For a fixed comparison scale $t$, the line in \Cref{sec:general} has intercept $I_0$ and slope $G_t$ with respect to $a_{\rm sc}t$. Collecting the constant and linear terms above gives
\[
 \begin{aligned}
 I_0(w,z)&=\tfrac12\sum_{p_i\ge tq_i} b_i |A_i|
             +\tfrac12\sum_{p_i<tq_i} b_i\sgn(B_i)A_i,\\
 G_t(w,z)&=\tfrac1{2t}\sum_{p_i\ge tq_i} b_i\sgn(A_i) B_i
             +\tfrac1{2t}\sum_{p_i<tq_i} b_i|B_i|.
 \end{aligned}
\]
For fixed $w$, only the second sum in $I_0$ depends on $z$. Its signs could give as many as $2^k$ intercepts. If the squared-label test fails to find a direction, we can replace $I_0$ by an intercept $I$ using at most $r$ signs while keeping the same slope $G_t$.

Set $\Delta_{\rm proj}=c m_0$, $b_*=c m_0\Delta_{\rm proj}^2/[(r+1)^2 t_{\max}]$ and $\rho=b_*/2$. We relate the observed scale to $W^\perp$ directly. Write $h_\rho=H(\rho w+z)$. Both $|h_\rho-H(z)|$ and $\rho|\ip{w}{\nabla H(\rho w+z)}|$ are bounded almost surely by $\rho\sum_i|b_i||\tilde u_i^\top w|/2$, whose $L_2$ norm is at most $\rho/2$. Apply \Cref{eq:logtrace} to $H(\rho w+tz)^2$ at $t=1$. Differentiating the square and using homogeneity gives
\[
 \begin{aligned}\tr\E[h_\rho^2(zz^\top-\Pi)] &
 =2\E[h_\rho\ip{z}{\nabla H(\rho w+z)}]
 \\&=2\E[h_\rho(h_\rho-\rho\ip{w}{\nabla H(\rho w+z)})]
 \ge 2\norm{h_\rho}_2(\norm{h_\rho}_2-\rho/2).\end{aligned}
\]
Here $H$ is piecewise linear and $\rho w+z$ has a density, so the gradient exists almost surely. The Lipschitz bound gives an integrable bound on the difference quotients near $t=1$. If $\norm{H(z)}_2\ge b_*$, then $\norm{h_\rho}_2\ge3b_*/4$. The trace is then at least $3b_*^2/4$, so the rank bound $K$ gives operator norm at least $3b_*^2/(4K)$.

Now suppose that $\norm{H(z)}_2<b_*$. We use this bound to show that little positive weight remains far from the negative projected axes. For $q_i>0$ let $\bar u_i=\Pi\tilde u_i/q_i$ be the unit representative of the projected axis. Since $E_{\tilde u_i}(z)=q_i E_{\bar u_i}(z)$, the coefficient on this axis becomes $b_i q_i$. Write $\nu_1,\ldots,\nu_s$ for unit representatives of the distinct negative projected axes among the $\bar u_i$ with $b_i<0$, so $s\le r$. The positive terms we must control are precisely those in the index set $\mathcal J$ defined by $b_i>0$, $q_i>0$ and $\dax(\bar u_i,\nu_j)>\Delta_{\rm proj}$ for every $j$.

Take an independent copy $z'$ of $z$ and let $\tau=c\Delta_{\rm proj}/(r+1)\le1$. The identity $|a+b|+|a-b|=2\max\{|a|,|b|\}$ gives
\[
 H(z+\tau z')+H(z-\tau z')-2H(z)
 =\sum_{i:q_i>0}b_iq_i D_\tau(\bar u_i),\qquad
 D_\tau(n)=(\tau|n^\top z'|-|n^\top z|)_+ .
\]
For any unit $n\in W^\perp$, applying the same identity to $E_n$ and using $z\pm\tau z'\sim\G(0,(1+\tau^2)\Pi)$ gives $\E[D_\tau(n)]=2\sg(0)(\sqrt{1+\tau^2}-1)\ge\sg(0)\tau^2/2$.

On the event $\mathcal E$ that $D_\tau(\nu_j)=0$ for all $j$, every summand is nonnegative. To bound the loss from restricting to $\mathcal E$, fix $i\in\mathcal J$. The covariance determinant of $(\bar u_i^\top z,\nu_j^\top z)$ is $1-(\bar u_i^\top\nu_j)^2\ge\dax(\bar u_i,\nu_j)^2/2$, so its density is at most $C/\Delta_{\rm proj}$. Given $z'$, both differences can be positive only in a rectangle with half-widths $\tau|\bar u_i^\top z'|$ and $\tau|\nu_j^\top z'|$. Multiplying its probability bound by $\tau|\bar u_i^\top z'|$ gives, after averaging,
\[
 \E[D_\tau(\bar u_i)\ind[D_\tau(\nu_j)>0]]
 \le \frac{C\tau^3}{\Delta_{\rm proj}}\E[|\bar u_i^\top z'|^2|\nu_j^\top z'|]
 \le \frac{C\sqrt3\,\tau^3}{\Delta_{\rm proj}} .
\]
Summing over $s\le r$ costs at most $\sg(0)\tau^2/4$ for a sufficiently small constant in $\tau$. Thus each $i\in\mathcal J$ contributes at least $\sg(0)b_iq_i\tau^2/4$ in expectation on multiplying by $\ind[\mathcal E]$. By the triangle inequality and homogeneity,
\[
 \frac{\sg(0)\tau^2}{4}\sum_{i\in\mathcal J}b_iq_i
 \le \E[|H(z+\tau z')+H(z-\tau z')-2H(z)|]
 \le (2\sqrt{1+\tau^2}+2)\norm{H(z)}_2\le5b_* .
\]

For $i\in\mathcal J$ with $p_i<tq_i$, the mean absolute intercept is at most $b_i p_i/2\le tb_iq_i/2$. Thus deleting these terms from the intercept costs at most $C t_{\max}(r+1)^2\Delta_{\rm proj}^{-2}b_*$. For the remaining terms we replace $\sgn(\tilde u_i^\top z)$ by the sign of the nearest negative projected axis, oriented toward $\bar u_i$. For unit normals making angle $\omega$, a standard Gaussian gives opposite signs with probability $\omega/\pi$ \citep{goemans1995}. Here $2\sin(\omega/2)\le \Delta_{\rm proj}$, so the probability is at most $C \Delta_{\rm proj}$, independently of $w$. Each sign error costs $|b_i A_i|$, so their combined mean cost is at most $C\Delta_{\rm proj}\sum_i |b_i|p_i\le C\Delta_{\rm proj}$. Choose the constants in $\Delta_{\rm proj}$ and then $b_*$ so that both errors together cost at most $2m_0/5$. Grouping the terms by their new signs gives a function $b(w)$ and vectors $\theta_j\in W$ such that
\begin{gather*}
 I(w,z)=b(w)+\sum_{j=1}^s\sgn(\nu_j^\top z)\theta_j^\top w,\qquad
 b(0)=0,\quad \operatorname{Lip}(b)+\sum_j\norm{\theta_j}\le1,\\
 \E[|H(w+a_{\rm sc} t z)-I(w,z)-a_{\rm sc} tG_t(w,z)|]\le 2m_0/5+a_{\rm sc}^2m_0/(10\mathcal B_2)
 \qquad(1\le a_{\rm sc}\le B).
\end{gather*}
Here $\operatorname{Lip}(b)$ is the Lipschitz constant of $b$. The function $b$ sums the first group's intercepts, and $\theta_j$ sums the vectors $(b_i/2)P_W\tilde u_i$ assigned to $\nu_j$, with signs chosen to match orientations. Only the intercepts changed, so the slope still includes every original term. Combining the two approximation errors now shows that the error is at most $m_0/2$ both at $a_{\rm sc}=1$ and on average for an independent $a_{\rm sc}=A_{\rm sc}$. Taking $U_t=tA_{\rm sc}$ gives both assertions for the same $I$ and $G_t$.
\end{proof}

\subsection{Detecting a Change in Mean Distance}\label{app:distance}

In \Cref{lem:detect} the first two tests may already give the desired matrix. To handle the remaining case, we prepare a finite family of distance tests and prove a lower bound valid for every member of the family. For fixed $w$, the $2^r$ sign choices in $I(w,z)$ give a short list of intercepts, but searching over arbitrary lists of this length would take time exponential in $2^r$. We avoid this cost by rounding just the $r+1$ numbers that generate the list, separately near each point of a mesh in $W$.

To keep the mesh finite, we first bound how much variance lies outside a large box. We use the Gaussian Poincar\'e inequality in the form $\Var(f(Z))\le\E[\norm{\nabla f(Z)}^2]$ for a Lipschitz function of a standard Gaussian $Z$ \citep{ledoux2001concentration}. For each fixed $w$, the map $z\mapsto H(w+z)$ has Lipschitz constant at most $1/2$. Thus even when we omit some $w$ values, the variance lost is at most one quarter of their probability.

We restrict $w$ to the coordinate box of radius $R=\sqrt{2\log(2(K+1)/\varepsilon_0)}$. The complement has probability at most $2K\exp(-R^2/2)\le \varepsilon_0$ and therefore contributes at most $\varepsilon_0/4$ to $v_W$. On a rectangular mesh of side $c m_0/\sqrt{K+1}$, let the hat function $\phi_j$ equal one at mesh point $j$ and zero at every other mesh point, with multilinear interpolation on each cell. Take the origin as a grid point. Along each coordinate, a hat meeting the box has its center within one mesh step of $[-R,R]$. Thus in every dimension $\dim W\le K$ the number of such hats is at most
\[
 J=\left(2\left\lceil\frac{R\sqrt{K+1}}{c m_0}\right\rceil+3\right)^K .
\]
Here $c$ is the mesh constant above. We use this same upper bound throughout, even when $W=\{0\}$ and the only hat is the constant one. The hats sum to one on the box and at most one elsewhere, and each support has diameter $O(c m_0)$.

Pad the list of $\theta_\ell$ with zeros if $s<r$. For $w$ and the center $w_j$ of a hat whose support contains $w$, the change in any signed sum of intercepts is at most $(\operatorname{Lip}(b)+\sum_\ell\norm{\theta_\ell})\norm{w-w_j}\le\norm{w-w_j}$. Thus we can round all intercepts on that support at once.

At $w_j$ we need only the values $b(w_j)$ and $\theta_\ell^\top w_j$. To approximate them, enumerate $r+1$ scalars $b',\theta'_1,\ldots,\theta'_r$ in $[-2R\sqrt{K+1}-1,2R\sqrt{K+1}+1]$ with spacing $cm_0/(r+1)$. Each choice determines the set $D=\{b'+\sum_{\ell=1}^r \iota_\ell \theta'_\ell\mid \iota_\ell=\pm1\}$. Rounding the values at the center gives a choice $D_j$ within $m_0/2$ of every intercept on the support of $\phi_j$. To compare the resulting distances across scales, define $\mathcal A(u)=\sum_j\E[\phi_j(w)\dist(H(w+uz),D_j)]$ and the weighted slope contribution $\bar G_t=t\,\E[\sum_j\phi_j(w)|G_t(w,z)|]$.

\smallhead{A Lower Bound at Scale One.}
The affine approximation controls distance to the intercepts up to an error that depends on the slope. To compare scales, we first need a lower bound at scale one for \emph{any} set of this size. Variance alone cannot give such a bound because a discrete variable with positive variance could lie entirely in the set. For this step we use the fact that the label is a Lipschitz function of a Gaussian vector.
\begin{lemma}\label{lem:meandistance}
For each fixed $w$ and each nonempty $D\subset\R$ with $|D|\le M_*$,
\[
 \E_z[\dist(H(w+z),D)]\ge \frac{2\sg(0)}{M_*}\Var_z(H(w+z)).
\]
\end{lemma}
\begin{proof}
Fix $w$ and put $f(z)=H(w+z)$. To compare two independent labels, set $P_D(y)=\int_0^y\dist(x,D)\,\dd x$. If $a<b$ and $L=b-a$, the intervals of radius $v$ around the points of $D$ cover length at most $2M_*v$. Integrating the uncovered length gives
\[
 P_D(b)-P_D(a)\ge\int_0^{L/(2M_*)}(L-2M_*v)\,\dd v=L^2/(4M_*).
\]
For an independent copy $z'$ of $z$, the expected squared gap between $f(z)$ and $f(z')$ is $2\Var_z(f(z))$. The preceding inequality therefore gives the first bound below. The second is the Gaussian comparison inequality of \citet{pisier1986} applied to $P_D\circ f$ with absolute loss,
\[
 \frac{\Var_z(f(z))}{2M_*}
 \le \E[|P_D(f(z))-P_D(f(z'))|]
 \le \frac{\pi}{2}\E[\dist(f(z),D)\,|\ip{\nabla f(z)}{z'}|].
\]
To see why the comparison applies here, follow the path $z\cos\theta+z'\sin\theta$ for $0\le\theta\le\pi/2$. Its position and velocity are independent standard Gaussians on $W^\perp$ at each angle. The composition is absolutely continuous along the path, with derivative given almost everywhere by the chain rule. Integrating the absolute derivative gives the stated bound. Conditional on $z$, the mean absolute inner product is $\sqrt{2/\pi}\norm{\nabla f(z)}\le 1/\sqrt{2\pi}$. Substituting this and rearranging proves the claim.

\end{proof}

\begin{proof}[Proof of \Cref{lem:detect}]
Fix $W$ with $\dim W\le K$ and $v_W>\varepsilon_0$. If a slope or squared-label matrix meets its threshold, its range lies in $\Pi S$ by Gaussian independence. Otherwise \Cref{lem:affine} supplies $t,I,G_t$. Choose the local sets $D_j$ by rounding this $I$ as above. Apply \Cref{lem:meandistance} to $D_j$ for each $w$ in the support of $\phi_j$. Since the hats sum to one on the box, the weighted average includes all but at most $\varepsilon_0/4$ of the variance. Thus $v_W>\varepsilon_0$ gives $\mathcal A(1)\ge3\sg(0)\varepsilon_0/(2M_*)=8m_0$.

\smallhead{Eliminating the Unknown Slope.} The unknown slope enters both the distance at $t$ and the average over larger scales. Comparing these two quantities removes it.

At $t$ the affine approximation costs at most $m_0/2$ in mean absolute error. Rounding the intercept adds at most $m_0/2$, so $\mathcal A(t)\le \bar G_t+m_0$.
For small $\bar G_t$, this already separates the two scales. When $\bar G_t$ is large, however, varying the scale moves the affine label through a long interval. We exploit this movement by averaging over scales so that the label must often be far from the finite set of intercepts.

We need a one-dimensional analogue of the planar location game of \citet{haimovich1988}. On an interval $[a,b]$, the largest guaranteed mean distance to $M$ freely chosen centers is $(b-a)/(4M-2)$. To see this, put $2M$ equally spaced sites on the interval including its endpoints, with spacing $g=(b-a)/(2M-1)$. Assign each site to a nearest center, breaking ties leftward. Each nonempty cluster consists of consecutive sites. If its size is $l\ge2$, the two endpoints alone contribute at least $(l-1)g$ to the sum of distances, and for $l=1$ the same lower bound is zero. Summing over at most $M$ clusters and dividing by the number of sites gives mean distance at least $g/2$ under the uniform law. Conversely, the odd sites and the even sites each form a set of $M$ centers. At every point of the interval the distances to these two sets sum to $g$, so for each law at least one of the two sets has mean distance at most $g/2$.

To apply this calculation, take $U_t=tA_{\rm sc}$ independently of $w,z$. Conditional on $w,z$, the affine values $I(w,z)+U_tG_t(w,z)$ are equally spaced across an interval of length $(B-1)t|G_t|$. By the preceding distance bound, we get an average of at least $c_*t|G_t|$ for each $D_j$. The change from the affine values to the actual labels costs at most $m_0/2$ on average. Weighting by the hats and allowing $m_0$ for the combined errors gives $\E[\mathcal A(U_t)]\ge c_*\bar G_t-m_0$. Combining this with $\mathcal A(t)\le \bar G_t+m_0$ and $\mathcal A(1)\ge8m_0$ cancels $\bar G_t$ and gives
\begin{equation}
 (c_*-1)\mathcal A(1)-c_*\mathcal A(t)+\E[\mathcal A(U_t)]\ \ge\ m_0 .
 \label{eq:scalecontrast}
\end{equation}
In detail, the coefficient of $\bar G_t$ cancels because the upper bound on $\mathcal A(t)$ is multiplied by $-c_*$ and the lower bound on the average contains $c_*\bar G_t$. The remaining terms give
\[
 8(c_*-1)m_0-c_*m_0-m_0=(7c_*-9)m_0.
\] Thus $c_*=10/7$ is the smallest coefficient giving margin $m_0$ from these bounds, and $B=1+c_*(4M_*-2)$ is the smallest span factor giving this coefficient from cardinality alone.

\smallhead{Finding a Matrix with Large Norm.}
Since the coefficients on the left of \Cref{eq:scalecontrast} sum to zero, a constant $\mathcal A$ would make the left side vanish. To turn the resulting variation in $\mathcal A$ into a lower bound on a matrix norm, we differentiate the Gaussian density.

We first identify the matrix whose trace equals this derivative and then select finitely many scales at which to estimate it. Center the distance by $\psi_D(y)=\dist(y,D)-\dist(0,D)$ and set
\[
 M_{j,D}(u)=\E[\phi_j(w)\psi_D(H(w+uz))(zz^\top-\Pi)].
\]
Centering leaves the matrix unchanged by independence of $w,z$, and its range lies in $\Pi S$ as before. Since $|\psi_D(y)|\le|y|$, \Cref{eq:logtrace} applies to each summand even at the corners of the distance function. Thus $\mathcal A_{\log}(x)=\mathcal A(e^x)$ satisfies $\mathcal A_{\log}'(x)=\sum_j\tr M_{j,D_j}(e^x)$.

Write the left side of \Cref{eq:scalecontrast} as
\[
 (c_*-1)(\mathcal A(1)-\mathcal A(t))+\E[\mathcal A(U_t)-\mathcal A(t)] .
\]
The two differences are integrals of $\mathcal A_{\log}'$ over log-scale intervals of lengths $\log t$ and $\log(U_t/t)$. The extra factor $c_*-1$ lies in $(0,1)$.

Since $(c_*-1)\log t+\E[\log(U_t/t)]\le\log t+\log B\le\log t_{\max}$, \Cref{eq:scalecontrast} forces $|\mathcal A_{\log}'(x)|\ge m_0/\log t_{\max}$ at some $x\in[0,\log(Bt)]$. This derivative is a sum of at most $J$ traces. At least one trace has magnitude at least $m_0/(J\log t_{\max})$. Each matrix is symmetric of rank at most $K$, so its trace has magnitude at most $K$ times its operator norm. Therefore some $j$ and some $u\in[1,Bt]$ satisfy $\norm{M_{j,D_j}(u)}_{\op}\ge\lambda$, where $\lambda=m_0/(JK\log t_{\max})$.

It suffices to approximate this scale closely enough to lose at most a factor of two in norm. To choose the grid spacing, use the total absolute weight bound to get $\norm{H(w+uz)-H(w+u'z)}_2\le |u-u'|/2$. For any unit $v\in W^\perp$, the centered square $(v^\top z)^2-1$ has $L_2$ norm $\sqrt2$. By Cauchy--Schwarz and the Lipschitz bound on $\psi_D$,
\[
 \norm{M_{j,D}(u)-M_{j,D}(u')}_{\op}\le |u-u'|/\sqrt2 .
\]
Include both endpoints of $[1,Bt]$ and use equal gaps of at most $\sqrt2\,\lambda$. The nearest grid point is within $\lambda/\sqrt2$ of $u$ and hence gives norm at least $\lambda/2$. Test every hat and its local tuples at these grid points. Thus, whenever $v_W>\varepsilon_0$, at least one test has operator norm at least
\[
 \Lambda=\min\left\{\frac{(1-\kappa_0)m_0\kappa_0}{10K\mathcal B_2},\,\frac{3b_*^2}{4K},\,\frac{\lambda}{2}\right\}.
\]
The three thresholds use only the common bounds on the scales, the dimension and the number of grid points. Thus the same $\Lambda$ works for every admissible $W$.
\end{proof}

\subsection{Estimating Directions from Residual Labels}\label{app:estimates}
\begin{proof}[Proof of \Cref{lem:stop}]
The three tests differ in how they weight the same centered matrix. To analyze the direction supplied by any of them, fix $s_w,s_z>0$ and write $y=H(s_w w+s_z z)$ and $M_g=\E[g(w,y)(zz^\top-\Pi)]$. The slope test compares two scales using $g(w,y)=y$ and $(s_w,s_z)=(1,u)$, whereas the squared-label test uses $g(w,y)=y^2$ and $(s_w,s_z)=(\rho,1)$. For the distance test at grid scale $u$, we take $g(w,y)=\phi_j(w)\psi_D(y)$ and $(s_w,s_z)=(1,u)$. In each case the matrix acts on $W^\perp$.

For standard Gaussian $z$, $\E[z f(z)]=\E[\nabla f(z)]$ when $f$ is locally Lipschitz and $f,\nabla f$ have polynomial growth \citep{stein1981normal}. Apply this in $W^\perp$ to $f(z)=g(w,y)(v^\top z)$, holding $w$ fixed. For a unit vector $v\in W^\perp$,
\begin{equation}
 M_g v=\Pi u_g(v),\qquad
 u_g(v)=s_z\,\E\!\left[(\partial_y g)(w,y)\,(v^\top z)\nabla H(s_w w+s_z z)\right]\in S .
 \label{eq:projtest}
\end{equation}
Indeed, differentiating $g(w,y)(v^\top z)$ produces a term $g(w,y)v$. Subtracting that term gives the centered matrix on the left. The remaining derivative contains $\nabla_z H=s_z\Pi\nabla H$, and $\nabla H$ lies in $S$ almost everywhere. We can set the derivative of the distance function to zero at a corner because the label gradient vanishes on any full-dimensional region mapped to that corner. Since $\norm{\nabla H}\le1/2$, Cauchy--Schwarz and $\norm{H(\rho w+z)}_2\le1/2$ give a common bound $\norm{u_g(v)}\le G_*-1$, with $G_*=C(1+t_{\max})$. The same bound covers the matrix difference after increasing the absolute $C$. The algorithm estimates only the left side of \Cref{eq:projtest}.

The identity above uses scaled inputs, whereas each example comes from the original Gaussian law. To pass from one to the other, for an input $X$ write $w'=P_WX$, $Z=\Pi X$, and $R_u(w')=u^{\dim W}\exp[-(u^2-1)\norm{w'}^2/2]$. Under this weight $uw'$ and $Z$ are independent standard Gaussians on their spaces. For the slope and distance tests, use $w=uw'$, $z=Z$, $y=uY'$ and weight $R_u(w')$. For the squared-label test, use $w=w'/\rho$, $z=Z$, $y=Y'$ and weight $R_{1/\rho}(w')$. Homogeneity gives the stated matrices when $Y'=H(X)$. For actual residual labels, $\norm{Y'-H(X)}_2\le\mu$ gives operator bias at most $D_*\mu$, where
\[
 D_*=C\big[1+\rho^{-K/2}+(2t_{\max})^{K/2+1}\big].
\]
We can use the same change of measure for second moments. Since $0<R_u\le u^K$ for $u\ge1$, every nonnegative function $V$ satisfies
\[
 \E[R_u(w')^2 V(w',Z)]\le u^K\E[R_u(w')V(w',Z)]=u^K\E[V(w'/u,Z)].
\]
Under this scaling, every unit projection has variance at most one. Thus $Y'$ and $H$ have bounded eighth moments by the coefficient bounds on $F,Q,H$.

Fix a unit $v\in W^\perp$ and put $B_v=(v^\top Z)^2-1$. For each slope or distance summand, the label error is at most $u|Y'-H(X)|$ before weighting. By Cauchy--Schwarz its contribution to the bias is at most $u\mu\norm{R_u B_v}_2\le\sqrt2\,u^{1+K/2}\mu$, using the display with $V=B_v^2$. For the squared label, factor the difference of squares. The bias is at most $\mu\norm{R_{1/\rho}(Y'+H(X))B_v}_2\le C\mu\rho^{-K/2}$ by the same bound and the fourth moments of the two factors after scaling.

Finally, apply the display to the squared Frobenius norm of each unweighted summand. Under scaling, $\norm{ZZ^\top-\Pi}_{\mathrm F}$ has fourth moment $O(d^4)$, while the scalar multiplier has fourth moment $O(u^4)$ for slope and distance and $O(1)$ for the squared label. Cauchy--Schwarz gives a second moment at most $Cd^2D_*^2$ after weighting, including the difference of the two slope terms.

\smallhead{Accuracy Required for the Matrix Estimates.}
With exact matrices, every nonzero update would remove a direction from $\Pi S$. With estimated matrices, even a tiny error can give a nonzero column when the true matrix vanishes. This is why \Cref{alg:train} requires a minimum update length. To choose it, we bound how many vectors can lie close to $S$ while each stays far from the span of its predecessors.

Use $\Lambda\le1$, decreasing the common detection threshold to one if necessary, and the norm bound $G_*>1$ above. Suppose an appended column must have distance at least $\lambda_0>0$ from the current span. For $n=K+1$ define $\omega_j(\lambda_0)$ by
\[
 \omega_0(\lambda_0)=0,\qquad
 \omega_j(\lambda_0)^2=\omega_{j-1}(\lambda_0)^2+
 \left(\frac{1+\sqrt{G_*^2-\lambda_0^2}\,\omega_{j-1}(\lambda_0)}{\lambda_0}\right)^2
 \quad(1\le j\le n).
\]
The exact smallest possible value of $\max_j\dist(x_j,S)$ for $n$ such columns of norm at most $G_*$ and $\dim S\le K$ is $1/\omega_n(\lambda_0)$ when the ambient dimension permits $n$ columns. To prove the lower bound, apply Gram--Schmidt to the columns in order. Since they span a space of dimension $n$, their span contains a unit vector $y$ perpendicular to $S$. If all distances are at most $\xi$, then $|\ip y{x_j}|\le\xi$. Column $j$ has diagonal entry at least $\lambda_0$ and earlier coordinates of norm at most $\sqrt{G_*^2-\lambda_0^2}$. Hence the first $j$ coordinates $y_{1:j}$ satisfy
\[
 \lambda_0|y_j|\le\xi+\sqrt{G_*^2-\lambda_0^2}\,\norm{y_{1:j-1}} .
\]
Square this bound after dividing by $\lambda_0$ and add $\norm{y_{1:j-1}}^2$. The recurrence gives $\norm{y_{1:j}}\le\xi \omega_j(\lambda_0)$, so $\xi \omega_n(\lambda_0)\ge1$.

For equality, choose $z_1=1/\lambda_0$ and successively $z_j=(1+\sqrt{G_*^2-\lambda_0^2}\,\norm{z_{1:j-1}})/\lambda_0$. Take $x_1=\lambda_0 e_1$ and $x_j=\lambda_0e_j-\sqrt{G_*^2-\lambda_0^2}\,z_{1:j-1}/\norm{z_{1:j-1}}$ for $j>1$, padding the prefix with zeros. Each column has distance $\lambda_0$ from the span of its predecessors, each $\ip z{x_j}=1$, and $\norm z=\omega_n(\lambda_0)$. The hyperplane $S=z^\perp$ in $\R^n$ attains the bound.

\smallhead{Estimating the Matrices from a Common Sample.}
The threshold $\lambda_0$ must meet two requirements. A large threshold prevents estimation error from producing more than $K$ updates, while a small one ensures that the algorithm detects any remaining variation above $\varepsilon_0$. The preceding bound and the three tests give the respective conditions $\xi<1/\omega_n(\lambda_0)$ and $\lambda_0+\xi\le\Lambda$, where $\xi$ bounds the operator norm error of each matrix estimate. We verify both guarantees below and then choose the parameters before sampling.

Choose all tolerances before fitting $Q$. Use the uniform hat count $J$ in $\lambda=m_0/(JK\log t_{\max})$ and hence in $\Lambda$. The bounds $D_*$ and $G_*$ already cover every $\dim W\le K$ and every test scale. With these bounds, use the bisection below once to fix $\lambda_0$ and $\xi$. Only then set
\[
 \mu=\min\{c\sqrt{\varepsilon_0},\,\xi/(4D_*)\}.
\]
On success of the reduction, the same $Q$ and $H$ give bias at most $D_*\mu\le\xi/4$ for every test, including those selected after earlier updates.

Let $N$ bound the total number of tests. For instance, multiply the number of tests with $J$ hats and all local tuples at each grid point by $K+1$, allowing for the final stopping test. Conditional on the current $W$, every test is specified before the next batch is drawn. Thus a single fresh batch suffices for all tests in the iteration. For simultaneous accuracy, we split this batch into $O(\log(2N))$ groups of $O(d^2D_*^2/\xi^2)$ examples. For each matrix, a group mean is within $\xi/4$ of its expectation in Frobenius norm with probability at least $7/8$ by the second-moment bound. The probability that at most half the groups are this close is at most $1/(16N)$ \citep{hoeffding1963}. 

To exploit this majority, choose any mean with a strict majority of means within $\xi/2$ of it, counting itself, or zero if there is none. Whenever a strict majority of group means are accurate, the two majorities intersect. The triangle inequality then puts the selected mean within $3\xi/4$ of the expectation. Adding the bias and taking a union bound gives simultaneous operator error at most $\xi$ with failure probability at most $1/16$.

Since each estimate $\widehat M$ is symmetric on $W^\perp$, a unit eigenvector $v$ for an eigenvalue of largest magnitude satisfies $\norm{\widehat Mv}=\norm{\widehat M}_{\op}$. We therefore compare the vectors $\widehat Mv$ by norm and add the longest one to $W$ if $\norm{\widehat Mv}\ge \lambda_0$ and the dimension limit allows another update. We stop when no test passes or $W=\R^d$, and report a failed run if a test passes after the limit is reached.

The three tests share the same residual examples. In the pseudocode, $\widehat{\E}$ denotes the preceding estimator applied to a matrix-valued function of a fresh batch. We write $M_Z=ZZ^\top-\Pi$ and use the same group partition for all tests. For a difference, apply the estimator to the difference of the two summands on each example.

\begin{algorithm}[htbp]
\caption{Estimating the Test Matrices for One Iteration of \Cref{alg:train}}
\label{alg:tests}
\begin{algorithmic}[1]
\REQUIRE Residual examples $(X,Y')$, $W$, scales $t^{(0)},\ldots,t^{(r)}$, parameters $\rho,B,\lambda,\xi$ fixed across rounds, hats $\phi_j$, and local sets $D$ defined in \Cref{app:distance}.
\ENSURE A list $\mathcal L_W$ of matrix estimates on $W^\perp$ for the stopping and update steps in \Cref{alg:train}.
\STATE On every example set $w'=P_W X$, $Z=X-w'$, $\Pi=I_d-P_W$, and $M_Z=ZZ^\top-\Pi$.
\STATE Initialize $\mathcal L_W$ with $\widehat{\E}[R_{1/\rho}(w')(Y')^2 M_Z]$. \hfill\COMMENT{Test for variation on $W^\perp$.}
\FOR{$t\in\{t^{(0)},\ldots,t^{(r)}\}$}
\STATE Append $\widehat{\E}[t(R_{2t}(w')-R_t(w'))Y'M_Z]$ to $\mathcal L_W$. \COMMENT{Detect a change of slope across scales.}
 \STATE Divide $[1,Bt]$ into $\lceil(Bt-1)/(\sqrt2\,\lambda)\rceil$ equal intervals.
 \FOR{each distinct endpoint $u$, hat $\phi_j$, and local set $D$}
\STATE Append $\widehat{\E}[R_u(w')\phi_j(uw')\psi_D(uY')M_Z]$ to $\mathcal L_W$. \COMMENT{Measure distance to candidate intercepts.}
 \ENDFOR
\ENDFOR
\Return $\mathcal L_W$
\end{algorithmic}
\end{algorithm}

\smallhead{Bounding the Number of Updates.}
We use the first condition to bound the number of updates and the second to bound the error at stopping. Assume throughout that every matrix estimate is accurate. If $M$ is the population matrix corresponding to the selected estimate, its action on the chosen unit vector $v$ satisfies $\norm{\widehat Mv-Mv}\le\xi$.

To count the additions, choose $u_S\in S$ with $Mv=\Pi u_S$ and $\norm{u_S}\le G_*-1$ as in \Cref{eq:projtest}. The vector $x=P_Wu_S+\widehat Mv$ satisfies $\norm{x-u_S}\le\xi$, $\norm x\le G_*$, and $\Pi x=\widehat Mv$. Thus adding $\widehat Mv$ has exactly the same effect on the span as adding $x$. Successive vectors $x$ have distances from the spans of their predecessors at least $\lambda_0$ and lie within $\xi$ of $S$. Hence the first tolerance condition, $\xi<1/\omega_n(\lambda_0)$, rules out $n$ additions.

The second condition ensures that the algorithm cannot stop too early. If $v_W>\varepsilon_0$, one matrix has norm at least $\Lambda$, so $\lambda_0+\xi\le\Lambda$ guarantees a passing test. Consequently $v_W\le \varepsilon_0$ at stopping. Cap additions at $K$ on every run, checking for a passing test once more if the cap is reached and $W\ne\R^d$. If this last test passes, return the zero predictor on that run.

The admissible tolerance is largest near the intersection of $1/\omega_n(\lambda_0)$ and $\Lambda-\lambda_0$. By the recurrence the first function increases continuously from zero and is at most $\lambda_0$, while the second decreases to zero. Write $\xi_*$ for their common value at the intersection. To bound it below, apply the triangle inequality to the recurrence. The two vectors $(0,1/\lambda_0)$ and $\omega_{j-1}(\lambda_0)(1,\sqrt{G_*^2-\lambda_0^2}/\lambda_0)$ sum to a vector of norm $\omega_j(\lambda_0)$. Thus
\[
 \omega_j(\lambda_0)\le (1+G_*\omega_{j-1}(\lambda_0))/\lambda_0,\qquad
 \omega_n(\lambda_0)\le nG_*^{n-1}/\lambda_0^n.
\]
At $\lambda_0=\Lambda/2$ this gives $\xi_*\ge(\Lambda/2)^n/(nG_*^{n-1})$.

To choose the threshold without solving for the intersection exactly, bisect $[l,u]=[\Lambda/2,\Lambda]$ while maintaining $1/\omega_n(l)\le\Lambda-l$ and $1/\omega_n(u)>\Lambda-u$. Once $u-l\le(\Lambda-u)/n$, take $\lambda_0=u$ and $\xi=\Lambda-u$. The strict inequality at the upper endpoint ensures that both constraints hold. Moreover, $\xi_*\le\Lambda-l$ implies $\xi\ge n\xi_* /(n+1)$ by the stopping rule. Since any interval of length at most $\xi_* /(n+1)$ meets this rule, $O(\log((n+1)/\xi_*))$ bisections suffice.

All tolerances are now fixed before the reduction. Conditional on its success, the matrix estimates are simultaneously accurate with probability at least $15/16$. On this event a $(K+1)$st update is impossible, and \Cref{lem:detect} gives $v_W\le\varepsilon_0$ when no test passes. If $W=\R^d$, then $v_W=0$ directly.
\end{proof}

\subsection{Regression and the Training Guarantee}\label{app:regression}
\begin{proof}[Proof of \Cref{lem:predict}]
It remains to turn the variance bound into a predictor. Let $m_W(w)=\E[H(X)\mid w]$. Combining the stopping rule with the reduction gives
\[
 \norm{Y'-m_W(w)}_2\le\mu+\sqrt{v_W}\le\mu+\sqrt{\varepsilon_0},\qquad
 m_W(w)=\sum_i b_i\,\E_{g\sim\G(0,1)}[|\tilde u_i^\top w+q_i g|/2] .
\]
This formula suggests a finite collection of features $\psi_{v,a}(w)=(|v^\top w+a|-|a|)/2$ and an intercept. Before rounding, the intercept is $\sum_i b_i\,\E[|q_i g|/2]$, of magnitude at most $1/2$. Round each $P_W\tilde u_i$ to a point at distance at most $c\sqrt{\varepsilon_0}$ in a finite net of the unit ball of $W$. Clip $q_i g$ at radius $C\sqrt{\log(2/\varepsilon_0)}$ and round to the same mesh. For changes $\Delta v,\Delta a$ in the two parameters, the change in a feature has $L_2$ norm at most $\norm{\Delta v}/2+|\Delta a|$, and Gaussian tails bound the clipping cost by $O(\sqrt{\varepsilon_0})$. For each $i$, the rounded offsets have probabilities summing to one. Thus after weighting by $b_i$, the absolute coefficients sum to at most one over all features. The resulting predictor has squared loss $O(\varepsilon_0)$ against $Y'$.

To find a predictor with comparable loss, fit with intercept in $[-1,1]$ and feature coefficients in the $\ell_1$ unit ball. We use a common fresh batch to keep the empirical Gram matrix positive semidefinite. Since the features and $Y'$ have bounded fourth moments, a variance bound and a union bound give entrywise accuracy $c\varepsilon_0$ for that matrix and the label correlations with failure probability at most $1/16$. Including the intercept, the coefficient vector has $\ell_1$ norm at most two. Hence the error in the quadratic and linear terms is at most $(2^2+2\cdot2)c\varepsilon_0$ uniformly. The label-square term is the same for every fit.

Convex quadratic minimization to accuracy $\varepsilon_0$ costs a polynomial in dictionary size and $1/\varepsilon_0$. We apply the uniform bound once to the fitted predictor and once to the feasible approximation. It follows that the fitted loss is $O(\varepsilon_0)$, so for small $c$ the fitted predictor has $L_2$ error at most $\sqrt\varepsilon/2$.

To reduce prediction time, form $\widehat H$ by adding the fitted intercept to the average of $m_{\rm fit}=\lceil16/\varepsilon\rceil$ independent signed features, sampling each according to the absolute fitted weights and assigning unused mass to zero. Each draw has $L_2$ norm at most $1/2$. Its mean is the fitted sum without the intercept, so the expected squared distance of the average from that sum is at most $1/(4m_{\rm fit})$. By Markov's inequality this distance exceeds $\sqrt\varepsilon/2$ with probability at most $1/(m_{\rm fit}\varepsilon)\le1/16$. The triangle inequality gives $\norm{Y'-\widehat H(w)}_2\le\sqrt\varepsilon$, with failure probability at most $1/16+1/16=1/8$.
\end{proof}

\begin{proof}[Proof of \Cref{thm:general}]
We first analyze one run of \Cref{alg:train} at target risk $\varepsilon$. If $K=0$, then $H=0$ and \Cref{thm:reduce} with $\mu=\sqrt\varepsilon$ gives the desired risk with failure probability at most $1/16$. Otherwise use the tolerances from \Cref{lem:stop} and apply \Cref{thm:reduce} with failure probability at most $1/16$. Fix any successful fit $Q$ and a corresponding $H$. The choice of $\mu$ ensures that $\norm{Y'-H(X)}_2\le\sqrt{\varepsilon_0}$ and that the same residual labels suffice at every iteration.

Conditional on this fit, \Cref{lem:stop} gives $v_W\le\varepsilon_0$ after at most $K$ additions except with probability $1/16$. This uses \Cref{lem:detect} whenever the conditional variance is still too large. Conditional on any such $W$, \Cref{lem:predict} applies to fresh data. Since $Y'=F(X)-Q(X)$, the resulting predictor satisfies
\[
 \Risk_F(Q+\widehat H\circ P_W)=\E[(Y'-\widehat H(P_W X))^2]\le\varepsilon
\]
except with conditional probability at most $1/8$. Thus the total failure probability is at most $1/16+1/16+1/8=1/4$. Evaluating the linear term, at most $k$ terms of $Q$ and $\lceil16/\varepsilon\rceil$ features costs $O(d(k+1/\varepsilon))$ operations because every feature direction already lies in $W$.

\smallhead{Running Time.}

The largest scale enters the cost twice, first through the grid and then through the precision needed to estimate the matrices. To track these contributions separately, recall that $m_0$ is proportional to $\varepsilon_0/2^r$, that $B=O(2^r)$ and that $\mathcal B_2\le B^2$. Thus $1/\beta=O(2^{3r}/\varepsilon_0)$. Since $t_{\max}=B t^{(r)}$ and $t^{(r)}\le\beta^{-3r/2}$,
\[
 \log t_{\max}\le\log B+\tfrac{3r}{2}\log(1/\beta)
 =O\big((r+1)^2+(r+1)\log(2/\varepsilon_0)\big).
\]
The grid has at most $(1+CR\sqrt{K+1}/m_0)^K$ hats, and each hat requires rounding only $r+1$ scalars. Taking logarithms turns both powers into factors of at most $r+1$. Together with the definitions of the three test thresholds, this shows that $\log t_{\max}$, $\log(1/b_*)$, $\log(1/\rho)$, $\log J$, $\log(1/\Lambda)$, and the logarithms of the dictionary size and the number of tuples per hat are all $O((r+1)^2+(r+1)\log(2/\varepsilon_0))$. The grid adds $O(1+t_{\max}/\lambda)$ tests per local tuple and initial scale. Its size has logarithm of the same order, since $\lambda\ge 2\Lambda$. The density bound $D_*$ raises a scale to a power at most $K/2+1$. The recurrence and bisection give $1/\xi\le(K+2)(2G_*/\Lambda)^{K+1}/G_*$. Thus both $\log D_*$ and $\log(1/\xi)$ are $O((r+1)^3+(r+1)^2\log(2/\varepsilon_0))$, as is $\log(1/\mu)$. Estimation, the initial reduction, and regression cost fixed polynomials in these resources before taking logarithms, and in $d,k$. Thus one run costs at most $T_\varepsilon$ as defined in \Cref{eq:runtime}. Replacing $\varepsilon$ by $\varepsilon/4$ only requires increasing the absolute constant $C$ in that bound.

\smallhead{Selecting One Predictor at Confidence $1-\delta$.}
To raise the confidence, we compare independent training runs on one fresh validation sample \citep{shalev2010learnability}. Since even a failed run enters this comparison, we need a loss bound that applies to every candidate. For $B_\varepsilon=\sqrt{2\log(64/\varepsilon)}$ let $\bar y$ be $y$ clipped to $[-B_\varepsilon,B_\varepsilon]$, and apply the bar to functions pointwise. We clip both predictions and validation labels, but measure the final risk against the original labels.

\begin{algorithm}[htbp]
\caption{Selecting a Predictor at Confidence $1-\delta$}
\label{alg:select}
\begin{algorithmic}[1]
\REQUIRE Independent examples $(X,Y)$, error $\varepsilon$, failure probability $\delta$, and a learner such as \Cref{alg:train} that achieves its requested risk with probability at least $3/4$.
\ENSURE A predictor with risk at most $\varepsilon$ with probability at least $1-\delta$.
\STATE Set $M_\delta=\lceil\log_4(2/\delta)\rceil$, $B_\varepsilon=\sqrt{2\log(64/\varepsilon)}$ and $n_{\mathrm{val}}=\lceil 96B_\varepsilon^2\log(2M_\delta/\delta)/\varepsilon\rceil$.
\FOR[All runs fail with probability at most $\delta/2$.]{$j=1,\ldots,M_\delta$}
  \STATE Train $g_j$ at risk level $\varepsilon/4$ using fresh examples and independent randomness.
\ENDFOR
\STATE Draw a single independent validation sample $(X_i,Y_i)_{i=1}^{n_{\mathrm{val}}}$. \hfill\COMMENT{Compare all runs on the same data.}
\STATE Choose $j_*$ minimizing $\sum_{i=1}^{n_{\mathrm{val}}}(\bar g_j(X_i)-\bar Y_i)^2$ over $1\le j\le M_\delta$.
\Return $\bar g_{j_*}$
\end{algorithmic}
\end{algorithm}

With probability at least $1-4^{-M_\delta}\ge1-\delta/2$, some $g_j$ has risk at most $\varepsilon/4$. Since clipping both arguments can only decrease their distance, the clipped risk $\Risk_j=\E[(\bar g_j(X)-\bar F(X))^2]$ for this $j$ is at most $\varepsilon/4$.

To relate the other candidates to their clipped risks, use $|F(x)|\le\sum_i|a_i||u_i^\top x|$. Since $\sum_i|a_i|\le1$, Jensen's inequality for $s\mapsto(s-B_\varepsilon)_+^2$ with any unused mass at zero gives
\[
 \norm{F-\bar F}_2^2\le 2\int_0^\infty t^2\sg(t+B_\varepsilon)\,\dd t
 \le e^{-B_\varepsilon^2/2}=\varepsilon/64.
\]
Here $\sg(t+B_\varepsilon)\le\sg(t)e^{-B_\varepsilon^2/2}$ for $t\ge0$. Hence any $\bar g_j$ with $\Risk_F(\bar g_j)>\varepsilon$ has $\sqrt{\Risk_j}>7\sqrt\varepsilon/8$ by the triangle inequality, so $\Risk_j>3\varepsilon/4$.

Condition on the fitted functions and divide the validation losses by $4B_\varepsilon^2$ so they lie in $[0,1]$. Put $u=n_{\mathrm{val}}\varepsilon/(16B_\varepsilon^2)$. A candidate with $\Risk_j\le\varepsilon/4$ has expected normalized sum at most $u$, whereas one with $\Risk_F(\bar g_j)>\varepsilon$ has expected sum above $3u$. At the common threshold $2u$, the multiplicative tail bounds of \citet{hoeffding1963} give error at most $e^{-u/3}$ in the first case and $e^{-3u(1/3)^2/2}=e^{-u/6}$ in the second. Both are at most $\delta/(2M_\delta)$. Thus even on the shared sample a union bound separates every good run from all candidates of risk above $\varepsilon$ except with probability $\delta/2$. Adding the probability that no run succeeds gives failure at most $\delta$.

Training and validation use at most $M_\delta T_\varepsilon+n_{\mathrm{val}}$ examples. Validation adds $O(M_\delta n_{\mathrm{val}}\,d(k+1/\varepsilon))$ operations to the $M_\delta$ fits, since each predictor costs $O(d(k+1/\varepsilon))$ to evaluate. This extra cost is confined to training because only the selected predictor is evaluated on a new input. Since $n_{\mathrm{val}}=O(\varepsilon^{-1}\log(2/\varepsilon)\log(2/\delta))$, these bounds imply \Cref{thm:general}.

\end{proof}

\section{When the Scale Search Can Be Avoided}\label{app:faster}
The running time in \Cref{eq:runtime} depends on $r$ in the exponent of $1/\varepsilon$. The results below isolate conditions under which the reduction or the geometry of $S$ lets us avoid this dependence. Throughout, $f$ denotes a computable function that can vary between bounds.

We validate each learner using \Cref{alg:select}. Within each run we set the total failure probability of the searches and estimates to at most $1/4$. Specifically, if there are at most $N$ calls, allow $1/(4N)$ per call. As in \Cref{app:cover}, independent trials make a search with hit probability $p>0$ miss with probability at most $1/(4N)$ after $\lceil\log(4N)/p\rceil$ trials. For scalar means we take medians as in \Cref{app:allocate}. The training bounds absorb the factor $\varepsilon^{-1}\log(2/\varepsilon)$, and the validation cost uses at most two factors of $\log(2/\delta)$.
\par\pagebreak[3]
\subsection{Well-Conditioned Groups and Concavity}\label{app:structured}

Suppose the hidden directions of the negative units form $b$ unknown groups. For each group, let $N$ have its directions as columns and assume $\norm{Nx}\ge\sigma_*\norm x$ for all $x$, with $\sigma_*>0$.

\begin{theorem}\label{thm:structured}
For $b$ such groups we can train in time $\poly_b(d,k,1/\sigma_*,1/\varepsilon)$. If $F$ is concave on $S$, training takes $\poly(d,k,1/\varepsilon)$ time without grouping.
\end{theorem}
For each group, the squared distance from $uu^\top$ to the span of the group's matrices $vv^\top$ is a quartic in $u$. The bound on $N$ ensures that it is small only near a group axis. Applying \Cref{lem:cover} to the product of these quartics finds positive axes far from all negative ones. The remaining difficulty is that axes from different groups may nearly coincide. Since a small neighborhood contains at most one negative axis per group, at most $b$ refinements suffice.

\begin{proof}[Proof of \Cref{thm:structured} for well-conditioned groups]
Since the quadratic in \Cref{sec:reduce} vanishes on all of $S$, it cannot distinguish axes within $S$. Instead we seek a polynomial that vanishes on the negative axes but is large at any unit vector far from all these axes, even one in their span. For a single group, we can do this by replacing each $u$ by $u\otimes u$.

Combine coincident axes and keep one representative of each remaining negative axis from its original group. For a subset ${\mathcal G}$ of a single group put $L_{\mathcal G}=\spanof\{v\otimes v\mid v\in {\mathcal G}\}$ and $\mathcal P_{\mathcal G}(u)=\norm{(I-P_{L_{\mathcal G}})(u\otimes u)}^2$. This quartic has a coefficient tensor of norm at most $d$, is nonnegative, and vanishes on ${\mathcal G}$. If the unit $u$ is at distance at least $\Delta\le1$ from ${\mathcal G}$, then
\[
   \mathcal P_{\mathcal G}(u)\ge B_{\rm sep}(\Delta):=\frac{\Delta^2}{2(1+k/\sigma_*^2)^2}.
\]
To relate this distance to the axis distance, write the projection of $uu^\top$ as $N\diag(\lambda^{\rm proj})N^\top$, where the columns of $N$ are unit representatives of the axes in ${\mathcal G}$ and $\diag(\lambda^{\rm proj})$ has their projection coefficients on its diagonal. For nonempty ${\mathcal G}$, the left inverse $N^\dagger=(N^\top N)^{-1}N^\top$ has operator norm at most $1/\sigma_*$ by the group assumption. Because the original matrix has rank one, the second singular value of its projection is at most $\sqrt{\mathcal P_{\mathcal G}(u)}$. Multiplying on the left and right by $N^\dagger$ and its transpose bounds the second-largest $|\lambda^{\rm proj}_j|$ by $\sqrt{\mathcal P_{\mathcal G}(u)}/\sigma_*^2$. Dropping all but the largest leaves a rank-one matrix $\lambda^{\rm proj}_jvv^\top$ within $(1+k/\sigma_*^2)\sqrt{\mathcal P_{\mathcal G}(u)}$ in operator norm of $uu^\top$. Projecting onto $v^\perp$ then gives the lower bound $\Delta/\sqrt2$ on this error. When there is just one axis, the last projection alone gives the bound. If ${\mathcal G}=\varnothing$, the claim follows directly from $\mathcal P_{\mathcal G}(u)=\norm u^4$.

To handle several groups at once, denote them by $\mathcal V_j$, their union by $\mathcal V$, and for ${\mathcal C}\subseteq \mathcal V$ use $P^{({\mathcal C})}=\prod_{j=1}^b \mathcal P_{\mathcal V_j\setminus {\mathcal C}}$. Multiplying the bounds for individual groups shows that this degree-$4b$ polynomial has tensor norm at most $d^b$ and is at least $B_{\rm sep}(\Delta)^b$ at unit axes separated from $\mathcal V\setminus {\mathcal C}$ by $\Delta$. Fix the desired residual error $\mu>0$ and set $\mu_0=c\mu$. Apply \Cref{lem:cover} with ${\mathcal C}=\varnothing$ to find every positive unit of weight at least $\mu_0/k$ at distance at least $\mu_0$ from the negative axes, to the precision $\Delta\sqrt{\mu_0}$ with $\Delta=\mu_0^2/(k+1)$. Repeat the allocation in \Cref{eq:weights}, now moving the remaining positive axes to the nearest negative \emph{axis}. This gives a computable $Q$ and an approximating function $H=\sum_{v\in \mathcal V}b_v E_v$ satisfying $\norm{Y'-H(X)}_2\le\mu$ and $\sum_v|b_v|\le1$. Its net coefficients can have either sign.

The difficulty is that axes from different groups can be arbitrarily close, so their coefficients may nearly cancel even when both are large. Instead we look for sets of nearby axes whose \emph{sum} of coefficients has large magnitude. The conditioning assumption bounds the size of each such set.

To bound the size of a group of nearby axes, set $\alpha=c\sqrt\varepsilon$, $w_*=\alpha/k$ and $\Delta_0=\sigma_*/[4(b+1)]$. Edges of length $<\Delta_0$ give connected components of size at most $b$. Otherwise a connected subtree with $b+1$ vertices contains two axes from one group at distance $<b\Delta_0$, whereas that group's singular-value bound makes their axis distance at least $\sqrt2\sigma_*$. We use this size bound to choose all tolerances in advance. For $j=0,\ldots,b-1$ precompute the label tolerance $\zeta_{4b,j}$, namely $\zeta_h$ from \Cref{app:cover} for degree $4b$, norm bound $d^b$, weight threshold $w_* B_{\rm sep}(\Delta_j)^b$ and accuracy $\alpha$. Set $\Delta_{j+1}=\min\{\Delta_j/2,\alpha/(4b),\zeta_{4b,j}/(4b)\}$ and take $\mu<\min\{\alpha,\min_j\zeta_{4b,j}\}/8$. Run a axis search for each of these $b$ choices on the same residual law with independent examples.

We determine which search covers a given axis by following its component as the radius decreases. Stop a component ${\mathcal C}$ at step $j$ if it stays connected at $\Delta_{j+1}$. Since a split strictly reduces the number of axes on a branch, every branch stops by $b-1$. A stopped component has diameter at most $b\Delta_{j+1}$ and is at least $\Delta_j$ from the other axes.

For the analysis of this search alone, move the axes of this component to one representative $u_{\mathcal C}$ with net coefficient $\Gamma_{\mathcal C}=\sum_{v\in {\mathcal C}}b_v$. The modified target differs from $Y'$ by less than $\zeta_{4b,j}$ in $L_2$. The polynomial $\sgn(\Gamma_{\mathcal C})P^{({\mathcal C})}$ now vanishes at all other axes and selects $u_{\mathcal C}$ if $|\Gamma_{\mathcal C}|\ge w_*$. Although the modified target depends on the component, each comparison uses the same observed label distribution. Thus we can take a union bound over at most $k$ targets.

Once all lists are fixed, move all components simultaneously, discard coefficients below $w_*$, and substitute the nearest list members. The combined $L_2$ loss is at most $(b\max_j \Delta_{j+1}+kw_*+\alpha)/2$. Fit signed coefficients on the lists by $\ell_1$-constrained least squares with fresh examples as in \Cref{app:regression}. Since the tolerances are composed only $b$ times, fixing $b$ makes all exponents independent of $r$. The lists contain $O(bk)$ entries, so at $b=2$ evaluation costs $O(kd)$.
\end{proof}

\begin{proof}[Proof of \Cref{thm:structured} under concavity]
Under concavity we can avoid separating the negative axes by matching weights directly on $S$. Let $n_j$ represent the negative axes with magnitudes $m_j^-$. For positive units write $m_i^+=a_i\norm{P_Su_i}$ and $v_i=P_Su_i/\norm{P_Su_i}$, omitting zero projections. Let $m_{ij}$ be the weight matched from $v_i$ to $n_j$. Define the transport cost $\Delta_*$ as the minimum of
\[
 \sum_i\Big(m_i^+-\sum_j m_{ij}\Big)+\sum_{ij}m_{ij}\dax(v_i,n_j),
 \qquad
 m_{ij}\ge0,\quad \sum_j m_{ij}\le m_i^+,\quad \sum_i m_{ij}\le m_j^- .
\]
This minimum is zero precisely when $F|_S$ is concave. To see the necessity of a match on each axis, note that in dimension at least two a positive net coefficient has an upward derivative jump across its hyperplane at any point off the other hyperplanes. In dimension one the same conclusion follows by comparing the two slopes at zero. Conversely, if every net jump is nonpositive, the even part on $S$ is a negative sum of convex functions.

To apply this characterization after the reduction, we must account for the negative weight already used in the fit. Allocating weights to the listed axes can remove part of a negative term, so there may no longer be enough negative weight to absorb the positive weight sent to that axis. We show that the excess can be assigned to the same list at small cost.

For any unit $u$, let $Z_u\sim\G(0,I_d-uu^\top)$. In \Cref{alg:reduce}, the fraction left on $u$ is $\pi_0(u)=\E[\psi_0(Z_u)]$ and $\mu_0$ is the tolerance used to assign weights. Up to $O(\mu)$ in $L_2$, the projected positive terms have weights $\bar \pi_i m_i^+$ where $\bar \pi_i=\pi_0(u_i)$ on the axes we keep and $\bar \pi_i=0$ otherwise. The corresponding negative masses are $m_j^- \pi_0(n_j)$. 

To match these remaining masses, scale each row of an optimal transport by $\bar \pi_i$ and move the resulting mass. The unassigned mass and the movement add error at most $\Delta_*/2$. Since at most $m_j^-$ positive mass moves to $n_j$, the positive excess on $n_j$ is at most $m_j^-(1-\pi_0(n_j))$.

Distribute this excess among the listed axes in proportion to the fractions $\E[\psi_l(Z_{n_j})]$, which sum to $1-\pi_0(n_j)$. When the sum is zero there is no excess. Otherwise the mass sent to axis $l$ is at most $m_j^-\E[\psi_l(Z_{n_j})]$. The distance-weighted estimate in \Cref{app:allocate} bounds the cost by $m_j^- \mu_0/2$, hence by $\mu_0/2$ after summing over $j$. We obtain nonnegative coefficients $d_v,g_j$ of combined mass at most one with
\[
 \Big\|F-Q-\sum_{v\ \text{listed}}d_vE_v+\sum_j g_jE_{n_j}\Big\|_2
 \le C\mu+\Delta_*/2 .
\]
The resulting approximation lets us apply the deterministic-label case of the agnostic learner of \citet{zheng2026}. For Gaussian inputs, labels $g(X)$ with $\E[g(X)^2]\le4$, width bound $m$ and $0<\varepsilon_{\rm fit}<1$, it returns a nonnegative ReLU network $\widehat g$ in $\poly(d,m,1/\varepsilon_{\rm fit})$ time at fixed confidence, with
\[
 \norm{\widehat g-g}_2^2\le C_{\rm fit}\inf_{f\in\F_{m,0}}\norm{g-f}_2^2+\varepsilon_{\rm fit},\qquad
 C_{\rm fit}=Cm^3\log^{9/2}(2m/\varepsilon_{\rm fit}).
\]
To put our labels in this form, take $J=\sum_{v\ \text{listed}}E_v$, $B_{\rm fit}=k+1$, $m=4(k+1)$ and $g=(J+Q-F)/B_{\rm fit}$. The list has at most $k$ entries, so $\norm{g}_2\le(k/2+2)/B_{\rm fit}\le2$. The comparison function
\[
 \frac1{B_{\rm fit}}\left(\sum_{v\ \text{listed}}(1-d_v)E_v+\sum_j g_jE_{n_j}\right)
\]
belongs to $\F_{m,0}$. Indeed $1-d_v\ge0$, its total weight is at most $(k+1)/B_{\rm fit}$, and $E_v$ uses two opposite ReLUs. The preceding bound on $F-Q$ bounds the distance from this network to $g$ by $(C\mu+\Delta_*/2)/B_{\rm fit}$.

Since returning $J+Q-B_{\rm fit}\widehat g$ multiplies the squared loss by $B_{\rm fit}^2$, we choose $\varepsilon_{\rm fit}=\varepsilon/(4B_{\rm fit}^2)$ and then $\mu=c\sqrt{\varepsilon/C_{\rm fit}}$ before constructing the list. Substituting these choices gives risk at most $C_{\rm fit}(C\mu+\Delta_*/2)^2+B_{\rm fit}^2\varepsilon_{\rm fit}\le\varepsilon+C(k+1)^3\log^{9/2}(C(k+1)/\varepsilon)\Delta_*^2$. The learner never needs to compute the transport, which appears only in this bound. Under concavity $\Delta_*=0$, proving \Cref{thm:structured}.
\end{proof}

\subsection{Learning in a Known Subspace}\label{app:known}

When we know a space containing $S$, we can also avoid the grid search for the conditional mean. The key is to find the axes within this space by tracking changes in the gradient.

\begin{theorem}\label{thm:known}
Given a $d_0$-dimensional space containing $S$, we can train in time $f(d_0,r)\poly(d,k,1/\varepsilon)$.
\end{theorem}
Away from hyperplanes of negative terms, slope changes have the same sign, so errors in local affine fits reveal positive axes. After subtracting these terms and moving the remaining axes to nearby negative ones, at most $2^r$ gradients remain. Comparing gradients across adjacent regions then reveals the axes.

To recover an absolute-value term from changes in the gradient, we need to know how often two hyperplanes are crossed in the same short interval. We prove an estimate that applies to any finite collection of axes in a Euclidean space $V$.

Let $Z_1,Z_2$ be independent standard Gaussian vectors on $V$. For a unit normal $u\in V$, define its crossing angle as the value of $\theta$ modulo $2\pi$ at which $u^\top(Z_1\cos\theta+Z_2\sin\theta)$ changes from negative to positive. This is the polar angle of $(u^\top Z_1,u^\top Z_2)$ minus $\pi/2$ modulo $2\pi$, so the distance between two crossing angles equals the circular distance between the corresponding polar angles.

\begin{lemma}\label{lem:crossprob}
For distinct unit normals $u,v$ and $0<\Delta\le\pi/4$, the crossing angles are within $\Delta$ of each other with probability at most $C\Delta/\norm{u-v}$.
\end{lemma}
\begin{proof}
Put $\rho_{uv}=u^\top v$ and $\sigma_0=\sqrt{1-\rho_{uv}^2}$. If $\rho_{uv}=-1$, the two crossing angles differ by $\pi$, so the event is impossible. Otherwise we may rotate both planar projections until the first is $(R,0)$. Given this projection, the second is $(\rho_{uv} R+\sigma_0 G_1,\sigma_0 G_2)$ for independent standard Gaussian variables $G_1,G_2$. To lie in the angular interval it must satisfy $|G_2|\le\tan(\Delta)(\rho_{uv} R/\sigma_0+G_1)_+$. Since the density of $G_2$ is bounded and $\tan\Delta\le2\Delta$, integrating first over $G_2$ and then over $G_1$ and $R$ gives the bound $C\Delta(1+(\rho_{uv})_+/\sigma_0)$, where we used that $\E[R]$ is an absolute constant. The claim follows from $\norm{u-v}\le2$ when $\rho_{uv}\le0$ and from $\sigma_0\ge\sqrt{1-\rho_{uv}}=\norm{u-v}/\sqrt2$ when $\rho_{uv}>0$.
\end{proof}

Now consider $s$ axes in $V$ with real coefficients $c_i$. Divide $[0,\pi]$ into $N\ge4$ intervals of length $\Delta=\pi/N$. Almost surely the path crosses each hyperplane exactly once and never at an endpoint. Orient its normal $v_i$ so that the projection increases through zero. Write $i\in I$ if this crossing occurs in interval $I$, and choose any one of the crossing normals as $v_I$ in each occupied interval.

\begin{lemma}\label{lem:pathcost}
For the Gaussian path above, any choice of representatives from the occupied intervals satisfies
\begin{equation}
 \E\left[\sum_I\sum_{i\in I}|c_i|\,\norm{v_i-v_I}\right]
 \ \le\ Cs\Delta\sum_i|c_i|.
 \label{eq:weightedcross}
\end{equation}
\end{lemma}
\begin{proof}
The representative $v_I$ may depend on the path. For each $i$, bound its cost by summing over all $s$ possible partners and both orientations of both axes. For each fixed pair of distinct oriented normals $u,v$, sharing an interval requires their crossing angles to differ by at most $\Delta$. By \Cref{lem:crossprob}, multiplying this probability by $\norm{u-v}$ gives at most $C\Delta$. Identical normals cost zero. Summing with weights $|c_i|$ gives \Cref{eq:weightedcross}.
\end{proof}

The path argument uses gradients at its endpoints. We estimate gradients by fitting linear functions to batches from a single region. Conditioning on that region changes the Gaussian law, so the fit needs a lower bound that holds after conditioning.

\begin{lemma}\label{lem:conditionaldesign}
Let $Z\sim\gamma_{d_0}$ with $d_0\ge1$ and let $E$ be an event of probability $p_E>0$. A matrix with $n\ge C(d_0+1)$ independent rows drawn from the law of $Z^\top$ given $E$ has smallest singular value at least $c'p_E\sqrt n$ with probability at least $0.9$.
\end{lemma}
\begin{proof}
For each unit $v$, the density bound for $v^\top Z$ gives
\[
 \PP(|v^\top Z|\le c p_E\mid E)
 \le \PP(|v^\top Z|\le c p_E)/p_E\le 1/8 .
\]
for a sufficiently small absolute $c$. We need this estimate simultaneously in every direction on the same batch. For a binary class of Vapnik--Chervonenkis (VC) dimension $d_{\rm VC}$, $C[d_{\rm VC}\log(2/\varepsilon_{\rm emp})+\log(2/\delta)]/\varepsilon_{\rm emp}^2$ independent draws suffice to estimate all means by their sample averages within $\varepsilon_{\rm emp}\in(0,1)$ with probability at least $1-\delta$ \citep{vc}.

A slab is the intersection of two halfspaces, so this class has VC dimension $O(d_0)$. With $\varepsilon_{\rm emp}=1/8$ and $\delta=0.1$, each slab above contains at most $n/4$ rows. Thus for every $v$ at least $3n/4$ rows have absolute projection greater than $c p_E$. The rows may depend on $v$. Squaring and summing gives the claim with $c'=c\sqrt{3/4}$.
\end{proof}

The reduction estimates the terms outside the known subspace. Subtracting those estimates leaves a label that can still depend on the discarded coordinates. We state the accuracy needed for the remaining fit so that we can also use it with estimated subspaces.

\begin{lemma}\label{lem:perturbedfit}
Let $H=\sum_{i=1}^k b_iE_{\tilde u_i}$ have all nonzero terms along unit axes in a known $d_0$-dimensional space, $\sum_i|b_i|\le1$ and at most $r$ negative coefficients. For independent examples $(X,Y')$ with $X\sim\gamma_d$, $\norm{Y'}_4\le C$ and $\norm{Y'-H(X)}_2\le\eta_*$, we can learn $H$ to risk $\varepsilon$ at fixed confidence. The running time and $1/\eta_*$ for a computable tolerance $\eta_*>0$ are at most $f(d_0,r)\poly(d,k,1/\varepsilon)$.
\end{lemma}
\begin{proof}
When $d_0=0$ we return zero, and when $d_0=1$ we fit a multiple of the single absolute value. In higher dimensions a direct grid search would raise $1/\varepsilon$ to a power depending on $d_0$. To avoid this cost, we first fit positive axes that are far from the negative ones. We can then move each remaining axis to its nearest negative axis, leaving at most $r$ terms to learn. In both steps we must keep the exponent of $1/\varepsilon$ in the inverse error tolerance independent of $d_0$.

\smallhead{Finding Positive Axes Separated from the Negative Axes.}
Our goal is to locate each positive axis of weight at least $w_*$ that lies at distance at least $\Delta$ from every negative axis. We seek accuracy $\alpha$, which can be much smaller than $\Delta$. We first treat a fixed separation $\Delta_{\rm fix}>0$ depending only on $d_0,r$, using $\alpha_{\rm sep}=1/85$, one quarter of the initial radius parameter in \Cref{app:cover}. For a unit center $z$ and $0<R\le1$, let $\mathsf{L}_{z,R}=I_{d_0}-(1-R)zz^\top$ as in that proof. Write $n_1,\ldots,n_s$ for the original negative axes and $n_j^\prime=\mathsf{L}_{z,R}n_j/\norm{\mathsf{L}_{z,R}n_j}$ for their images after normalization. Then the polynomial we use in the analysis is
\[
 P(u)=\norm u^{2(r-s)}\prod_{j=1}^s(\norm u^2-(u^\top n_j^\prime)^2).
\]
Its tensor norm is at most $(1+\sqrt{d_0})^r$. If an original target axis $u$ lies within $R$ of $z$, then $\norm{\mathsf{L}_{z,R}u}\le\sqrt2 R$ for the map in \Cref{app:cover}. For any original negative axis $n$, the sine of the angle between $\mathsf{L}_{z,R}u$ and $\mathsf{L}_{z,R}n$ is $\inf_c\norm{\mathsf{L}_{z,R}(u-cn)}/\norm{\mathsf{L}_{z,R}u}\ge\sin\angle(u,n)/\sqrt2$. Hence a target with original separation $\Delta_{\rm fix}$ has normalized polynomial weight at least $\lambda_*=w_* R(\Delta_{\rm fix}^2/4)^r/(1+\sqrt{d_0})^r$.

To implement the search, take an $\alpha_{\rm sep}/8$-net on the known unit sphere. At each point apply the $\mathcal T_j$ test from \Cref{app:cover} with tensor degree $2r$. The negative axes specify a polynomial only in the analysis, since the test uses just the norm of $\mathcal T_j$ and we can enumerate its $d_0^{2r}$ coordinates. The important point for the running time is that the order $2j+2r$ is $O(\log(2/(w_* R)))+O_{d_0,r,\Delta_{\rm fix}}(1)$. Since the logarithmic term enters additively, the cost and inverse label tolerance are at most $f(d_0,r,1/\Delta_{\rm fix})\poly(k,1/w_*,1/\alpha)$. Use the filtering, inverse map and merging rule of \Cref{app:cover} with fresh examples at each center and radius. This gives at most $k$ candidates at any prescribed accuracy $\alpha$. When $r=0$, the empty product already gives the constant polynomial one.

For the local fit, choose an error budget $\mu_c$ small enough that $c\mu_c/k\le w_*$. Run the fixed-separation search at weight threshold $c\mu_c/k$. Write $\mathcal V_{\rm fix}$ for its list and $\sigma_{\rm alloc}$ for the allocation bandwidth from \Cref{app:allocate} at budget $c\mu_c$. Use fine accuracy
\[
 \alpha_{\rm fix}=\min\{\alpha_{\rm sep}/2,\,\sigma_{\rm alloc}/\sqrt{2\log(2/\mu_c)}\}.
\]
Every positive axis of weight at least $c\mu_c/k$ and at distance at least $\Delta_{\rm fix}$ from all negative axes has a candidate within $\alpha_{\rm fix}$. Its unassigned fraction is at most $\mu_c$ by the strip bound. After subtracting the allocated features, discard in the analysis all positive remainders at distance at least $\Delta_{\rm fix}$ from every negative axis. The light terms cost at most $c\mu_c/2$ and the covered terms at most $\mu_c/2$. With sufficiently small estimation and input errors, the residual label $Y_c$ is within $\mu_c$ in $L_2$ of an even network $H_c$ whose axes all lie within $\Delta_{\rm fix}$ of negative axes. Errors in the input labels change the allocated coefficients by at most their $L_2$ size times the corresponding $\norm{\mathcal D \psi_j}_2/\sg(0)$, a polynomial factor.

\smallhead{From Constant to Arbitrary Separation.}
Taking $\Delta_{\rm fix}=\Delta$ in the first step would put $r$ in the exponent of $1/\Delta$ through the factor $(\Delta_{\rm fix}^2/4)^r$ in $\lambda_*$. Instead we keep $\Delta_{\rm fix}$ fixed and use the fact that the axes of $H_c$ are already close to negative axes. Away from the hyperplanes of negative terms we expect $H_c$ to be nearly linear. If the hyperplane of a positive term crosses such a region, however, its change of slope cannot be canceled by a negative term.

We now obtain a constant-angle list with an arbitrary separation requirement $\Delta$. Put $R_{\rm loc}=5\sqrt{d_0+1}$, $\Delta_{\rm loc}=c\alpha_{\rm sep}/(r+1)$, $\Delta_{\rm fix}=\Delta_{\rm loc}/[8(R_{\rm loc}+1)]$. Use local Gaussians of covariance $\sigma_{\rm loc}^2 I_{d_0}$ and mean $b$ with $\norm b\le R_{\rm loc}$, where
\[
 \sigma_{\rm loc}=\frac{c \Delta_{\rm loc}}{\sqrt{\log(C(r+2)/(w_*\Delta))}},\qquad
 \sigma_{\rm seg}=\frac{c\sigma_{\rm loc}\Delta}{r+1},\qquad
 \lambda_{\rm loc}=cw_*\sqrt{\sigma_{\rm seg}^3/\sigma_{\rm loc}}.
\]
The ratio to the original Gaussian density is at most $K_*=\sigma_{\rm loc}^{-d_0}\exp[R_{\rm loc}^2/(2(1-\sigma_{\rm loc}^2))]$ by completing the square. Thus we use the fixed-$\Delta_{\rm fix}$ step with $\mu_c\le\min(cw_*,c\lambda_{\rm loc}/\sqrt{K_*})$ so that under every local Gaussian the residual label $Y_c$ is within $\lambda_{\rm loc}/10$ of $H_c$. On a spherical mesh of radius $\sigma_{\rm loc}/[4(R_{\rm loc}+1)]$, independently draw centers $b\sim\G(0,I_{d_0}-vv^\top)$ for each mesh direction $v$. A center votes for $v$ if $\norm b\le R_{\rm loc}$ and the estimated minimum squared error of an affine fit to $Y_c$ under $\G(b,\sigma_{\rm loc}^2I_{d_0})$ exceeds $4\lambda_{\rm loc}^2$. We accept a mesh direction if a majority of its centers vote for it.

If $v$ is farther than $\alpha_{\rm sep}$ from all negative axes, then with probability at least $0.9$ every negative $n$ has $|n^\top b|>2\Delta_{\rm loc}$ and $\norm b\le R_{\rm loc}$, by the Gaussian interval bound and Markov's inequality. Every axis $u$ of $H_c$ then has $|u^\top b|\ge \Delta_{\rm loc}$. Linearizing each absolute value with its sign at $b$ gives local $L_2$ error at most $C\sigma_{\rm loc}\exp[-\Delta_{\rm loc}^2/(C\sigma_{\rm loc}^2)]<\lambda_{\rm loc}/10$. Thus the best affine error lies below the voting threshold even after accounting for the label error, and the center rejects $v$.

Now fix a required positive axis $u$ of weight at least $w_*$ and separation at least $\Delta$. For coarse coverage it suffices that
\[
 \min_{v\in\mathcal V_{\rm fix}}\dax(u,v)\le\alpha_{\rm sep}/2,
\]
where the minimum over an empty list is $+\infty$. This includes distances in $(\alpha_{\rm fix},\alpha_{\rm sep}/2]$. We need no lower bound on the remaining weight in this case.

If the minimum exceeds $\alpha_{\rm sep}/2$, fine coverage implies that $u$ lies within $\Delta_{\rm fix}$ of a negative axis. It was therefore kept in $H_c$. By the strip bound its assigned fraction is at most $Ck\sigma_{\rm alloc}/\alpha_{\rm sep}\le1/2$ for small enough allocation budget. Hence the weight left on $u$ is at least $w_*/2$. This case split is only for the proof. The learner tests every mesh point and takes the union of the accepted points and $\mathcal V_{\rm fix}$.

Choose a mesh point $v$ within $\sigma_{\rm loc}/[4(R_{\rm loc}+1)]$ of this $u$. For $\norm b\le R_{\rm loc}$ one has $|u^\top b|\le \sigma_{\rm loc}/4$. Under the local law write $X=Z+t u$ with $Z\perp u$ independent of $t$. Each negative $n$ has projection $n^\top Z$ of standard deviation at least $\sigma_{\rm loc}\Delta/\sqrt2$. Since a sign change on $|t|\le\sigma_{\rm seg}$ requires $|n^\top Z|\le\sigma_{\rm seg}|n^\top u|\le\sigma_{\rm seg}$, the Gaussian density bound implies that the probability of any such change is at most $Cr\sigma_{\rm seg}/(\sigma_{\rm loc}\Delta)\le1/4$. Thus all negative terms are affine on this interval for at least $3/4$ of the choices of $Z$. For these choices of $Z$ the positive terms remain convex, so none can cancel the target term's change of slope of size at least $w_*/2$ at zero.

We can detect this kink without knowing the affine part. For any affine function $f_{\rm aff}$, integrate $H_c(Z+tu)-f_{\rm aff}(Z+tu)$ against $(\dd^2/\dd t^2)\psi(t/\sigma_{\rm seg})$, where $\psi\ge0$ is smooth, supported in $(-1,1)$ and $\psi(0)=1$. Integrating by parts twice removes the affine terms. Every remaining jump has nonnegative weight, and the jump at zero contributes at least $(w_*/2)\psi(0)=w_*/2$. Thus the integral is at least $w_*/2$, whereas the $L_2(\dd t)$ norm of the test is $\sigma_{\rm seg}^{-3/2}\norm{\psi''}_2$. The density of $t$ on this interval is at least $c/\sigma_{\rm loc}$. Hence the squared distance to affine functions is at least $cw_*^2\sigma_{\rm seg}^3/\sigma_{\rm loc}$ for $H_c$. Choose the constant in $\lambda_{\rm loc}$ so that the distance for $H_c$ is at least $3\lambda_{\rm loc}$. The distance for $Y_c$ is then at least $2.9\lambda_{\rm loc}$, so even a squared-error estimate low by $\lambda_{\rm loc}^2/2$ gives a positive vote.

To implement the test, note that under $X\sim\G(b,\sigma_{\rm loc}^2 I_{d_0})$, the vector $Z_{\rm loc}=(X-b)/\sigma_{\rm loc}$ is standard Gaussian. Thus the optimal affine squared error is $\E[Y_c^2]-(\E[Y_c])^2-\norm{\E[Z_{\rm loc}Y_c]}^2$ under the local law. Use rejection sampling with maximum density ratio $K_*$, estimate this expression to $\lambda_{\rm loc}^2/2$, and repeat with a logarithmic number of centers per mesh point. Gaussian moments and the fourth-moment bound under the density ratio give polynomial cost in $d_0,K_*,1/\lambda_{\rm loc}$. The number of points is at most $(1+C\sqrt{d_0}(R_{\rm loc}+1)/\sigma_{\rm loc})^{d_0}$. The only accuracy-dependent factors raised to $d_0$ are logarithms. Since $(1+\log x)^{d_0}\le(d_0+1)^{d_0+1}x$ for $x\ge1$, we obtain $f(d_0,r)\poly(k,1/w_*,1/\Delta)$ cost and inverse tolerance, with absolute polynomial degree. Every added candidate is within $\alpha_{\rm sep}$ of a true negative axis, and the earlier list is within $\alpha_{\rm sep}$ of true axes. With high probability the combined list covers all required positive axes within $\alpha_{\rm sep}/2$, since the mesh radius is at most $\alpha_{\rm sep}/2$.

To obtain the final accuracy $\alpha$, first keep a maximal subset of the combined list with pairwise distances greater than $2\alpha_{\rm sep}$. This leaves at most $k$ centers and covers each target within $\alpha_{\rm sep}/2+2\alpha_{\rm sep}<1/10$. Start with radius $R=1/10$. While $R>\alpha$, contract along each center by $R$ and rerun the entire coarse search with weight threshold $w_*R$ and separation $\Delta/2$. For a target within $R$ of that center, $\norm{\mathsf{L}_{z,R}u}\ge R$ bounds its new weight from below, and the sine bound above gives axis distance at least $\Delta/2$ from each transformed negative axis. Keep the candidates whose absolute inner product with the center is at least $0.60$. This keeps a candidate for each such target since its transformed axis has absolute inner product at least $0.70$ and the candidate is within $\alpha_{\rm sep}/2$. As in \Cref{app:cover}, the inverse map multiplies distances to the corresponding axes by at most $L_R=R/[0.60(0.60-\alpha_{\rm sep})]$. Pool the inverse images and keep a maximal subset with pairwise distances greater than $2L_R\alpha_{\rm sep}$. At most $k$ remain and the new covering radius is at most $L_R(\alpha_{\rm sep}/2+2\alpha_{\rm sep})<R/2$, so we halve $R$. Each call begins with original examples, so these losses occur only once per call. Thus refinement to $\alpha$ costs $f(d_0,r)\poly(k,1/w_*,1/\Delta,1/\alpha)$.

For a target $L_2$ tolerance $\nu>0$ specified below, set $\Delta=c\nu$, $w_*=c\nu/k$ and use the allocation bandwidth and precision of \Cref{thm:reduce} at root-mean-square budget $c\nu$. After subtracting the allocated terms, discard the positive remainders at distance at least $\Delta$ from all negative axes. Light terms cost at most $kw_*/2$. Each heavier term was covered, so the strip bound in \Cref{app:allocate} makes its unassigned fraction $O(c\nu)$. Move each remaining positive axis to its nearest negative axis at total cost at most $\Delta/2$. If there are no negative axes, all positive remainders were discarded. After combining coincident axes, at most $r$ terms remain. Taking $c$ small and the input error sufficiently small gives total $L_2$ error at most $\nu$.

\smallhead{Learning the Remaining Terms from Gradients.}
Although the learner sees only network values, all examples from a region of constant gradient give linear equations for the same unknown vector. This suggests fitting batches of examples and then checking the fits on fresh examples. To make this work, we need enough batches from a single region and a bound on how often an inaccurate fit can match a label.

Denote this last ideal network by $H_*$ and the label after subtracting the fitted terms by $Y_*$. For $Z\sim\gamma_{d_0}$ we have $\norm{Y_*-H_*(Z)}_2\le\nu$. Since $H_*$ has $s\le r$ terms, its gradient $g(Z)=\nabla H_*(Z)$ takes at most $M_*=2^r$ values in the unit ball. By homogeneity, $H_*(Z)=g(Z)^\top Z$ almost surely. For $0<p,\eta<1$ we first make a list approximating $g(Z)$ within $\eta$ on all but probability $p$. Fix $p_{\rm min}=p/32$, $L_{\rm fit}=\lceil C M_*\log(2/p_{\rm min})\rceil$, $\eta_{\rm fit}=c p\eta/[M_*(1+L_{\rm fit})]$, $R_{\rm fit}=C\sqrt{d_0+\log(2M_*/p_{\rm min})}$, $\eta_{\rm lab}=c \eta_{\rm fit} p_{\rm min}/(M_* R_{\rm fit})$, and require $\nu\le c \eta_{\rm lab}\sqrt{p_{\rm min}}$. With the current list mark the event $\mathcal E_{\rm miss}$ on which every listed linear function has observed error greater than $\eta_{\rm fit}$. Stop once $\PP(\mathcal E_{\rm miss})\le 3p_{\rm min}$, using fresh frequency estimates to accuracy $p_{\rm min}/(100M_*)$ and empirical cutoff $2p_{\rm min}$. Here $M_*$ bounds the number of possible gradient values, while $L_{\rm fit}$ bounds the number of fits added to the list.

If the search continues, some gradient $g_*$ occurs together with $\mathcal E_{\rm miss}$ and label error at most $\eta_{\rm lab}$ on an event $E$ of mass $p_E\ge\PP(\mathcal E_{\rm miss})/(2M_*)$, by Markov's inequality. Fit a linear function to $n=\lceil C(d_0+1)\rceil$ independent rows conditioned on $\mathcal E_{\rm miss}$ by rejection sampling. With probability at least $(2M_*)^{-n}$ all rows belong to $E$. Since $E\subseteq \mathcal E_{\rm miss}$, conditioning on all rows lying in $E$ gives independent draws from the law given $E$. By \Cref{lem:conditionaldesign}, with conditional probability at least $0.9$ the smallest design singular value is at least $c' p_E\sqrt n$. On this batch, $g_*$ has residual norm at most $\eta_{\rm lab}\sqrt n$, so the least-squares fit does at least as well. By the triangle inequality, the two vectors of fitted values differ by at most $2\eta_{\rm lab}\sqrt n$. Dividing by the smallest singular value gives coefficient error at most $2\eta_{\rm lab}/(c'p_E)$. Projection onto the unit ball cannot increase this error since $g_*$ lies in that ball.

On $E\cap\{\norm Z\le R_{\rm fit}\}$ the candidate therefore has observed error at most $\eta_{\rm lab}+C\eta_{\rm lab}R_{\rm fit}/p_E$. This is at most $\eta_{\rm fit}$ by $p_E\ge p_{\rm min}/(2M_*)$ and the choice of $\eta_{\rm lab}$. The choice of $R_{\rm fit}$ gives $\PP(\norm Z>R_{\rm fit})\le p_{\rm min}/(4M_*)$, so the candidate covers probability at least $\PP(\mathcal E_{\rm miss})/(4M_*)$ inside $\mathcal E_{\rm miss}$.

This lower bound on the gain motivates the selection rule. We try $C(2M_*)^n\log(100L_{\rm fit})$ independent fits and use fresh samples to select the candidate covering the most mass inside $\mathcal E_{\rm miss}$. We estimate each gain to within $p_{\rm min}/(100M_*)$. The empirical comparison can lose at most twice the error of a single gain estimate, once for the best candidate and once for the selected one. In a continuing round $\PP(\mathcal E_{\rm miss})\ge p_{\rm min}$, so the selected candidate covers at least
\[
 \frac{\PP(\mathcal E_{\rm miss})}{4M_*}-\frac{2p_{\rm min}}{100M_*}\ge\frac{\PP(\mathcal E_{\rm miss})}{8M_*}.
\]
After $L_{\rm fit}$ such rounds the uncovered probability is at most $(1-1/(8M_*))^{L_{\rm fit}}\le e^{-L_{\rm fit}/(8M_*)}\le p_{\rm min}$, which triggers the stopping rule.

 To turn this coverage bound into a bound on gradient error, we must also control false matches. On a fresh example with label error at most $\eta_{\rm lab}\le \eta_{\rm fit}$, any match at observed tolerance $\eta_{\rm fit}$ implies $|(v-g)^\top Z|\le2\eta_{\rm fit}$. For each fixed pair with $\norm{v-g}>\eta$, this slab has Gaussian probability at most $C\eta_{\rm fit}/\eta$ because the projection has standard deviation greater than $\eta$. We may drop the condition that $g$ is the active gradient when upper bounding this probability. We sum over the $M_* L_{\rm fit}$ possible pairs and allow $\PP(|Y_*-H_*(Z)|>\eta_{\rm lab})\le p_{\rm min}/16$. With the displayed parameters the list misses the true gradient by more than $\eta$ on probability at most $p$.

We now recover the absolute-value terms from the gradient list. Crossing a single hyperplane changes the gradient by a multiple of its normal. If several crossings occur between two observations, we only see their combined effect. \Cref{lem:pathcost} controls the error from treating them as a single crossing.

Apply the Gaussian path construction to the $s$ axes of $H_*$ in $\R^{d_0}$, with $N=\lceil C(r+1)/\sqrt\varepsilon\rceil$ intervals, $p=c/(N+1)$ and $\eta=c\sqrt\varepsilon/(r+1)$. Each endpoint is standard Gaussian, so the list approximates all endpoint gradients within $\eta$ except with probability at most $(N+1)p=c$. Taking $c_i=b_i$ in \Cref{eq:weightedcross} and using $\sum_i|b_i|\le1$, Markov's inequality bounds the total weighted distance by $O(s/N)$ with probability at least $3/4$. For small $c$ we can therefore fix a path satisfying both conditions. In each occupied interval $I$, subtract the initial endpoint's listed gradient from the final endpoint's listed gradient. The resulting vector approximates the gradient jump $\sum_{i\in I}b_i v_i$ within $2\eta$.

Let $\widehat d_I$ be that difference, $b_I=\sum_{i\in I}b_i$, and $D_I=\sum_{i\in I}|b_i|\norm{v_i-v_I}$ for a representative $v_I$. Then $\norm{\widehat d_I-b_Iv_I}\le2\eta+D_I$. Moving the axes to $v_I$ costs at most $D_I/2$. Since $E_{b_Iv_I}=|b_I|E_{v_I}$, we obtain
\[
 \left\|\sum_{i\in I} b_i E_{v_i}-\sgn(b_I)E_{\widehat d_I}\right\|_2
 \le D_I/2+(2\eta+D_I)/2=D_I+\eta .
\]
The estimate remains valid when $b_I=0$. Summing over occupied intervals bounds the error by $O(s/N+s\eta)$. To check feasibility after normalizing the features, note that $\norm{\widehat d_I}\le\sum_{i\in I}|b_i|+2\eta$, so the total absolute weight is at most $1+2s\eta$.

The path identifies useful differences in the analysis, but the learner need never construct it. Instead, include every nonzero difference of listed gradients after normalization, and fit coefficients of $\ell_1$ norm at most two on fresh examples as in \Cref{app:regression}. The preceding approximation is feasible, and choosing $N,\eta,\nu$ as above with sufficiently small errors gives risk $\varepsilon$. This step takes $2^{O((r+1)(d_0+1))}\poly(d,1/\varepsilon)$ time and requires $1/\nu=2^{O(r+1)}\poly(d_0+1,1/\varepsilon)$.

The order of the parameter choices matters. We choose $\nu$ first, then use it in the separation and weight thresholds above. The earlier steps require inverse precision polynomial in $k,1/\nu$ with degree independent of $d_0,r$. Thus for some computable $\eta_*>0$ with $1/\eta_*\le f(d_0,r)\poly(d,k,1/\varepsilon)$ the same proof works for labels of bounded fourth norm within $\eta_*$ of the even network in $L_2$.
\end{proof}

\begin{proof}[Proof of \Cref{thm:known}]
Use \Cref{lem:perturbedfit} at risk $\varepsilon/4$ to choose $\eta_*$ before running the reduction. In \Cref{thm:reduce} set $\mu=\min(\eta_*,\sqrt\varepsilon/2)$. The residual $Y'=F(X)-Q(X)$ has bounded fourth norm by the weight bounds, and its ideal network $H$ lies in the given space. For the resulting estimate $\widehat H$,
\[
 \norm{F-Q-\widehat H}_2\le\mu+\norm{H-\widehat H}_2\le\sqrt\varepsilon .
\]
Both steps have the stated cost. Using a fresh sample for the second step and splitting the failure probability between the two gives the required confidence.
\end{proof}

\subsection{Orthogonal Planes}\label{app:planes}

Independence across unknown orthogonal planes lets us find a suitable space even if axes within a plane nearly coincide.

\begin{theorem}\label{thm:planes}
If the negative axes of $F\in\F_{k,r}$ lie in a union of mutually orthogonal subspaces of dimension at most two, then $f(r)\poly(d,k,1/\varepsilon)$ examples and operations suffice for risk $\varepsilon$.
\end{theorem}

Within plane $j$, the negative axes span a subspace of $S$. Let $P_j$ project onto it. These subspaces are mutually orthogonal and together span $S$. The polynomial $\norm u^4-\sum_j\norm{P_ju}^4$ vanishes on these subspaces. For unit $u$ it is at least $1-\max_j\norm{P_j u}^2$, so the reduction now leaves a sum $H(X)=\sum_j H_j(P_jX)$ of independent even terms up to small error.

A line in a plane can account for nearly all the variation of the corresponding summand of $H$. We therefore look for a second direction only when a multiple of the absolute value along the first line gives a poor approximation. We first show that in this case a moment of the summand reveals the perpendicular direction. Since only the total label is available, we then use independence across planes to isolate the contribution of this summand.

\smallhead{A Quantitative Test on a Circle.}
For one planar summand $H_\circ$, fix an orthonormal basis $e,n$ and write $Z_e=e^\top X$, $Z_n=n^\top X$. By homogeneity it suffices to study $g(\theta)=H_\circ(ex+nz)$ on the unit circle, with $x=\cos\theta$ and $z=\sin\theta$. Write $\langle\cdot\rangle$ for the average over $\theta$ uniform on $[0,2\pi)$. Setting $m_2=2\langle g^2\rangle$ matches the mean squares of $g$ and $\sqrt{m_2}|x|$ since $\langle x^2\rangle=1/2$. Thus $\Delta_g=g^2-m_2x^2$ has mean zero and variance $v_{\circ}=\langle\Delta_g^2\rangle$. We use $D_{\rm mom}=8r+3$ and a computable constant $K_r$.

\begin{lemma}\label{lem:circle}
Suppose $H_\circ$ is a sum of even units $E_u$ with unit axes in the plane, total absolute weight at most one and at most $r$ negative coefficients. Then
\begin{align*}
 \min_{\iota\in\{-1,1\}}\norm{H_{\circ}(X)-\iota\sqrt{m_2}\,|Z_e|}_2&\le C v_{\circ}^{1/5},\\
 \max_{\substack{p\in\{2,4\}\\0\le a\le D_{\rm mom}}}
 \max\{|\E[H_{\circ}(X)^p Z_e^aZ_n]|,|\E[H_{\circ}(X)^pZ_e^a(Z_n^2-1)]|\}&\ge v_{\circ}/K_r .
\end{align*}
The first approximation uses no more total absolute weight than $H_\circ$.
\end{lemma}
\begin{proof}
For the first bound, consider the magnitude error $m(\theta)=\big||g(\theta)|-\sqrt{m_2}\,|x|\big|$. Since $m^2\le |\Delta_g|$, we have $\langle m^4\rangle\le v_{\circ}$. Because the weight bound gives $m$ an absolute Lipschitz constant, a maximum of $M>0$ forces it to stay above $M/2$ on an arc of length at least $cM$. Integrating over that arc therefore gives $M^5\le Cv$. On the connected arc $\sqrt{m_2} x>M$, $g$ has one sign, and evenness gives the same sign on the opposite arc. Outside these arcs both magnitudes are at most $2M$. If the arc is empty, either sign works everywhere. Multiplying by the Gaussian radius now gives the claimed bound on the plane. The triangle inequality in angular $L_2$ gives $2\sqrt{m_2}\le\sum_i|b_i|$ for the weights $b_i$ of this block, so the replacement uses no more weight.

We next prove the second bound by showing that small test moments force a small approximation error. Suppose all the indicated moments have magnitude at most $\kappa_{\circ}$. For $I_{p,a}=\langle g^p x^a\rangle$ and either value of $p$, radial integration gives
\[
 |\langle g^p x^a z\rangle|\le C_r\kappa_{\circ},\qquad
 |(p+a+2)I_{p,a+2}-(p+a+1)I_{p,a}|\le C_r\kappa_{\circ}.
\]
Here we used $z^2=1-x^2$ and $\E[R^{j+2}]=(j+2)\E[R^j]$ for the planar Gaussian radius. For $p=2,4$ use the same normalization $m_p=\langle g^p\rangle/\langle x^p\rangle$. We compare with $m_p x^p$ because it satisfies the exact recurrence with the same zeroth moment. Since odd pure moments vanish by antipodal symmetry, it remains to account for the mixed moments as well. A trigonometric polynomial of degree $j$ reduces to a polynomial in $x$ of degree at most $j$ plus $z$ times one of degree at most $j-1$. For $j\le D_{\rm mom}+1$ the pure moments use the recurrence only through $a=j-2$, and the mixed ones use $a\le j-1$. Hence for $P$ of degree at most $D_{\rm mom}+1$ with Fourier coefficients bounded by two,
\[
 \big|\langle (g^p-m_p x^p)P\rangle\big|\le C_r\kappa_{\circ} .
\]
Choosing $P=x^2$ in the test with $p=2$ gives $|\langle \Delta_gx^2\rangle|\le C_r\kappa_{\circ}$. This controls the cross term that appears when we expand $v_{\circ}$ to obtain $(m_4-m_2^2)\langle x^4\rangle=v_{\circ}+2m_2\langle \Delta_gx^2\rangle$.

To test the sign of $\Delta_g$, factor it as $(g-\sqrt{m_2}|x|)(g+\sqrt{m_2}|x|)$. An even sum of absolute values with $s\ge1$ distinct negative axes has a negative set with at most $s$ components on directions modulo $\pi$. Indeed its negative axes divide those directions into $s$ sectors. On each sector the negative terms are linear and the whole function is convex and homogeneous. Its strict negative set there is a convex cone and hence an interval of directions. Joining adjacent sectors can only merge intervals. With no negative axes the set is empty.

The two factors of $\Delta_g$ have at most $r+1$ and $r$ negative axes, respectively. Every change of sign of $\Delta_g$ requires a change from negative to positive or vice versa in at least one factor. Since each negative component has at most two endpoints, the number $N$ of changes modulo $\pi$ is even and at most $4r+2$. For a zero interval between opposite signs take one change within it.

To prevent cancellation when $v_{\circ}>0$, choose one zero $\vartheta_j$ at each sign change and give $P(\theta)=\pm\prod_{j=1}^N\sin(\theta-\vartheta_j)$ the sign for which $\Delta_gP\ge0$. Both $P$ and $P^2$ are bounded by one, and their degrees are at most $D_{\rm mom}+1$. With this choice of sign, the $p=2$ test gives $\langle |\Delta_gP|\rangle\le C_r\kappa_{\circ}$. Since $g^4-m_2^2x^4=\Delta_g(g^2+m_2x^2)$, boundedness of $g,m_2$ gives $|\langle(g^4-m_2^2x^4)P^2\rangle|\le C_r\kappa_{\circ}$. We can therefore compare the two estimates by applying the $p=4$ test with $P^2$ and the formula for $m_4-m_2^2$. 

To obtain a lower bound independent of the locations of the zeros, observe that the highest Fourier coefficient of $x^2P$ has magnitude $2^{-(N+2)}$, since each sine or cosine contributes magnitude $1/2$ at frequency one. Cauchy--Schwarz now gives
\[
 4^{-(N+2)}\le\langle x^4P^2\rangle,\qquad
 v_{\circ}\,\frac{\langle x^4P^2\rangle}{\langle x^4\rangle}\le C_r\kappa_{\circ} .
\]
These inequalities give the required $\kappa_{\circ}\ge v_{\circ}/K_r$ even when consecutive zeros are arbitrarily close, since the highest coefficient depends only on the number of factors.
\end{proof}

The exponent $1/5$ in \Cref{lem:circle} is sharp. Fix $0<\varrho\le1/2$ and consider $H_\varrho(Z_e,Z_n)=(|Z_n+\varrho Z_e|-|Z_n-\varrho Z_e|)/(4\sqrt{1+\varrho^2})$, whose two normalized coefficients are $1/2,-1/2$. On the circle put $g_\varrho(\theta)=H_\varrho(\cos\theta,\sin\theta)$. With $b_\varrho=1/(2\sqrt{1+\varrho^2})$ we have $g_\varrho^2=b_\varrho^2\min(z^2,\varrho^2x^2)$ on the circle. This expression agrees with $b_\varrho^2 \varrho^2 x^2$ except on the arcs $|z|<\varrho|x|$, whose total length is $4\arctan \varrho$. Since the loss on those arcs is at most $b_\varrho^2\varrho^2$, averaging gives $m_2=b_\varrho^2 \varrho^2+O(\varrho^3)$.

In $v_{\circ}$, the exceptional arcs contribute $O(\varrho^5)$ and their complement contributes $O(\varrho^6)$. On the smaller arcs $|z|\le \varrho|x|/2$, the squared magnitudes differ by at least a constant times $\varrho^2$ for sufficiently small $\varrho$, giving $v_{\circ}\ge c \varrho^5$. Oddness in $Z_n$ gives $\E[H_\varrho\mid Z_e]=0$. Thus even the best function of $Z_e$ has root-mean-square error $\norm{H_\varrho}_2=\sqrt{m_2}\asymp \varrho$, while $v_{\circ}\asymp \varrho^5$. Taking $H_\varrho/2-\varrho^3E_e$ gives the same orders with $\dim S=2$ because the added term is known given $Z_e$ and changes the squared angular profile by only $O(\varrho^4)$.

\smallhead{Recovering a Subspace from the Total Label.} The test in \Cref{lem:circle} concerns a single summand. We now show how to detect the same missing direction when the observed label contains all summands.

\begin{proof}[Proof of \Cref{thm:planes}]
To separate the blocks, use the quartic defined above, whose coefficient tensor has Frobenius norm at most $d+\sum_j\rank P_j\le2d$, and write $Y'=F(X)-Q(X)$ after estimating the weights. The proof of \Cref{thm:reduce} applies with degree four and moves each remaining positive axis to its nearest block. It gives $\norm{Y'-H(X)}_2\le\mu$ at polynomial cost for any prescribed $\mu>0$, where $H$ is a sum of at most $r$ independent even blocks with total absolute weight at most one. Both $Y'$ and $H$ have $L_p$ norm at most $C\sqrt p$ for $p\ge2$.

Let $M_{{\rm var},j}$ denote block $j$ of $M_{\rm var}=\mathcal M((H-\E[H])^2)$. Independence and parity make the off-diagonal blocks zero. In dimension $b\in\{1,2\}$, write $R_b$ for the Gaussian radius. Homogeneity separates $H_j^p$ into $R_b^p$ times a function of the direction. Integrating $s^{b+p+1}e^{-s^2/2}$ by parts gives $\E[R_b^{p+2}]=(b+p)\E[R_b^p]$, so $\E[H_j^p(R_b^2-b)]=p\E[H_j^p]$ for $p=1,2$. In the centered square the other blocks drop out by independence, giving
\[
 \tr M_{{\rm var},j}=\E[(H_j-\E[H_j])^2(R_b^2-b)]
 =2\E[H_j^2]-2(\E[H_j])^2=2\Var(H_j).
\]
The same factorization relates the variance of a block to its squared norm. Since $\E[R_b^2]=b$, the mean square of $H_j$ on the unit sphere is $\E[H_j^2]/b$. By Cauchy--Schwarz, this bounds the square of its spherical mean. Restoring the radial factor gives
\[
 (\E[H_j])^2\le(\E[R_b])^2\,\frac{\E[H_j^2]}{b},
 \qquad
 \Var(H_j)\ge\left(1-\frac{(\E[R_b])^2}{b}\right)\norm{H_j}_2^2.
\]

To use the trace bound with an estimated matrix, we need a threshold stable under perturbations. For symmetric $M_{\rm var},\widehat M_{\rm var}$ with $\norm{\widehat M_{\rm var}-M_{\rm var}}_{\op}\le\xi_{\rm var}$, take a threshold at distance $\lambda_{\rm gap}>2\xi_{\rm var}$ from the magnitudes of the eigenvalues of $\widehat M_{\rm var}$. The projections for magnitudes above this threshold differ by $O(\xi_{\rm var}/\lambda_{\rm gap})$ in operator norm \citep{daviskahan1970}.

Take $\xi_{\rm var}\le\lambda_{\rm cut}/[8(r+1)]$, with $\lambda_{\rm cut}>0$ chosen below. At most $r$ eigenvalue magnitudes of $\widehat M_{\rm var}$ lie in $[\lambda_{\rm cut},2\lambda_{\rm cut}]$, since $\rank M_{\rm var}\le r$ and all but the largest $r$ singular values of $\widehat M_{\rm var}$ are at most $\xi_{\rm var}$. These points divide the interval into at most $r+1$ gaps. The midpoint of a longest gap has distance at least $\lambda_{\rm gap}=\lambda_{\rm cut}/[2(r+1)]>2\xi_{\rm var}$ from every magnitude, including those outside the interval. If the population threshold discards a whole block, both its trace and its variance are small by the preceding calculation, so discarding it costs at most $C\sqrt{\lambda_{\rm cut}}$ in $L_2$. The empirical spectral space $W_{\rm eig}$ and population space above this threshold differ in projection norm by at most $C(r+1)\norm{\widehat M_{\rm var}-M_{\rm var}}_{\op}/\lambda_{\rm cut}$. Rotate the true blocks through their principal angles to send the population space to $W_{\rm eig}$. This changes the target in $L_2$ by at most the same bound times an absolute constant, by the weight constraint. In these rotated coordinates $W_{\rm eig}$ is an orthogonal sum of block subspaces.

If we observed each block label, we could apply the circle argument to each plane separately. We observe only their sum, however, and taking powers of that sum introduces products from different blocks. Joint cumulants separate these contributions because they vanish across independent blocks. For variables $X_1,\dots,X_\ell$ with moment generating function finite near zero, write $\operatorname{cum}$ for the joint cumulant, the mixed derivative of the log moment generating function at zero. To estimate these quantities from examples, we use the moment--cumulant identity \citep{speed1983}
\[
 \E\left[\prod_{i=1}^\ell X_i\right]=\sum_{\pi}\prod_{J\in\pi}\operatorname{cum}(X_i\mid i\in J),
\]
where $\pi$ ranges over partitions of $\{1,\ldots,\ell\}$. The two properties we need are multilinearity and the fact that a cumulant vanishes when its arguments split into two independent groups.

For $1\le p\le4$, $0\le a\le D_{\rm mom}$ and $b=1,2$, form the joint cumulant of $p$ copies of $H$, $a$ coordinates in $W_{\rm eig}$, and $b$ in $W_{\rm eig}^\perp$. Multilinearity and independence make it a sum of cumulants within single blocks. To see what each partially observed plane contributes, expand the two types of moments in \Cref{lem:circle} as sums over set partitions of products of cumulants \citep{speed1983}. A single $Z_n$ in a part without a label gives zero because $Z_n$ is independent of $Z_e$. The terms pairing both $Z_n$ slots without a label give precisely the term canceled by $Z_n^2-1$. Hence every surviving product contains a cumulant with a label and at least one missing coordinate. The Gaussian moment bounds control all other factors in terms of $D_{\rm mom}$ alone, and the number of partitions also depends only on $D_{\rm mom}$. Hence the moment test forces some such cumulant to have magnitude at least $v_{\circ}/K'_r$.

To recover all missing directions at once, concatenate these tensors into a matrix $\mathcal L$ with the first missing slot as its row index. All ideal columns belong to the image of the rotated $S$ under projection onto $W_{\rm eig}^\perp$. This image has dimension at most $r$. For a plane with known direction $e$ and missing direction $n$, contract all known slots with $e$. With one missing slot, at least one known slot is present since the block is even. With two missing slots contract the second with $n$. In both cases the other blocks vanish, so multiplying $\mathcal L$ by a unit vector gives a multiple of $n$ of size at least $v_{\circ}/K'_r$. Estimate $\mathcal L$ to operator error $\xi_{\rm cum}$ and let $W_{\rm cum}$ be the span of the top $r$ left singular vectors of the estimate, using all if fewer are available. Since $\rank\mathcal L\le r$, the best rank-$r$ approximation to the estimate has error at most $\xi_{\rm cum}$. The triangle inequality therefore gives $\norm{(I-P_{W_{\rm cum}})\mathcal L}_{\op}\le2\xi_{\rm cum}$. Applying this bound to the unit vector that isolates $n$ yields
\[
 (v_{\circ}/K'_r)\dist(n,W_{\rm cum})\le2\xi_{\rm cum} .
\]

To combine the two subspaces, take the label tolerance $\eta_*$ of \Cref{lem:perturbedfit} for risk $\varepsilon/4$, at most $2r$ known coordinates, at most $2r$ negative coefficients and width at most $k+r$. We take the minimum over these dimensions and restrict $\eta_*\le\sqrt\varepsilon/2$. To stay within this tolerance, set $\lambda_{\rm plane}=c\min(1,\eta_*)/(r+1)$, $\lambda_{\rm cut}=c\lambda_{\rm plane}^2$ and $\xi_{\rm cum}=c\lambda_{\rm plane}^6/K'_r$. Omit blocks with no detected line and keep blocks found in full. For a partial block with $v_{\circ}\le\lambda_{\rm plane}^5$, \Cref{lem:circle} gives a one-dimensional approximation with error at most $C\lambda_{\rm plane}$. Otherwise $v_{\circ}>\lambda_{\rm plane}^5$, so the direction error is at most $2K'_r\xi_{\rm cum}/v_{\circ}\le 2c\lambda_{\rm plane}$. Project the axes of these blocks onto $W_{\rm eig}+W_{\rm cum}$. Together these replacements give a total $L_2$ change of $O((r+1)\lambda_{\rm plane})$. At most $r$ additional negative coefficients are introduced and the total weight does not increase. Thus both the error and the size of the resulting network meet the requirements of \Cref{lem:perturbedfit}.

To verify the stated cost, note that there are at most $N_r(d+1)^2$ entries, with $N_r=C(D_{\rm mom}+1)(r+1)^{D_{\rm mom}}$. Each cumulant is a fixed polynomial of the moments of its slots through order $D_{\rm mom}+6$. Hölder's inequality bounds product variances by a computable constant $D_r$ depending only on $r$, and Cauchy--Schwarz bounds the change due to label perturbation $\eta'$ by $D_r\eta'$, using at most four label slots. Choose $\eta'\le c\min(\eta_*,\xi_{\rm cum}/[D_r\sqrt{N_r}(d+1)])$, and estimate $M_{\rm var}$ to operator error $c\eta'\lambda_{\rm cut}/(r+1)$. Choose the initial $\mu$ smaller than both $\eta'/2$ and $c\eta'\lambda_{\rm cut}/[(r+1)(d+1)]$ so that rotation and initial errors fit this budget. Estimating cumulant entries to $\xi_{\rm cum}/[\sqrt{N_r}(d+1)]$ then gives the required matrix error. With independent batches and median-of-means estimates, all inverse tolerances and costs are bounded by $f(r)\poly(d,k,1/\varepsilon)$. Let $H'$ be the resulting network on $W_{\rm eig}+W_{\rm cum}$. For small enough constants, the initial, rotation and approximation errors give $\norm{Y'-H'(X)}_2\le\eta_*$. Fitting on fresh examples gives $\norm{\widehat H-H'}_2\le\sqrt\varepsilon/2$. Thus $\norm{F-Q-\widehat H}_2\le\eta_*+\sqrt\varepsilon/2\le\sqrt\varepsilon$, proving \Cref{thm:planes}.
\end{proof}

\end{document}